\documentclass{article}

\usepackage{arxiv}

\usepackage[utf8]{inputenc}
\usepackage[T1]{fontenc}
\usepackage{amsmath,amssymb,amsthm,amsfonts}
\usepackage{mathtools}
\usepackage{booktabs}
\usepackage{multirow}
\usepackage{array}
\usepackage{graphicx}
\usepackage{subcaption}
\usepackage{nicefrac}
\usepackage{microtype}
\usepackage{xcolor}
\usepackage{algorithm}
\usepackage{algpseudocode}
\usepackage{natbib}
\usepackage{url}
\usepackage{hyperref}
\usepackage{cleveref}

\hypersetup{
  colorlinks=true,
  linkcolor=blue!60!black,
  citecolor=green!45!black,
  urlcolor=blue!60!black,
  pdftitle={Words as Coordinates: Replacing Sparse Autoencoders with Counterfactual Lexical Bases},
  pdfauthor={Kaixiang Shu},
  pdfkeywords={Mechanistic Interpretability, Sparse Autoencoders, Counterfactual Lexical Bases, CLB, Counterfactual Replacement, Orthogonal Matching Pursuit}
}

\newtheorem{proposition}{Proposition}[section]

\newcommand{\R}{\mathbb{R}}
\newcommand{\E}{\mathbb{E}}
\newcommand{\norm}[1]{\left\lVert #1 \right\rVert}

\newcommand{\inner}[2]{\left\langle #1, #2 \right\rangle}

\title{Words as Coordinates:\\Replacing Sparse Autoencoders\\with Counterfactual Lexical Bases}

\renewcommand{\headeright}{Preprint}
\renewcommand{\undertitle}{A Preprint}
\renewcommand{\shorttitle}{Words as Coordinates: Counterfactual Lexical Bases}

\author{
  Kaixiang Shu \\
  Independent Researcher \\[4pt]
  \small Code: \url{https://github.com/k-Jayus/CLB}
}

\date{}

\begin{document}
\maketitle

\begin{abstract}
Across GPT-2 Small, Gemma-2-2B, and Llama-3.1-8B, replacing individual words in natural text induces layerwise hidden-state directions that generalize to unseen contexts (even sentences where those words never appear) and causally steer predictions. Building on this finding, we introduce the \textbf{Counterfactual Lexical Basis (CLB)}, a zero-training, natively named coordinate system replacing train-then-label Sparse Autoencoders (SAEs). Using a frozen Transformer strictly in forward mode, a CLB separates an explicit linear backbone from a selectable reference layer, averages same-position real-corpus word replacement shifts by canonical word name and source role (\emph{self} vs.\ \emph{context}) across all layers simultaneously, and encodes unseen states as sparse signed combinations of these named directions, requiring zero gradient updates and zero post-hoc LLM labeling. Across three evaluation protocols, CLBs win \textbf{581/600} reconstruction and language-modeling comparisons against 20 public Gemma Scope and Llama Scope checkpoints, sweep \textbf{120/120} across four Gemma depths from 8,192 articles ($0.003\%$ of Gemma Scope's tokens), and beat 3-seed 70-epoch residual SAEs on \textbf{71/72} GPT-2 disambiguation panels under identical corpus, backbone, width, and solver. Causally, full-code swaps ($S=512$) on Gemma L24 and Llama L30 reproduce $78.7\%$--$82.3\%$ of true-residual flips at $>99.6\%$ precision, while matched-solver audits uncover a clean geometric division between \emph{word-anchored CLB coordinates} and concentrated \emph{cross-word SAE features}.
\end{abstract}


\section{Introduction}
\label{sec:intro}

Consider GPT-2 Small reading two minimal-pair prompts ending in the same ambiguous word: \emph{``The note about forest growth mentioned the bark''} and \emph{``The note about guard dogs mentioned the bark.''} Neither sentence contains the word \texttt{pine}. Yet at Layer~1's hidden state over \texttt{bark}, a single fixed dictionary of word-effect directions (measured offline in unrelated training text by replacing each word with same-position real corpus donors) selects the shared coordinate \texttt{bark [self]} on both prompts ($+12.688$ vs.\ $+13.190$) while separating them cleanly by sense: only the forest prompt activates \texttt{pine [self]} ($+1.083$) and \texttt{planting [ctx]} ($+3.264$), whereas the dog prompt activates \texttt{pets [ctx]} ($+1.073$) with \texttt{pine} unselected (\Cref{fig:pine_overview}). Deleting the weighted coordinate $+1.083\,e_{\texttt{pine},\mathrm{self}}^{(1)}$ from the forest prompt's live Layer~1 state lowers the model's preference for tree bark over dog bark across all 11 remaining frozen blocks by $0.0142$ logit, matching the first-order gradient prediction of $0.0140$. How can one delete \texttt{pine} from a sentence that contains no \texttt{pine}? The answer separates three quantities: the \emph{name} (\texttt{pine}) records the offline counterfactual intervention that defined the vector; the \emph{weight} ($+1.083$) records how the prompt activates it; and the \emph{downstream shift} ($-0.0142$ logit) measures its live causal effect. This concrete observation raises a foundational question: is \texttt{pine} on \texttt{bark} an isolated coincidence, or does a language model's own vocabulary universally induce reusable, causally active coordinates for its hidden states?

Modern mechanistic interpretability has largely answered representation decomposition through \emph{Sparse Autoencoders (SAEs)}~\citep{elhage2022toy,bricken2023towards,cunningham2023sparse,templeton2024scaling,gao2024scaling,rajamanoharan2024jumping,lieberum2024gemmascope,he2024llamascope}. Under this \emph{train-then-label} paradigm, researchers optimize an anonymous overcomplete encoder--decoder independently at each layer over $10^8$--$10^9$ tokens, and then rely on post-hoc LLM auto-interpretation~\citep{bills2023language} to inspect top-activating snippets and guess what latent $\#i$ represents. This pipeline incurs three structural costs: training must be repeated across layers, widths, and sparsity targets; feature labels are inferred after training rather than defined by how features were constructed; and linearly predictable context carried from earlier layers is entangled with sparse nonlinear features. If counterfactual replacements of the model's own words already produce cross-context residual directions that reconstruct hidden states and steer predictions, a direct paradigm question follows: \emph{can a natively named lexical coordinate system replace anonymous SAEs as the foundational basis for mechanistic interpretability?}

\paragraph{Five principles behind lexical coordinates.}
Interpreting hidden states directly in the model's own vocabulary rests on five representational principles:
\begin{enumerate}
  \item \textbf{No meaning stands in isolation; semantics is relational composition.} Rather than behaving as isolated monosemantic atoms indexed one-to-one by anonymous latents, meanings form a relational graph in which every concept is a weighted mixture of others (just as a \emph{hat} is understood through fabric and shape, or tree \texttt{bark} combines \texttt{bark} with \texttt{pine} and \texttt{planting}). This relational structure motivates testing how faithfully sparse, signed linear combinations of named lexical coordinates explain contextual hidden states.

  \item \textbf{The input vocabulary supplies static initial coordinates; the Transformer performs contextual recomposition.} The input vocabulary defines static initial anchors, while forward Transformer blocks selectively draw components from surrounding tokens and remix them into each sentence's contextual state. Because contextual polysemy lives in the per-prompt mixture rather than in rewriting the dictionary itself, a single fixed basis per layer suffices to separate \emph{``forest growth \dots\ bark''} from \emph{``guard dogs \dots\ bark''} purely through dynamic sparse supports and weights.

  \item \textbf{Deep states recombine input-sourced information without presupposing unanchored primitives.} Every hidden state in an autoregressive Transformer transforms and routes information originating at input tokens, either at the query position itself (\texttt{self}, $s=q$) or at earlier positions (\texttt{ctx}, $s<q$). Instead of assuming upfront that deep computations require ungrounded anonymous latents, we test how far dual-role lexical coordinates carry both contextual semantics and structural dependencies such as long-distance syntactic agreement, while letting controlled experiments reveal where diffuse global states or cross-word compression emerge.

  \item \textbf{A layer's lexical basis consists of counterfactual intervention directions, not occurrence averages.} Although every layer shares canonical word names with the input vocabulary, each layer carries its own depth-specific geometry. Naive occurrence averaging $\E[h_q^{(\ell)} \mid \mathrm{name}(t_q)=k]$ entangles word identity with typical background topics, whereas zero ablation pushes states off-manifold and collapses into a near rank-1 artifact. Holding each natural sentence fixed and applying same-position real-token replacements cancels shared additive context inside every example before pooling, isolating each word's average counterfactual shift relative to the empirical donor distribution while naturally retaining typical word--context interactions.

  \item \textbf{Deep states should be interpreted relative to an explicit, selectable linear backbone.} Decomposing raw hidden states $h_q^{(\ell)}$ directly forces sparse coordinates to spend capacity re-encoding information linearly propagated from earlier layers while obscuring what is incremental. Measuring first how much an explicit linear predictor from a chosen reference layer explains keeps linear continuation transparent (without claiming the residual is purely nonlinear), concentrates sparse lexical coordinates on contextual shifts, and turns the reference layer itself into a falsifiable causal lens.
\end{enumerate}

\paragraph{The Counterfactual Lexical Basis (CLB).}
Translating Principles~1--5 into a concrete algorithm yields the \textbf{Counterfactual Lexical Basis (CLB)}, a three-step, zero-training method operating strictly on a frozen Transformer in forward mode (\Cref{fig:pine_overview}, \Cref{sec:method}). First, given a user-selectable reference layer ($j=\ell-1$ adjacent block or $j=0$ input embeddings), we fit a closed-form ridge linear backbone $B_{q,j}^{(\ell)}$ from the target token, prefix average, and position indicator, isolating the residual $r_{q,j}^{(\ell)} = h_q^{(\ell)} - B_{q,j}^{(\ell)}$. Second, to build the layerwise dictionary without gradient updates, we scan natural training windows, replace each boundary-valid word $t_s$ on-manifold with same-position real corpus donor tokens while holding the rest of the sentence fixed, and propagate each replaced sequence once through the frozen model, reading out all layers along the same forward trajectory. Each replacement simultaneously records the intervened-site shift ($q=s$, \texttt{self}) and downstream propagated shifts ($q>s$, \texttt{ctx}), averaging across occurrences and normalizing to populate all layerwise dictionaries $E^1, \dots, E^{L_{\mathrm{depth}}}$ at once with native canonical word names and zero post-hoc LLM labeling. Third, given any unseen prompt, we encode its residual deterministically via mutually-exclusive Gram-OMP~\citep{pati1993orthogonal,tropp2004greed} (selecting at most $S$ distinct canonical words) followed by fixed-support closed-form ridge, yielding $h_q^{(\ell)} = B_{q,j}^{(\ell)} + E_{\mathcal{S}} w_{\mathcal{S}} + \epsilon_q^{(\ell)}$. Because every active coordinate carries an explicit vector $v_k = w_k e_k$, CLB connects directly to primal--dual readout gradients, path integrals, and live finite deletions or swaps on the unmodified network.

\paragraph{Empirical validation across three model families.}
Evaluating CLBs across GPT-2 Small (124M)~\citep{radford2019language}, Gemma-2-2B~\citep{gemmateam2024gemma2} (against Gemma Scope, 4B--8B tokens), and Llama-3.1-8B~\citep{grattafiori2024llama3} (against Llama Scope, 800M--1.6B tokens) answers three escalating scientific questions:
\begin{enumerate}
  \item \textbf{Do CLB word names bind genuinely to word identity? (\Cref{sec:exp_meaning})} On-manifold real-token replacement eliminates the $99.75\%$ rank-1 spectral collapse of zero ablation ($1.89\%$ top-1), passes exact position-matched token-relabeling dictionary rebuilds ($255/255$ on GPT-2 L1; $31/31$ across all 10 endpoints at $8\times$ on Gemma L24 and Llama L30), yields significant frozen-model contextual substitutability, and enables a blind judge shown a \emph{single} unannotated CLB word to localize unseen contexts within $<2$ pp in point estimate of public Neuronpedia SAE descriptions whenever the selected word is absent from both contexts ($81.20\%$ vs.\ $79.99\%$ on Gemma's $742$ pairs; $76.95\%$ vs.\ $78.52\%$ on Llama's $731$ pairs; $70.51\% / 70.65\%$ across all deep pairs).
  \item \textbf{How much representation and next-token fidelity survives without gradient training? (\Cref{sec:exp_fidelity})} Four complementary protocols isolate dictionary quality from backbone and data effects: (i)~under our strictest equal-corpus control ($24{,}576$ identical windows, width, backbone, and solver), CLBs beat 3-seed 70-epoch residual SAEs on \textbf{71/72} controlled disambiguation panels at GPT-2 L1/L6/L11, significantly lowering L6 next-token cross-entropy on both corpora even as the SAE edges ahead on natural $R^2_{\mathrm{diff}}$ and KL; (ii)~in an extreme low-data sweep across four Gemma depths (L2/L8/L16/L24), just 8,192 FineWeb-Edu articles ($0.003\%$ of Gemma Scope's training tokens) sweep \textbf{120/120} endpoints against standard 16k Gemma Scope; (iii)~across six representative layers of all three models, adding just 16 named words atop an already SAE-beating linear backbone $B$ lifts WT2 $R^2_{\mathrm{diff}}$ by $+0.74$ to $+8.17$ pp and cuts output KL a further $20\%$--$60\%$; and (iv)~at $8\times$ system scale against 20 additional released Gemma Scope and Llama Scope checkpoints, CLBs win \textbf{581/600} reconstruction and language-modeling comparisons and surpass strictly width-matched official SAE decoders on WT2 $R^2_{\mathrm{diff}}$ at all five mid-to-late depths ($+0.22$ to $+0.62$ pp, pairing $65{,}536$ columns on Gemma and $52{,}424$ subsampled columns from 131k Llama Scope).
  \item \textbf{Do CLB coordinates drive real decisions, and how do they differ from SAEs? (\Cref{sec:exp_causal})} Switching $j$ from adjacent to $L_0$ on identical prompts shifts long-distance subject--verb agreement from the linear backbone into 64-word CLB codes (Gemma $2{,}036/1 \leftrightarrow 0/2{,}033$; Llama $2{,}029/0 \leftrightarrow 0/1{,}778$). On six-word polysemy, full-code $L_0$ swaps ($S=512$) reproduce $78.70\% / 82.25\%$ of true-residual flips ($99.89\% / 99.64\%$ on decisive $\ge 2$-logit leads) at $99.61\% / 99.89\%$ precision, while signed first-order gradients pinpoint each sentence's top single-word deletion driver at $93.41\% / 95.01\%$ accuracy under exact FP32 replay (vs.\ $18.70\% / 20.87\%$ by amplitude $|w_k|$). Crucially, placing official SAE decoders onto our exact $L_0$ backbone and Gram-OMP solver exposes a clean geometric division rather than a one-sided victory: trained SAE decoders \emph{concentrate} cross-word sense-flipping power into fewer shared features (lifting their matched-solver $K=32$ equal-length deletions above width-matched CLBs and driving $97$ vs.\ $21$ exact-1-unit cross-word flips on GPT-2), whereas CLBs \emph{distribute} causal contributions across word-anchored lexical coordinates that excel on reconstruction, controlled disambiguation, zero-labeling transparency, and deployed native-SAE $K=32$ equal-length deletions ($1{,}354$ vs.\ $192$ [$7.1{\times}$] on Gemma and $918$ vs.\ $488$ [$1.9{\times}$] on Llama).
\end{enumerate}

\section{Methodology}
\label{sec:method}

We construct a \textbf{Counterfactual Lexical Basis (CLB)}, a cross-sentence fixed, natively named, dual-role lexical dictionary, for every layer of a frozen autoregressive Transformer with \textbf{zero gradient training}. To make clear what a CLB column means before introducing full-vocabulary matrix notation, we begin with a single concrete atom (\texttt{pine}) and our exact hidden-state decomposition (\Cref{sec:method_overview}). We then present the three-step CLB construction: explicit linear backbone separation (\Cref{sec:method_backbone}), on-manifold real-token counterfactual dictionary construction (\Cref{sec:method_dict}), and deterministic mutually-exclusive Gram-OMP with fixed-support ridge coding (\Cref{sec:method_omp}). Finally, we specify the post-hoc primal--dual causal readout (\Cref{sec:method_causal}) and our multi-tier evaluation protocol (\Cref{sec:method_protocol}).

\subsection{From One Named Column to a Full Layerwise Basis}
\label{sec:method_overview}

\paragraph{One concrete column (\texttt{pine} on \texttt{bark}) and the exact decomposition.}
At any Transformer block $\ell \in \{1, \dots, L_{\mathrm{depth}}\}$ and query token position $q$, we express the true post-residual hidden state $h_q^{(\ell)} \in \R^d$ as the exact three-way additive sum
\begin{equation}
  h_q^{(\ell)} \;=\; \underbrace{B_{q,j}^{(\ell)}}_{\text{explicit linear backbone}} \;+\; \underbrace{\sum_{p \in \mathcal{S}} w_p\, e_{k(p),\,a(p)}^{(\ell, j)}}_{\text{named sparse code } E_{\mathcal{S}} w_{\mathcal{S}}} \;+\; \underbrace{\epsilon_q^{(\ell)}}_{\text{unexplained error}},
  \label{eq:exact_decomp}
\end{equation}
where $B_{q,j}^{(\ell)}$ is a closed-form linear prediction from a specified reference layer $j$, each unit column $e_{k,a}^{(\ell,j)} \in \R^d$ is indexed by a canonical vocabulary word $k$ and a \emph{build-time} causal positional role $a \in \{\mathrm{self}, \mathrm{ctx}\}$ (recording whether the offline replacement intervened at the readout position $s=q$ or an earlier context position $s<q$; cross-layer dictionaries share this naming rule while each layer and backbone carries its own vectors $e_{k,a}^{(\ell,j)}$), $\mathcal{S}$ is the selected column support set with distinct canonical word-name set $\mathcal{N} = \{k(p) : p \in \mathcal{S}\}$ of size $S = |\mathcal{S}| = |\mathcal{N}|$ and signed weights $w_{\mathcal{S}} \in \R^{|\mathcal{S}|}$, and $\hat{h}_q^{(\ell)} = B_{q,j}^{(\ell)} + E_{\mathcal{S}} w_{\mathcal{S}}$. Throughout the paper, we consistently denote each state's column support by $\mathcal{S}$ (or $\mathcal{S}_i$), its active word-name set by $\mathcal{N}_i$, its per-sentence \emph{encoding} budget by $S = |\mathcal{S}_i|$, and any post-hoc \emph{directed edit} count over word-name slots during causal intervention by $K$.

\begin{figure}[t]
  \centering
  \includegraphics[width=\linewidth]{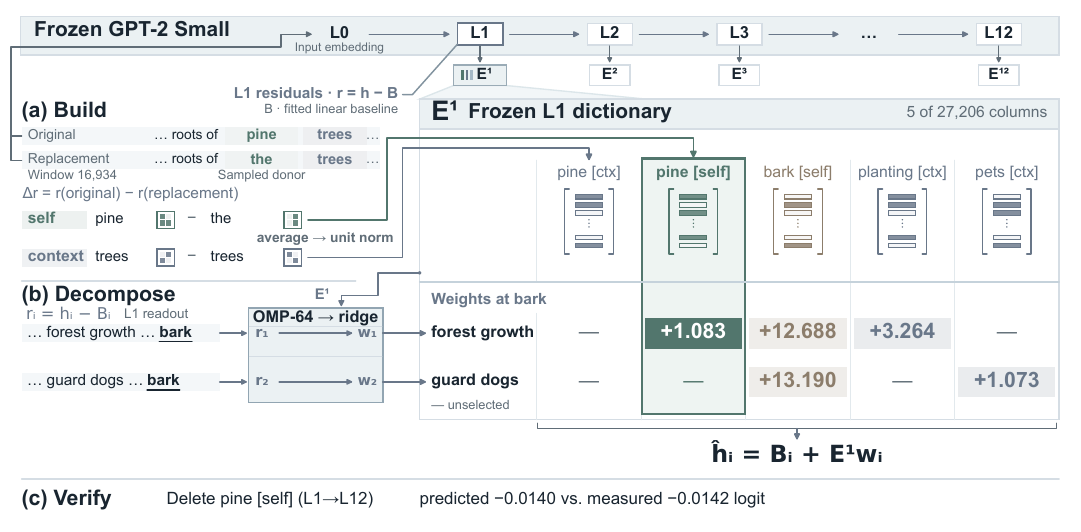}
  \caption{\textbf{Zero-training construction, contrastive decomposition, and live causal verification on GPT-2 Small Layer~1.} Shared forward passes through the frozen model populate all layerwise dictionaries $E^1, \dots, E^{12}$ simultaneously from residuals $r = h - B$ ($27{,}206$ columns at $1\times$ L1, $5$ shown). (a)~\textbf{Build:} In real WT2 window index \texttt{16934} (zero-based, position~2, occurrence \texttt{153334}: \emph{``\dots roots of [pine] [trees] \dots''}, one of 18 eligible \texttt{pine} occurrences across $M=16$ same-position donor draws with replacement; first three draws \texttt{in} / \texttt{in} / \texttt{the}, token IDs \texttt{287}/\texttt{287}/\texttt{262}), replacing \texttt{pine} with a real corpus donor (e.g., \texttt{the}) simultaneously yields the \texttt{self} shift at the intervened site (\texttt{pine} $-$ \texttt{the} $\to$ unit column \texttt{pine [self]}) and the \texttt{context} shift at downstream positions (\texttt{trees} $-$ \texttt{trees} $\to$ \texttt{pine [ctx]}) with zero gradient updates. (b)~\textbf{Decompose:} Online at readout \texttt{bark} on two unseen opposite-sense prompts where \texttt{pine} never appears (\emph{``The note about forest growth mentioned the bark''} vs.\ \emph{``The note about guard dogs mentioned the bark''}), deterministic Gram-OMP ($S=64$) + ridge selects shared \texttt{bark [self]} ($+12.688$ vs.\ $+13.190$) while activating sense-specific coordinates: \texttt{pine [self]} ($+1.083$, 31st in OMP order / \#18 by $|w|$) and \texttt{planting [ctx]} ($+3.264$) on \texttt{forest growth}, vs.\ \texttt{pets [ctx]} ($+1.073$) with \texttt{pine [self]} unselected on \texttt{guard dogs}, yielding $\hat{h}_i = B_i + E^1 w_i$. (c)~\textbf{Verify:} Appending \emph{``In this context the word refers to''} and deleting \texttt{pine [self]} from the true Layer~1 state on \texttt{forest growth} lowers the tree-bark vs.\ dog-bark margin after all 11 remaining frozen blocks (\texttt{L1$\to$L12}) by $0.0142$ logit (post$-$pre $-0.014204$, \#5 of 64), closely matching the first-order gradient prediction ($-0.0140$ logit, $-0.013988$, also \#5 by $|t_k|$).}
  \label{fig:pine_overview}
\end{figure}

\Cref{fig:pine_overview} traces a single column through all three stages so that three frequently conflated concepts remain cleanly separated:
\begin{itemize}
  \item \textbf{The name and role record the offline build intervention.} Whenever \texttt{pine} occurs in a training window (e.g., \emph{``\dots roots of [pine] trees \dots''}), we replace it with $M=16$ same-position empirical corpus donors drawn with replacement (naturally including function words such as \texttt{in} and \texttt{the}), record the Layer~1 residual shift at $q=s$ (\texttt{self} role) and at downstream positions $q>s$ (\texttt{ctx} role), and average across occurrences to obtain the fixed unit vectors $e_{\texttt{pine},\mathrm{self}}^{(1)}$ and $e_{\texttt{pine},\mathrm{ctx}}^{(1)}$ (exact window, donor IDs, and rank metadata in \Cref{fig:pine_overview}).
  \item \textbf{The weight records the online prompt code.} On the unseen prompt \emph{``The note about forest growth mentioned the bark''} at \texttt{bark} (where \texttt{pine} never appears), deterministic coding selects $e_{\texttt{pine},\mathrm{self}}^{(1)}$ with signed weight $w = +1.0830$.
  \item \textbf{The downstream effect is measured on the live network.} Appending \emph{``In this context the word refers to''}, deleting $v_{\texttt{pine}} = +1.0830\,e_{\texttt{pine},\mathrm{self}}^{(1)}$ from the true Layer~1 state at \texttt{bark}, and executing all 11 remaining frozen blocks lowers the tree-bark (\texttt{wood/timber/trees}) vs.\ dog-bark (\texttt{noise/sound/dogs}) margin from $5.1353 \to 5.1211$ (a drop of $0.0142$ logit, agreeing with the first-order prediction of $0.0140$ logit within $0.00022$ logit / $1.5\%$), illustrating why both encoding weights and downstream directional derivatives must be tracked.
\end{itemize}

\paragraph{From five principles to architectural contrast with SAEs.}
Translating Principles~1--5 from \Cref{sec:intro} into a concrete operational pipeline contrasts sharply with standard \emph{train-then-label} Sparse Autoencoders~\citep{bricken2023towards,cunningham2023sparse,templeton2024scaling,gao2024scaling,rajamanoharan2024jumping,lieberum2024gemmascope,he2024llamascope}, which optimize anonymous encoders and decoders independently per layer over $10^8$--$10^9$ tokens before relying on post-hoc LLM auto-interpretation~\citep{bills2023language} to guess latent meanings. \Cref{tab:paradigm_comparison} summarizes how our decomposition (\Cref{eq:exact_decomp}) replaces each stage of the native SAE workflow while retaining an identical downstream causal interface.

\begin{table}[t]
\centering
\caption{\textbf{Paradigm comparison between standard SAEs and Counterfactual Lexical Bases (CLBs).} CLB construction and per-token sparse encoding use zero gradient updates; gradients enter only during post-hoc causal verification.}
\label{tab:paradigm_comparison}
\small
\resizebox{\linewidth}{!}{%
\begin{tabular}{@{}p{2.5cm}p{5.7cm}p{6.6cm}@{}}
\toprule
\textbf{Dimension} & \textbf{Native SAE (TopK / JumpReLU)} & \textbf{Ours (Counterfactual Lexical Basis, CLB)} \\
\midrule
Dictionary atoms & Per-layer gradient-trained decoder columns; anonymous indices ($\#0, \#1, \dots$) & Fixed per-layer unit vectors averaged from on-manifold single-token replacements; natively named $(k, a)$ \\
Per-token encoding & Learned single-step encoder on full state $h_q^{(\ell)}$ with TopK or JumpReLU gate & Closed-form linear backbone $B_{q,j}^{(\ell)}$ + deterministic mutually-exclusive Gram-OMP + fixed-support ridge \\
Semantic naming & Post-hoc LLM auto-interpretation on top-activating corpus snippets & Native at build time: canonical name $k=\mathrm{name}(t_s)$ marks intervened word; role $a\in\{\mathrm{self},\mathrm{ctx}\}$ marks source site \\
Training \& sharing & $10^8$--$10^9$ tokens and $10^4$--$10^5$ gradient steps \emph{independently per layer} & \textbf{Zero gradient updates} for $B, E, w_{\mathcal{S}}$; one set of perturbed forward trajectories populates \emph{all} layers \\
Causal interface & Gradient readout, deletion, and swap over anonymous latent indices & Identical primal--dual readout and finite replay, plus name-indexed edits and selectable $(j=\ell-1 \text{ vs.\ } 0)$ reference \\
\bottomrule
\end{tabular}
}
\end{table}

\subsection{Step 1: Explicit Linear Backbone Separation}
\label{sec:method_backbone}

Let $x = (t_0, \dots, t_{L-1})$ be a token window of length $L$ ($L=16$ in our standard protocol; on Gemma-2 and Llama-3.1, position $0$ holds the model's BOS token followed by 15 corpus tokens). Denote by $H^{(\ell)} \in \R^{L \times d}$ the post-residual hidden states immediately after Transformer block $\ell$ (\texttt{hook\_resid\_post}, prior to final LayerNorm/RMSNorm), with query vector $h_q^{(\ell)} \in \R^d$. Every original and counterfactual sequence runs the exact unmodified forward pass
\begin{equation}
  H^{(1)} = f_1(H^{(0)}), \quad H^{(2)} = f_2(H^{(1)}), \quad \dots, \quad H^{(L_{\mathrm{depth}})} = f_{L_{\mathrm{depth}}}(H^{(L_{\mathrm{depth}}-1)}).
  \label{eq:forward_chain}
\end{equation}

For any target block $\ell$ and chosen reference layer $j \in \{0, \dots, \ell-1\}$, let $u_{s,j} \in \R^d$ be the raw input token embedding ($j=0$, incorporating Gemma-2's $\sqrt{d}$ embedding scaling; \texttt{input\_dictionary.py}) or the full post-block state $h_s^{(j)}$ ($j>0$). At query position $q$, define the $(2d+L)$-dimensional linear feature vector
\begin{equation}
  \phi_{q,j}(x) = \Big[\, u_{q,j}(x),\; \frac{1}{q}\sum_{s=0}^{q-1} u_{s,j}(x),\; \mathrm{onehot}(\min(q, L-1)) \,\Big] \in \R^{2d+L},
  \label{eq:backbone_features}
\end{equation}
with the prefix average zeroed at $q=0$ and the $L$-bin position indicator clamped to $\min(q, 15)$ on longer behavioral prompts ($q > 15$; \texttt{modern\_forward.py}). Across $N = 4 N_{\mathrm{win}}$ training query positions ($4$ sampled positions per $16$-token build window), let $X \in \R^{N \times (2d+L)}$ be the column-standardized feature matrix and $Y \in \R^{N \times d}$ the target layer-$\ell$ states with mean $\bar{Y}$. We compute the closed-form ridge linear predictor
\begin{equation}
  W^{(\ell, j)} = (X^\top X + \alpha I)^{-1} X^\top (Y - \bar{Y}), \qquad
  B_{q,j}^{(\ell)}(x) = \bar{Y} + \mathrm{standardize}\!\big(\phi_{q,j}(x)\big) W^{(\ell, j)},
  \label{eq:backbone_ridge}
\end{equation}
with $\alpha = 0.001 N$ fixed across all models and depths. Freezing the backbone defines the residual $r_{q,j}^{(\ell)}(x) = h_q^{(\ell)}(x) - B_{q,j}^{(\ell)}(x)$, obeying the ridge normal equation $X^\top (Y - B) = \alpha W^{(\ell,j)}$ (on the GPT-2 L1 training set, the flattened cosine between centered fitted states $X W^{(\ell,j)}$ and residuals is $0.00172$, with general approximate orthogonality governed by the data spectrum and $\alpha$).

\paragraph{Selectable reference regimes: adjacent ($j=\ell-1$) vs.\ input ($j=0$).}
Changing the single integer $j$ (and thus the feature map $\phi_{q,j}$) specifies what the closed-form linear predictor $B_{q,j}^{(\ell)}$ absorbs first, leaving the named dictionary to model the residual $r_{q,j}^{(\ell)} = h_q^{(\ell)} - B_{q,j}^{(\ell)}$ while componentwise swaps measure what each part drives:\footnote{For instance, appending the immediately preceding token $(q-1)$ raises GPT-2 L1 backbone natural $R^2$ from $40.60\%$ to $44.18\%$ (WikiText-103: $40.72\% \to 44.07\%$). Explicitly naming the reference map $\phi_{q,j}$ makes the baseline--residual split completely falsifiable.}
\begin{itemize}
  \item \textbf{Adjacent-layer backbone ($j=\ell-1$):} Absorbs linear propagation from block $\ell-1$ first so $r_{q,\ell-1}^{(\ell)}$ captures block $\ell$'s incremental residual beyond $\phi_{q,\ell-1}$ (our primary representation and language-modeling setting).
  \item \textbf{Input-embedding backbone ($j=0$):} Absorbs only the static zero-layer bag-of-embeddings projection $B_{q,0}^{(\ell)}$, leaving the residual beyond $\phi_{q,0}$ (where multi-layer contextual disambiguation and structural computation accumulate across blocks $1 \dots \ell$) inside $r_{q,0}^{(\ell)} = E_{\mathcal{S}} w_{\mathcal{S}} + \epsilon_q^{(\ell)}$; our causal experiments directly test how much of this residual is recovered by $E_{\mathcal{S}} w_{\mathcal{S}}$.
\end{itemize}

\subsection{Step 2: Zero-Training Dual-Role Named Dictionary Construction}
\label{sec:method_dict}

\paragraph{Canonical word-name indexing $k = \mathrm{name}(t_s)$.}
To guarantee that every dictionary column corresponds to a reproducible, cross-context lexical identity rather than arbitrary subword fragments, we define a canonical word-name map $k = \mathrm{name}(t_s)$ matching our exact implementation (\Cref{app:method}): on Gemma-2-2B and Llama-3.1-8B, we retain tokens whose surface form matches an optional leading space followed strictly by ASCII letters (\texttt{r" ?[a-zA-Z]+"}), enforce strict left and right word boundaries in context (preventing mid-word subword pieces from entering source replacements), strip leading whitespace, and lowercase to obtain the canonical word name $k \in \mathcal{V}_{\mathrm{canon}}$ (analogous canonical token-surface aggregation is used on GPT-2 Small). Let $I_k = \{(x, s) : \mathrm{name}(t_s(x)) = k,\; (x,s)\text{ boundary-valid}\}$ denote the eligible occurrences of canonical word $k$ across $N_{\mathrm{win}}$ training windows.

\paragraph{On-manifold (same-position real-token) replacement and what the difference retains.}
Throughout this work, we use \emph{on-manifold replacement} strictly in an input-space sense: replacing source token $t_s$ with another real corpus token observed at the exact same window index $s$ rather than zeroing embeddings or injecting synthetic vectors. Specifically, for each eligible occurrence $(x, s) \in I_k$, we draw $M_a$ replacement donor tokens $u_1, \dots, u_{M_a}$ with replacement from the empirical distribution $\mathcal{P}_s(\cdot \mid u \neq t_s)$ of other real corpus tokens observed at position $s$. Holding all other tokens $x_{-s}$ fixed, we execute the frozen Transformer on $x$ and $x_{s\leftarrow u}$ and compute the event-level counterfactual residual shift at readout index $q$:
\begin{equation}
  d_{s,q}^{(\ell, j)}(x, u) \;=\; r_{q,j}^{(\ell)}(x) - r_{q,j}^{(\ell)}(x_{s \leftarrow u})
  \;=\; \big(h_q^{(\ell)}(x) - h_q^{(\ell)}(x_{s \leftarrow u})\big) - \big(B_{q,j}^{(\ell)}(x) - B_{q,j}^{(\ell)}(x_{s \leftarrow u})\big).
  \label{eq:cf_diff}
\end{equation}
Inside each sentence $x$, any additive context background $\beta_q(x_{-s})$ shared by $x$ and $x_{s\leftarrow u}$ cancels identically before pooling (\Cref{prop:per_word_ref} in \Cref{app:method}), while the \emph{direct word effect plus its context-specific interaction} relative to the donor distribution $\mathcal{P}_s$ is retained. Pooling across occurrences therefore yields word $k$'s average on-manifold counterfactual intervention direction, which naturally carries its typical contextual interactions and explains why $e_{\texttt{pine},\mathrm{self}}^{(1)}$ aligns with forest-related \texttt{bark} prompts. Crucially, executing \Cref{eq:forward_chain} once for $x_{s\leftarrow u}$ supplies $h_q^{(\ell)}(x_{s\leftarrow u})$ for \emph{every} depth $\ell$ simultaneously, and under $j=0$ obeys an exact algebraic rebasing identity (\Cref{prop:rebasing}).

\paragraph{Causal dual-role partition and two-stage aggregation.}
Because autoregressive attention separates local token identity from downstream contextual routing, across each $16$-token build window we draw eligible source sites $s \in \{1, \dots, 14\}$ (\texttt{scale\_training\_data.py}) and aggregate \Cref{eq:cf_diff} into two distinct roles per canonical word $k$:
\begin{equation}
  Q_{\mathrm{self}}(s) = \{s\}, \qquad Q_{\mathrm{ctx}}(s) = \{q \in \mathbb{Z} : \max(5, s+1) \le q \le 15\},
  \label{eq:role_sets}
\end{equation}
averaging first across donors and valid readout sites within each occurrence, then equally across all occurrences $(x,s) \in I_k$, followed by $\ell_2$-normalization:
\begin{equation}
  \mu_{k,a}^{(\ell, j)} = \frac{1}{|I_k|} \sum_{(x,s) \in I_k} \frac{1}{M_a |Q_a(s)|} \sum_{m=1}^{M_a} \sum_{q \in Q_a(s)} d_{s,q}^{(\ell, j)}(x, u_m),
  \qquad
  e_{k,a}^{(\ell, j)} = \frac{\mu_{k,a}^{(\ell, j)}}{\norm{\mu_{k,a}^{(\ell, j)}}_2}.
  \label{eq:atom_agg}
\end{equation}
We keep all observed canonical words without frequency pruning (pruning discards rare disambiguators like \texttt{bark}; \Cref{app:ablations}) and control sampling variance via multi-donor averaging: all Gemma-2-2B and Llama-3.1-8B experiments, GPT-2 fixed-sparsity curves (\texttt{fixed\_sparsity.py}), GPT-2 L1 dual-role ablations, and GPT-2 L11 main causal sweeps use $M_{\mathrm{self}}=M_{\mathrm{ctx}}=16$ (\texttt{16/16}), whereas the GPT-2 all-12-layer scaling benchmark and 3-seed residual-SAE controls use $M_{\mathrm{self}}=16, M_{\mathrm{ctx}}=1$ (\texttt{16/1}, taking the first drawn donor for context columns, \texttt{scale\_fit.py}); each table explicitly notes its donor configuration. Stacking all unit atoms forms the static dictionary $E^{(\ell,j)} \in \R^{d \times P}$.

\subsection{Step 3: Deterministic Mutually-Exclusive Gram-OMP with Fixed-Support Ridge}
\label{sec:method_omp}

Given an unseen state $h_q^{(\ell)}$ and residual $r = h_q^{(\ell)} - B_{q,j}^{(\ell)}$, we encode $r \approx E_{\mathcal{S}} w_{\mathcal{S}}$ deterministically with zero neural encoder weights by decoupling \textbf{support discovery} from \textbf{amplitude shrinkage} (\Cref{alg:gram_omp}):
\begin{enumerate}
  \item \textbf{Unregularized mutually-exclusive Gram-OMP.} Using the precomputed Gram matrix $G = E^\top E$ (or memory-bounded residual projections $E^\top r^{(t)}$ when $P$ is very large; \Cref{app:method}), step $t=1,\dots,S$ picks the available column $p_t$ maximizing absolute residual correlation $|c_p|$, adds $p_t$ to $\mathcal{S}$, and \textbf{masks both roles} $\{(k(p_t),\mathrm{self}), (k(p_t),\mathrm{ctx})\}$ from remaining steps so that at most $S$ distinct canonical words are selected.
  \item \textbf{Fixed-support closed-form ridge.} Once $\mathcal{S}$ is frozen, we solve in FP64:
  \begin{equation}
    w_{\mathcal{S}} = (G_{\mathcal{S}\mathcal{S}} + \gamma I)^{-1} E_{\mathcal{S}}^\top r, \qquad \hat{h}_q^{(\ell)} = B_{q,j}^{(\ell)} + E_{\mathcal{S}} w_{\mathcal{S}},
    \label{eq:fixed_support_ridge}
  \end{equation}
  with $\gamma = 0.1396484375$ chosen once on the GPT-2 L1 natural development split (the \emph{largest} penalty retaining $\ge 80\%$ natural-development paired $R^2_{\mathrm{diff}}$ via bisection, \texttt{frozen\_protocol.json}) and reused \emph{strictly frozen} across every layer, budget, task, and model family (GPT-2 Small, Gemma-2-2B, Llama-3.1-8B) with zero gradient updates during dictionary construction or encoding.
\end{enumerate}

\begin{algorithm}[t]
\caption{Deterministic Mutually-Exclusive Gram-OMP with Fixed-Support Ridge Coding}
\label{alg:gram_omp}
\begin{algorithmic}[1]
\Require Target state $h \in \R^d$, frozen backbone $B \in \R^d$, unit dictionary $E \in \R^{d \times P}$ with canonical-name map $k(p)$, per-sentence encoding budget $0 \le S \le \min(d, |\mathcal{V}_{\mathrm{obs}}|)$, frozen ridge $\gamma = 0.1396484375$.
\Ensure Support set $\mathcal{S}$, signed weights $w_{\mathcal{S}} \in \R^{|\mathcal{S}|}$, reconstruction $\hat{h} = B + E_{\mathcal{S}} w_{\mathcal{S}}$.
\State $r^{(0)} \leftarrow h - B$
\If{$S = 0$} \Return $\emptyset,\; \emptyset,\; B$ \EndIf
\State $c^{(0)} \leftarrow E^\top r^{(0)}$, \quad $\mathcal{S} \leftarrow \emptyset$, \quad $\mathcal{A} \leftarrow \{1, \dots, P\}$
\For{$t = 1, \dots, S$}
  \State $p_t \leftarrow \arg\max_{p \in \mathcal{A}} |c^{(t-1)}_p|$ \Comment{Deterministic lowest-index tie-break}
  \State $\mathcal{S} \leftarrow \mathcal{S} \cup \{p_t\}$; \quad $\mathcal{A} \leftarrow \mathcal{A} \setminus \{p \in \mathcal{A} : k(p) = k(p_t)\}$ \Comment{Mask both roles of word $k(p_t)$}
  \State Orthogonalize $E_{\cdot, p_t}$ via two-pass Gram--Schmidt reorthogonalization (CGS2); update $r^{(t)}$ and $c^{(t)}$
\EndFor
\State Solve $(G_{\mathcal{S}\mathcal{S}} + \gamma I) w_{\mathcal{S}} = E_{\mathcal{S}}^\top r^{(0)}$ in FP64 via Cholesky factorization
\State \Return $\mathcal{S},\; w_{\mathcal{S}},\; B + E_{\mathcal{S}} w_{\mathcal{S}}$
\end{algorithmic}
\end{algorithm}

\subsection{Post-Hoc Primal--Dual Causal Verification Interface}
\label{sec:method_causal}

While dictionary construction (\Cref{sec:method_dict}) and sparse encoding (\Cref{sec:method_omp}) are strictly forward-only and gradient-free, verifying which encoded words actually drive a downstream decision requires inspecting the target task's readout geometry. Following \citet{companion2026paper3}, for each task we define a scalar downstream logit margin $m(h_q)$ at the sentence-final readout position oriented positively toward recipient $A$'s true sense or syntactic class; specifically, in six-word polysemy disambiguation (\texttt{causal\_sites.py}), $m(h_q)$ is the difference between the mean logits of two preset single-token answer sets (own-sense minus opposite-sense). Only sentences that the unmodified model already classifies correctly ($m_0 = m(h_A) > 0$) enter the eligible denominator, and an intervention counts as a \emph{flip} whenever the post-edit margin crosses below zero ($m < 0$). Let $g_A = \nabla_{h_q} m(h_A)$ and $v_{A,k} = w_{A,k} e_{k,a(k)}$. We separate:
\begin{itemize}
  \item \textbf{Primal encoding vs.\ dual usage:} amplitude $|w_{A,k}|$, first-order directional derivative $t_{A,k} = g_A^\top v_{A,k}$ (predicting the \emph{signed} single-deletion margin drop $m(h_A) - m(h_A - v_{A,k})$ when deleting $v_{A,k}$, which can be positive or negative; post$-$pre change is $-t_{A,k}$), interference ratio $\rho_{\mathrm{int}} = (\sum_k t_{A,k})^2 / \sum_k t_{A,k}^2$ (which can exceed $1$ when active contributions align in sign), and exact straight-line path integrals~\citep{sundararajan2017axiomatic} $\Phi_k = \int_0^1 \inner{\nabla_h m(a+\tau v)}{v_k}\,d\tau$ summing identically to $m(a+v) - m(a)$. Single-deletion correlation and top-1 hit rates validate local first-order ranking, path-integral closure checks quadrature accuracy along a specified straight-line path, and all multi-term joint edits are evaluated directly by live model replay.
  \item \textbf{Componentwise swaps, word-name edit slots, and precision protocols:} writing $\mathcal{S}_i$ for sentence $i$'s encoded column support of size $S = |\mathcal{S}_i|$, $\mathcal{N}_i = \{k(p) : p \in \mathcal{S}_i\}$ for its set of active canonical word names, and $c_i = E_{\mathcal{S}_i} w_{\mathcal{S}_i}$, we add $\delta_{\mathrm{base}} = B_D - B_A$, $\delta_{\mathrm{code}} = c_D - c_A$, $\delta_{\mathrm{both}} = \delta_{\mathrm{base}} + \delta_{\mathrm{code}}$, $\delta_{\mathrm{res}} = r_D - r_A$, or $\delta_{\mathrm{full}} = h_D - h_A$ to the true recipient state $h_A$ and execute the remaining unmodified blocks. Crucially, swaps are indexed over the \emph{word-name union} $\mathcal{N}_A \cup \mathcal{N}_D$ (\texttt{causal\_terms.py}): if recipient $A$ selects $(\texttt{pine},\mathrm{self})$ and donor $D$ selects $(\texttt{pine},\mathrm{ctx})$, the per-word difference $\Delta v_{\texttt{pine}} = v_{D,\texttt{pine}} - v_{A,\texttt{pine}}$ subtracts the first and adds the second while consuming \textbf{one} word-name edit slot (at $S=64$, $|\mathcal{N}_A \cup \mathcal{N}_D|$ averages $124.9$ distinct word names on Gemma L24 and $123.0$ on Llama L30, \texttt{wide\_candidate\_counts.tsv}). To match released model readout rounding on Gemma-2-2B and Llama-3.1-8B, main componentwise swaps and multi-$K$ swap/deletion budget curves use native \textbf{BF16} suffix replay (\texttt{receivers.py}; GPT-2 uses FP32 throughout). Dedicated \textbf{exact FP32 suffix replay} (casting the frozen upstream hidden state and remaining blocks to FP32; \texttt{precision.py}) is used for single-atom deletion validation and 32-point Gauss--Legendre path-integral closure where BF16 quantization masks $10^{-3}$--$10^{-2}$ logit shifts.
  \item \textbf{Three distinct budget-controlled swap operations on $\mathcal{N}_A \cup \mathcal{N}_D$:} keeping $S = |\mathcal{S}_i|$ for per-sentence encoding support and reserving $K$ for the directed word-name edit budget, we rank per-word candidate differences $\Delta v_k = v_{D,k} - v_{A,k}$ across $k \in \mathcal{N}_A \cup \mathcal{N}_D$ by descending first-order favorability $o_k = -g_A^\top \Delta v_k$ and evaluate three distinct interventions: (i)~\texttt{Top-$K$}, summing the top $K$ ranked word names; (ii)~\texttt{positive\_only}, summing strictly all word names with $o_k > 0$ (whose count varies per sentence); and (iii)~\texttt{all}, summing the entire unguided word-name union $\mathcal{N}_A \cup \mathcal{N}_D$ (which equals $\delta_{\mathrm{code}}$). Each is evaluated both at original displacement norm (\texttt{raw}) and after rescaling every comparator per sentence to the minimum comparator norm (\texttt{equal}). Deletions analogously rank $k \in \mathcal{N}_A$ by descending $t_{A,k}$ and apply $-\sum_{k \in \mathrm{TopK}} v_{A,k}$.
\end{itemize}

\subsection{Comparators, Metrics, and Statistical Protocol}
\label{sec:method_protocol}

We evaluate across GPT-2 Small (124M, $d=768$)~\citep{radford2019language}, Gemma-2-2B ($d=2{,}304$)~\citep{gemmateam2024gemma2}, and Llama-3.1-8B ($d=4{,}096$)~\citep{grattafiori2024llama3} using five strict comparators:
(i)~\textbf{Backbone Only} ($B_{q,j}^{(\ell)}$);
(ii)~\textbf{Native SAE} (GPT-2: 70-epoch TopK-64 SAE, $19{,}088$ cols; Gemma-2-2B: official JumpReLU Gemma Scope~\citep{lieberum2024gemmascope} trained on 4B tokens for 16k and 8B tokens for 65k checkpoints, using \texttt{layer\_23/width\_16k/average\_l0\_38} for standard 16k reconstruction and main causal benchmarks and canonical \texttt{average\_l0\_75} for the blind semantic localization audit so feature IDs align with public Neuronpedia descriptions, \texttt{label\_sources.json}; Llama-3.1-8B: official JumpReLU Llama Scope~\citep{he2024llamascope}, \texttt{L29R-8x} 32k and \texttt{L29R-32x} 131k, whose official replication recipes specify 0.8B and 1.6B tokens respectively);
(iii)~\textbf{Official/SAE Matched}, placing unit-normalized SAE decoder columns onto \emph{our exact backbone $B_{q,j}^{(\ell)}$ and Gram-OMP ridge solver} at matched column width (subsampling fixed random columns without replacement whenever the official decoder exceeds our dictionary width; on the named side Gram-OMP masks the complementary role of each chosen word name, whereas each anonymous SAE column has an independent index, so both dictionaries execute the identical selection rule over their respective valid candidate sets);
(iv)~\textbf{Named Matched} (width-matched CLB; full-width CLB is labeled \texttt{Named} / \texttt{Named Full} in plots and tables), truncating our dual-role CLB dictionary to the SAE's column width $P_{\mathrm{SAE}}$ by prioritizing both roles for the highest-frequency words and single roles for remaining words (\texttt{width\_membership.tsv}; at 8$\times$ standard published width, Llama retains all $26{,}212$ canonical names within $32{,}768$ columns, GPT-2 retains $13{,}603 / 19{,}720$ names within $19{,}088$ columns, and Gemma retains $11{,}676 / 41{,}704$ names within $16{,}384$ columns); and
(v)~\textbf{3-Seed 70-Epoch Residual SAE} (GPT-2 L1, L6, L11), trained directly on $r_q^{(\ell)}$ and evaluated under both its native encoder and matched Gram-OMP.

Reconstruction uses paired-difference $R^2_{\mathrm{diff}} = 1 - \sum_i \norm{\Delta h_i - \Delta \hat{h}_i}_2^2 / \sum_i \norm{\Delta h_i}_2^2$ on two complementary families of differences $\Delta h_i$: (a)~natural held-out pairs constructed by first filtering to single-token ASCII alphabetic words satisfying left and right word boundaries, then pairing occurrences with the \emph{exact same} raw token ID $t_q$ and position $q$ across distinct documents without position reuse (\texttt{freeze\_natural.py}, \texttt{protocol.json}: \textbf{7,505--7,792 distinct-document pairs} per model per corpus across $4{,}096$ windows from $60$ WikiText-2 test articles and $2{,}048$ article-disjoint WikiText-103 confirm articles held out from the WT103 training shard, whereas CE/KL evaluates all $40{,}960$ designated next-token positions per corpus)~\citep{merity2017pointer}, and (b)~24 controlled quartet double-difference panels spanning 8 polysemous words (\texttt{bank} [9 waves], \texttt{bat} [9 waves], \texttt{spring}, \texttt{crane}, \texttt{match}, \texttt{bark}, \texttt{seal}, \texttt{pitcher}). Because each natural pair matches the exact same raw token ID $t_q$ and position $q$ across distinct documents, adding any token-and-position offset $b(t_q, q)$ to every reconstructed state leaves both $\Delta \hat{h}_i$ and $R^2_{\mathrm{diff}}$ identically invariant; the three evaluation families therefore play complementary roles: natural pairs measure contextual state variation for a fixed token and position, controlled quartets further isolate target--cue interaction, and single-position CE/KL tests how replacing the state affects the frozen model's actual next-token distribution. In the 8$\times$ cross-model benchmark (\Cref{sec:exp_fidelity}, \texttt{freeze\_panels.py}), each panel crosses $32$ distinct sentence frames with $32$ cue pairs ($1{,}024$ quartets $= 4{,}096$ sentences per panel, with the nine \texttt{bank}/\texttt{bat} waves sharing frames and cue pairs under crossed frame-and-cue resampling); the earlier GPT-2 L1 construction ablations (\Cref{sec:exp_meaning}) use compact 64-quartet ($256$-sentence) panels. Concretely, continuing our \texttt{bark} example from \Cref{fig:pine_overview}, each quartet fixes a sentence frame and pairs opposite context cues (e.g., \texttt{wood grain} vs.\ \texttt{police dogs}) with the polysemous target \texttt{bark} and a sense-neutral control noun \texttt{subject}, defining the double difference
\begin{equation}
\begin{aligned}
  D \;=\;& \big[h(\text{\texttt{wood grain}},\,\text{\texttt{bark}}) - h(\text{\texttt{police dogs}},\,\text{\texttt{bark}})\big] \\
  &\;-\; \big[h(\text{\texttt{wood grain}},\,\text{\texttt{subject}}) - h(\text{\texttt{police dogs}},\,\text{\texttt{subject}})\big].
\end{aligned}
  \label{eq:double_diff}
\end{equation}
The first bracket measures the full contextual shift induced by changing the prefix cue at \texttt{bark}; the second subtracts out generic prefix-change shift that also occurs on the control noun \texttt{subject}, isolating the \emph{interaction between target-word identity and prefix cue} $D$ against its reconstruction $\hat{D}$. Because all four sentences in a frozen quartet share readout position $q$, identical prefixes per cue, and identical target embeddings across cues, every term of the static input backbone $B_{q,0}^{(\ell)}$ cancels identically inside $D$:
\begin{equation}
  D(B_{q,0}^{(\ell)}) \;=\; 0, \qquad D(\hat{h}_{q,0}^{(\ell)}) \;=\; D(E_{\mathcal{S}} w_{\mathcal{S}}).
  \label{eq:double_diff_zero_base}
\end{equation}
Under $j=0$, reconstructed target--cue interaction is therefore carried entirely by the named lexical code, whereas under an adjacent backbone ($j=\ell-1$) the preceding block already encodes contextualized interaction that $B_{q,\ell-1}^{(\ell)}$ can propagate linearly (\Cref{sec:exp_fidelity}). Language-modeling fidelity ($\Delta\mathrm{CE}$, CE recovery, and forward output KL $D_{\mathrm{KL}}(p_{\mathrm{orig}} \Vert p_{\mathrm{recon}})$) uses single-position KV-isolated replay (verified on GPT-2 Small to max deviation $<2.59\times 10^{-4}$ vs.\ full forward pass; \Cref{app:method}), matching per-position encoding budget $S(x,q) = L_0^{\mathrm{SAE}}(x,q)$ on modern models plus fixed $S=16$ Pareto sweeps. Multi-layer, multi-panel, and multi-budget sweeps report article- or pair-clustered \emph{simultaneous} 95\% confidence intervals, while single-endpoint summaries (\Cref{tab:wide_reversal} wide-decoder contrasts and layered blind semantic localization) report \emph{pointwise} clustered 95\% confidence intervals, alongside Holm-adjusted permutation $p$-values~\citep{holm1979simple} (\Cref{app:stats}); dual training exposure (unique body tokens vs.\ multi-layer shared donor forwards) is logged in \Cref{tab:exposure_ledger}.

\section{Experiments}
\label{sec:experiments}

We organize our empirical evaluation around three core scientific questions rather than chronological model sweeps:
(1)~\emph{What verifiable information do lexically named columns carry?} (\Cref{sec:exp_meaning});
(2)~\emph{How much representation and next-token prediction fidelity survives without gradient training across GPT-2 Small, Gemma-2-2B, and Llama-3.1-8B?} (\Cref{sec:exp_fidelity}); and
(3)~\emph{Which named atoms actually drive downstream syntactic, sentiment, and lexical-disambiguation decisions?} (\Cref{sec:exp_causal}).

\subsection{What Verifiable Information Do Named Lexical Columns Carry?}
\label{sec:exp_meaning}

If a dictionary column is indexed by a canonical word name $k = \mathrm{name}(t_s)$ at construction time without any post-hoc LLM labeling, two foundational questions arise immediately: first, which ingredients of our three-step construction actually create word-grounded geometry rather than generic linear span; and second, can an independent evaluator recognize unseen contexts solely from our raw active word names?

\begin{table}[t]
\centering
\caption{\textbf{Five-level construction ladder and dual-role complementarity on GPT-2 Small Layer~1.} Paired natural reconstruction $R^2_{\mathrm{diff}}$ (\%) on held-out WikiText-2 / WikiText-103 and controlled quartet double-difference $R^2_{\mathrm{diff}}$ (\%) on ninth-batch \texttt{bank} and \texttt{bat}. Combining on-manifold real-token replacement with dual \texttt{self} + \texttt{ctx} roles is essential, and per-word counterfactual referencing yields additional word-dependent reconstruction gains ($+3.28$ pp on \texttt{bank}, $+0.61$ pp on \texttt{bat}, $+1.11$ pp on WT2 over a shared reference).}
\label{tab:l1_ladder}
\small
\begin{tabular}{@{}lcccc@{}}
\toprule
\textbf{L1 Dictionary Construction} & \textbf{WT2 (\%)} & \textbf{WT103 (\%)} & \textbf{\texttt{bank} (\%)} & \textbf{\texttt{bat} (\%)} \\
\midrule
\multicolumn{5}{@{}l}{\emph{Panel A: Construction Ladder (Counterfactual Reference \& Manifold Fidelity)}} \\
(1) Raw occurrence mean (self only) & 66.43 & 66.76 & 22.64 & 36.19 \\
(2) Zero ablation at source position (off-manifold; 99.75\% rank-1) & 42.76 & 42.93 & 5.53 & 7.26 \\
(3) Dual-role residual occurrence mean (same backbone $B$) & 88.69 & 88.97 & 54.91 & 68.70 \\
(4) Shared cross-word replacement reference (16/1) & 88.75 & 89.00 & 55.14 & 68.98 \\
(5a) \textbf{Per-word real-token replacement reference (16/1)} & \textbf{89.86} & \textbf{90.09} & 58.42 & 69.59 \\
(5b) \textbf{Per-word real-token replacement reference (16/16)} & 89.48 & 89.79 & \textbf{58.68} & \textbf{69.88} \\
\midrule
\multicolumn{5}{@{}l}{\emph{Panel B: Dual-Role Complementarity vs.\ Equal-Width Single-Role Duplication}} \\
Self role only ($M=16$) & 78.65 & 79.03 & 46.92 & 63.14 \\
Context role only ($M=16$) & 88.32 & 88.72 & $-10.45$ & 8.39 \\
Two independent Self dictionaries (doubled width) & 79.33 & 79.67 & 48.09 & 63.69 \\
Two independent Context dictionaries (doubled width) & 88.79 & 89.21 & $-9.75$ & 9.88 \\
\textbf{Dual-role Self + Context (16/16, matched 19,088 width)} & 88.68 & 89.04 & 55.58 & 68.33 \\
\textbf{Dual-role Self + Context (16/16, full width)} & \textbf{89.48} & \textbf{89.79} & \textbf{58.68} & \textbf{69.88} \\
\bottomrule
\end{tabular}
\end{table}

\begin{figure}[t]
  \centering
  \includegraphics[width=0.90\linewidth]{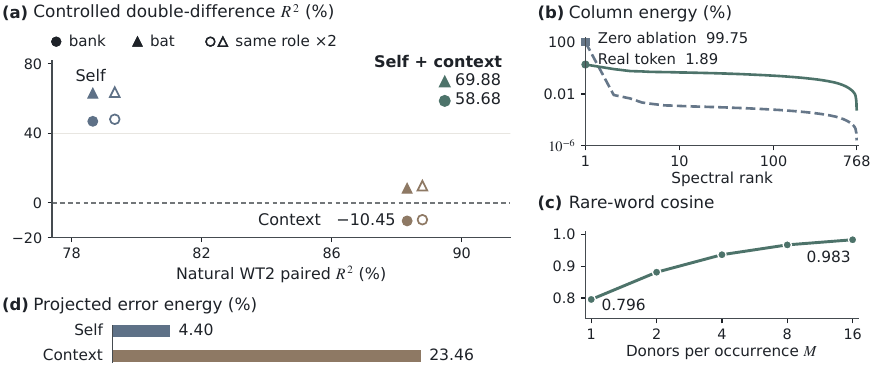}
  \caption{\textbf{Source-role geometry of on-manifold counterfactual construction on GPT-2 Small L1.} (a)~Natural WT2 vs.\ controlled ninth-panel \texttt{bank}/\texttt{bat} $R^2_{\mathrm{diff}}$ ($M=16, S=64$) separates self-only (top-left) and context-only (bottom-right, $-10.45\%$ on \texttt{bank}) from dual-role \texttt{Self + context} (top-right: $58.68\% / 69.88\%$), while doubling width with two independent tables of a single role (open markers) leaves both shortfalls intact. (b)~Zero ablation collapses 99.75\% of uncentered column energy onto rank~1, whereas real-token replacement spreads spectral energy cleanly (1.89\% rank-1 at $M=1$). (c)~Multi-donor averaging ($M=1 \to 16$) stabilizes rare words ($1$--$5$ occurrences, $9{,}148$ words) from median cross-draw cosine $0.796 \to 0.983$. (d)~Projecting the self-only residual error onto each role's leading 64 directions explains $23.46\%$ via context vs.\ $4.40\%$ via self (fixed-support ridge ablations are detailed in the text and \Cref{app:ablations}).}
  \label{fig:l1_geometry}
\end{figure}

\paragraph{1. Isolating each construction ingredient on GPT-2 Small Layer~1.}
\Cref{tab:l1_ladder} and \Cref{fig:l1_geometry} dissect our three-step recipe step by step on GPT-2 L1 ($d=768$):
\begin{itemize}
  \item \textbf{On-manifold replacement eliminates rank-1 collapse.} Zeroing token $t_s$ triggers a shared out-of-distribution shock capturing \textbf{99.75\%} of the dictionary's uncentered second-moment energy, crushing self-role controlled disambiguation to $5.53\% / 7.26\%$ ($1\%$--$2\%$ on earlier batches). Holding the self-only role fixed, replacing $t_s$ with same-position real corpus donors reduces rank-1 energy to \textbf{1.89\%} at $M=1$ (\textbf{1.85\%} at $M=16$) and jumps disambiguation to \textbf{46.92\% / 63.14\%} (with the context role then lifting dual-role \texttt{16/16} to \textbf{58.68\% / 69.88\%}); raising $M$ from $1 \to 16$ drives median cross-draw cosine on rare words ($1$--$5$ occurrences, $9{,}148$ words; fixed occurrence contexts) from $0.796 \to \mathbf{0.983}$ (and same-context context-column resampling cosine from $0.616 \to 0.962$).
  \item \textbf{Per-word counterfactual referencing beats raw and shared means.} Holding backbone, dual roles, and donor count (\texttt{16/1}) fixed, replacing naive residual occurrence averages ($88.69\%$ WT2 / $54.91\%$ \texttt{bank} / $68.70\%$ \texttt{bat}) or a shared cross-word reference ($88.75\% / 55.14\% / 68.98\%$) with our per-word counterfactual reference (\Cref{eq:cf_diff}) reaches $89.86\%$ WT2 ($+1.11$ pp), $58.42\%$ \texttt{bank} (\textbf{+3.28 pp}), and $69.59\%$ \texttt{bat} ($+0.61$ pp; \texttt{16/16} reaches $58.68\% / 69.88\%$). Because the unnormalized column mean satisfies $\mu_{k,a} = \bar{r}_{\mathrm{orig},k,a} - \bar{r}_{\mathrm{repl},k,a}$, these two mechanisms play distinct roles: same-sentence replacement (\Cref{prop:per_word_ref}) gives each individual occurrence an exact counterfactual difference cancelling context-only additive terms, while retaining a source-word-specific replacement reference (rather than a shared cross-word reference) delivers the word-dependent reconstruction gains measured in \Cref{tab:l1_ladder}.
  \item \textbf{Self and context roles are geometrically complementary.} Context-only atoms achieve $88.32\%$ natural $R^2$ but collapse to \textbf{$-10.45\%$} on controlled \texttt{bank} quartets, whereas self-only atoms reach $46.92\%$ on \texttt{bank} but stall at $78.65\%$ on natural text. Doubling width via two independent context tables leaves \texttt{bank} at $-9.75\%$, while pairing one self and one context table jumps to \textbf{58.68\%} ($55.58\%$ at matched $19{,}088$ width). Geometrically, $23.46\%$ of pure-self residual error projects onto the top-64 context directions vs.\ only $4.40\%$ onto the top-64 self directions, and natural encodings allocate $\approx 38$ context and $\approx 26$ self slots out of $S=64$.
  \item \textbf{Fixed-support ridge tames collinear blow-up.} In our early context-only diagnostic, unregularized OMP inflates the median atom-length-to-target ratio to $8.26$ ($42.18\%$ net cancellation), vs.\ $6.21$ under 4-step ridge and $3.71$ for native SAE (each normalized by its own target norm; under the common denominator $\norm{h-B}_2$, native SAE is $17.80$). Most directly, holding the 64-word OMP support completely fixed on that context-only dictionary and applying closed-form ridge alone (development-split $\gamma = 0.4482421875$) flips held-out fourth-batch \texttt{bank} from $-69.78\% \to +28.06\%$ and \texttt{bat} from $-182.51\% \to +5.92\%$ while retaining $79.88\%$ natural $R^2$ (\Cref{app:ablations}; our final dual-role pipeline freezes $\gamma = 0.1396484375$).
\end{itemize}

\paragraph{2. Do the word names genuinely bind to real word identity, or merely span a subspace?}
We test word-identity specificity across four escalating controls spanning all three architectures:
\begin{enumerate}
  \item \textbf{Displacement rotations and position-matched token-relabeling rebuilds.} On 2$\times$ GPT-2 Small L1, all six extended polysemous words individually beat \textbf{31/31} random orthogonal displacement rotations (6-word Holm $p=0.1875$, per-word $p=0.03125$) and \textbf{255/255} position-matched token-relabeling full dictionary rebuilds (6-word Holm $p=0.02344$; \texttt{randomization\_controls.tsv}). On Gemma-2-2B L24 and Llama-3.1-8B L30, scaling from $1\times \to 8\times$ reveals a clean two-regime separation: controlled word-sense panels separate word identity early: already at $1\times$, Llama L30 sweeps all \textbf{8/8} controlled words at $31/31$ (Gemma L24: $6/8$ at $31/31$, with \texttt{spring} $30/31$ and \texttt{crane} $29/31$) even while both models' natural WT2/WT103 reconstructions sit at $0/31$. Scaling to $4\times$ pushes Llama L30 to \textbf{10/10 at 31/31} (Gemma L24: $9/10$, with \texttt{spring} $30/31$), and at $8\times$ \textbf{both Gemma L24 and Llama L30 sweep all 10/10 endpoints at 31/31}, showing that controlled disambiguation exposes lexical identity at low data while broad natural reconstruction separates once sampling noise is averaged down.
  \item \textbf{Frozen-model contextual substitutability.} Ranking the top-10 active self-role words by $|w|$ (excluding the target word itself and keeping single-token readout candidates, \texttt{scale\_substitutes.py}) and computing their frequency-matched log-probability percentiles on the frozen model's prefix preceding the target word yields significantly higher percentiles under the matching vs.\ opposite sense prompt: GPT-2 L1 ninth-batch \texttt{bank} $+3.91\;[1.98, 6.00]$ and \texttt{bat} $+1.88\;[0.03, 3.85]$; and on the 8$\times$ expanded panels ($1{,}024$ quartets/panel, \texttt{bank\_09}, \texttt{bat\_09}, plus the six extended words), \textbf{8/8} significant word wins on Gemma L2, Gemma L24, and Llama L30, vs.\ \textbf{5/8} on Llama L2 (\texttt{bank}, \texttt{bat}, \texttt{spring}, \texttt{match}, \texttt{pitcher}; $3/8$ at $1\times$, and $1/8$ in the earlier 128-receiver audit, previewing the early-layer boundary analyzed in \Cref{sec:exp_fidelity}).
  \item \textbf{2,048-pair single-feature blind semantic localization audit (zero labeling vs.\ Neuronpedia public descriptions).} Selecting the single active column $p$ in recipient $A$ maximizing $|w_{A,p}| - |w_{B,p}|$ independently for each representation (treating absent columns in $B$ as $0$, using both contexts' activations during selection; \texttt{scale\_semantic.py}), a frozen judge (Gemma-2-2B-IT) compares the two complete ``feature-selection + descriptor'' pipelines on two held-out contexts, blinded between our raw canonical word name $k(p)$ and the matching public Neuronpedia SAE description (\texttt{label\_sources.json}; Gemma L24 canonical \texttt{average\_l0\_75}). Averaging the judge's oriented A/B logit difference across both context presentation orders (\texttt{label\_audit.py}; \Cref{app:stats}), this order-debiased two-order localization score reaches $\sim 70\%$ on both deep layers from a single unannotated word (\textbf{70.51\%} vs.\ $76.95\%$ on Gemma L24; \textbf{70.65\%} vs.\ $77.00\%$ on Llama L30; raw two-order agreement is low for both sides ($31/1{,}024$ vs.\ $57/1{,}024$ Gemma, $22/1{,}024$ vs.\ $92/988$ Llama), so the score reflects the mean oriented preference across orders; pooled Gemma L2+L24 \textbf{69.82\%} vs.\ $72.68\%$, difference $-2.86$ pp $[-7.26, +1.81]$). Crucially, post-hoc stratification of the 8$\times$ deep pairs (\Cref{tab:blind_strat}) shows that the $\sim 6.4$-pp overall gap concentrates where the selected word appears in \emph{both} contexts, almost always the shared polysemous target word itself ($255/258$ Gemma, $231/233$ Llama; $-30.62 / -25.75$ pp vs.\ public descriptions). When the selected word is \textbf{absent from both contexts} (directly extending \Cref{fig:pine_overview}'s \texttt{pine}-on-\texttt{bark} across $869$ distinct pairs), a single unannotated word reaches \textbf{81.20\%} vs.\ $79.99\%$ on Gemma L24 ($+1.21$ pp $[-5.35, +7.69]$) and \textbf{76.95\%} vs.\ $78.52\%$ on Llama L30 ($-1.57$ pp $[-7.79, +4.51]$), within $<2$ pp in point estimate of public multi-word descriptions on the exact same pairs.
\end{enumerate}

Comparing the two sampled depths reveals a sharp cross-architecture early-vs.-late contrast: at deep layers both models localize $\sim 70\%$ of contexts from a single bare word ($70.51\%$ Gemma L24; $70.65\%$ Llama L30), whereas at the sampled early layer L2 Gemma already sits near its deep level ($69.14\%$ vs.\ $68.41\%$, $+0.73$ pts $[-5.91, +7.82]$) while Llama shows a large early-to-late separation, scoring only \textbf{56.30\%} vs.\ $75.20\%$ at L2 ($-18.90$ pts $[-25.71, -11.93]$; \texttt{label\_localization\_by\_layer.tsv}), directly paralleling its $5/8 \to 8/8$ rise in 8$\times$ contextual substitutability ($1/8$ on the earlier 128-receiver split).

\subsection{How Much State and Language-Modeling Fidelity Survives Without Training?}
\label{sec:exp_fidelity}

Having verified that our named columns encode genuine lexical identity, we confront SAEs directly on their home turf: paired hidden-state reconstruction ($R^2_{\mathrm{diff}}$), fine-grained 24-panel polysemy disambiguation, and single-position KV-isolated language-modeling fidelity ($\Delta\mathrm{CE}$, CE recovery, and output KL) across GPT-2 Small (124M), Gemma-2-2B (vs.\ Gemma Scope), and Llama-3.1-8B (vs.\ Llama Scope), measuring both total system performance and the lexical code's marginal error reduction beyond the linear backbone $B$. Each comparator isolates a distinct factor: Native SAE compares the full end-to-end system; Official/SAE Matched isolates dictionary column quality under identical backbone, width, and Gram-OMP solver; and the 3-seed Residual SAE tests gradient optimization directly on our exact residual $r_q^{(\ell)}$.

\begin{table}[t]
\centering
\caption{\textbf{All-12-layer GPT-2 Small benchmark at 8$\times$ (196,608 windows, \texttt{16/1} donors, $S=64$, adjacent backbone).} Natural WT2/WT103 $R^2_{\mathrm{diff}}$ (\%), 24-panel mean $R^2_{\mathrm{diff}}$ (\%, equal-weighted across 24 panels), and KV-isolated WT2 $\Delta\mathrm{CE}$ (nats/token), CE recovery (\%), and output KL. Columns ``Match $\Delta$'' report our width-matched ($19{,}088$) minus SAE-matched ($19{,}088$) gap under identical backbone and Gram-OMP solver; all 24 natural and 288 controlled matched contrasts have simultaneous 95\% CI strictly $>0$.}
\label{tab:gpt2_12layer}
\scriptsize
\setlength{\tabcolsep}{3.6pt}
\resizebox{\linewidth}{!}{%
\begin{tabular}{@{}cccccccccccc@{}}
\toprule
\textbf{Layer} & \textbf{Base} & \multicolumn{2}{c}{\textbf{WT2 $R^2$ (\%)}} & \textbf{Match $\Delta$} & \multicolumn{2}{c}{\textbf{24-Panel Mean (\%)}} & \textbf{Match 24-Pan} & \multicolumn{2}{c}{\textbf{WT2 $\Delta$CE (Rec \%)}} & \multicolumn{2}{c}{\textbf{WT2 KL}} \\
\cmidrule(lr){3-4}\cmidrule(lr){6-7}\cmidrule(lr){9-10}\cmidrule(lr){11-12}
 & \textbf{WT2} & \textbf{Named} & \textbf{Native} & \textbf{WT2 / 103} & \textbf{Named} & \textbf{Native} & \textbf{Named vs.\ SAE} & \textbf{Named} & \textbf{Native} & \textbf{Named} & \textbf{Native} \\
\midrule
L1  & 37.87 & \textbf{88.94} & 72.77 & $+9.02 / +9.54$ & \textbf{70.61} & 33.59 & \textbf{67.23} vs.\ 5.62  & \textbf{$-0.0032$} (100.10) & $+0.0281$ (99.10) & \textbf{0.0027} & 0.0411 \\
L2  & 63.58 & \textbf{91.95} & 74.64 & $+3.97 / +4.14$ & \textbf{83.26} & 36.34 & \textbf{81.15} vs.\ 61.70 & \textbf{$-0.0049$} (100.19) & $+0.0322$ (98.73) & \textbf{0.0022} & 0.0507 \\
L3  & 60.99 & \textbf{91.79} & 77.53 & $+0.98 / +1.06$ & \textbf{84.94} & 36.05 & \textbf{82.94} vs.\ 72.81 & \textbf{$-0.0059$} (100.25) & $+0.0304$ (98.73) & \textbf{0.0044} & 0.0612 \\
L4  & 70.82 & \textbf{93.62} & 76.26 & $+0.79 / +0.82$ & \textbf{87.56} & 28.20 & \textbf{86.24} vs.\ 79.91 & \textbf{$-0.0042$} (100.17) & $+0.0414$ (98.32) & \textbf{0.0052} & 0.0818 \\
L5  & 79.58 & \textbf{95.27} & 74.19 & $+0.99 / +1.02$ & \textbf{90.02} & 25.89 & \textbf{89.11} vs.\ 84.48 & \textbf{$-0.0038$} (100.16) & $+0.0523$ (97.80) & \textbf{0.0053} & 0.1062 \\
L6  & 81.46 & \textbf{95.72} & 73.22 & $+0.97 / +0.98$ & \textbf{90.73} & 23.81 & \textbf{89.81} vs.\ 85.79 & \textbf{$-0.0065$} (100.28) & $+0.0547$ (97.65) & \textbf{0.0062} & 0.1181 \\
L7  & 83.86 & \textbf{96.15} & 72.22 & $+1.04 / +1.06$ & \textbf{91.70} & 23.78 & \textbf{90.91} vs.\ 87.18 & \textbf{$-0.0066$} (100.27) & $+0.0676$ (97.18) & \textbf{0.0067} & 0.1382 \\
L8  & 84.52 & \textbf{96.35} & 71.37 & $+1.02 / +1.06$ & \textbf{92.58} & 26.90 & \textbf{91.80} vs.\ 87.69 & \textbf{$-0.0065$} (100.27) & $+0.0802$ (96.65) & \textbf{0.0082} & 0.1661 \\
L9  & 84.73 & \textbf{96.49} & 71.56 & $+0.92 / +0.94$ & \textbf{91.53} & 19.97 & \textbf{90.64} vs.\ 86.29 & \textbf{$-0.0056$} (100.23) & $+0.1040$ (95.83) & \textbf{0.0094} & 0.1952 \\
L10 & 85.95 & \textbf{96.78} & 72.28 & $+0.77 / +0.79$ & \textbf{91.63} & 16.97 & \textbf{90.77} vs.\ 86.65 & \textbf{$-0.0028$} (100.11) & $+0.1287$ (95.22) & \textbf{0.0109} & 0.2154 \\
L11 & 87.25 & \textbf{97.02} & 72.50 & $+0.70 / +0.72$ & \textbf{90.49} & 15.43 & \textbf{89.50} vs.\ 85.41 & \textbf{$-0.0008$} (100.03) & $+0.1623$ (94.32) & \textbf{0.0143} & 0.2540 \\
L12 & 89.79 & \textbf{98.04} & 76.48 & $+0.46 / +0.47$ & \textbf{91.71} & 18.32 & \textbf{90.87} vs.\ 87.53 & \textbf{$+0.0097$} (99.69)  & $+0.2659$ (91.52) & \textbf{0.0186} & 0.3582 \\
\bottomrule
\end{tabular}
}
\end{table}

\begin{figure}[t]
  \centering
  \begin{subfigure}[b]{0.54\linewidth}
    \includegraphics[width=\linewidth]{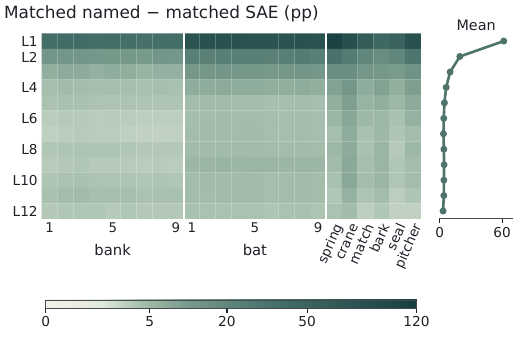}
    \caption{8$\times$ matched named minus SAE across 24 crossed panels (GPT-2)}
  \end{subfigure}
  \hfill
  \begin{subfigure}[b]{0.44\linewidth}
    \includegraphics[width=\linewidth]{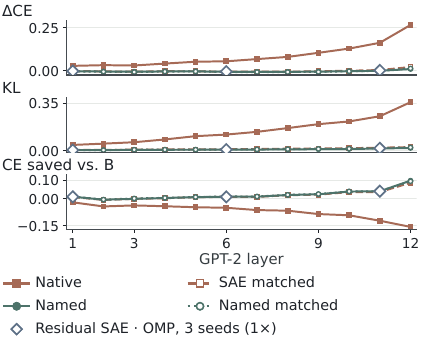}
    \caption{8$\times$ WT2 KV-isolated CE and KL fidelity (40,960 pos.)}
  \end{subfigure}
  \caption{\textbf{All-12-layer controlled disambiguation and LM fidelity on GPT-2 Small (8$\times$).} (a)~Heatmap values plot the exact 8$\times$ 1,024-quartet crossed-panel gains (\texttt{Named Matched - SAE Matched}, $19{,}088$ cols, rendered on a power-$0.4$ color scale with the 24-panel layer mean trace at right; row averages match \Cref{tab:gpt2_12layer}, spanning $+2.35$ pp to $+111.10$ pp at L1 \texttt{spring}, with 288/288 simultaneous 95\% CIs $>0$, replicating the 288/288 sweep also observed on historical 64-quartet panels). Against the 70-epoch \emph{native} SAE at 8$\times$ (\Cref{tab:gpt2_12layer}), our dictionary opens an average lead of $+64.41$ pp (8-word equal-weight: $85.97\%$ vs.\ $21.56\%$) / $+62.63$ pp (24-panel equal-weight: $88.06\%$ vs.\ $25.44\%$). (b)~Single-position KV-isolated WT2 replay ($40{,}960$ positions, nats/token; open diamonds mark the mean of three 1$\times$ residual-SAE dictionaries under matched OMP at L1/L6/L11) cuts output KL by $13.88\times$--$23.02\times$ across depth vs.\ native SAE (minimum at L3).}
  \label{fig:gpt2_depth}
\end{figure}

\paragraph{1. GPT-2 Small: 1/8-window breakthrough, 360/360 all-depth sweep, and double-difference error geometry.}
Even using only \textbf{3,072 windows} ($1/8$ of the SAE's base corpus, zero gradient updates) across three disjoint draws, our full system beats the 70-epoch \emph{native} SAE on \textbf{72/72} natural endpoints per draw (12 layers $\times$ 2 natural corpora [WT2, WT103] $\times$ 3 metrics [$R^2$, CE, KL]; \textbf{216/216} simultaneous 95\% CIs $>0$, \texttt{gpt2\_3072\_three\_draws\_joint.tsv}), while at the same tiny budget L1's 26-endpoint mix (2 natural $R^2$ + 24 controlled panels) wins $16/26$, $16/26$, and $21/26$ across the three draws (\texttt{gpt2\_L1\_budget\_counts.tsv}), showing that natural LM fidelity stabilizes far earlier than per-word controlled disambiguation. In a separate matched-backbone+OMP decoder control on the primary 3,072-window draw, our narrower $11{,}672$-column dictionary still leads the full-data 70-epoch $19{,}088$-column SAE decoder on \textbf{6/6 $R^2$} (all 6 CIs $>0$: L1 WT2 $+13.14$ pp, WT103 $+13.50$ pp; L6 $+0.74$ pp; L11 $+0.45/+0.48$ pp), \textbf{6/6 KL} (4/6 CIs $>0$; L1 spans zero), and \textbf{5/6 CE} (lone point-estimate exception: L6 WT103; 5/6 CE CIs span zero; \Cref{tab:gpt2_3072_control}).

At $8\times$ (\Cref{tab:gpt2_12layer} and \Cref{fig:gpt2_depth}), our dictionary sweeps \textbf{360/360} endpoints from $4\times$ onward (where the single $1\times$ exception, L1 \texttt{crane}, turns positive at $+2.75$ pts and reaches $+4.59$ pts at $8\times$). Controlled polysemy reconstruction leads the native SAE by \textbf{+64.41 pts} equal-weighted across the 8 words ($85.97\%$ vs.\ $21.56\%$; \textbf{+62.63 pts} equal-weighted across all 24 panels: $88.06\%$ vs.\ $25.44\%$), output KL falls \textbf{13.88$\times$--23.02$\times$} across L1--L12 (minimum at L3; L12 $0.0186$ vs.\ $0.3582$), and even at L12 ($>97.5\%$) our $+0.46/+0.47$ pt matched-width gain cuts remaining squared error by $\approx 19\%$.

Beyond total wins over native SAEs, \Cref{eq:double_diff_zero_base} lets us measure how much controlled error our 64 named words eliminate \emph{on top of} the linear backbone (\texttt{gpt2\_error\_geometry.tsv}): across the 24 official 8$\times$ panels, backbone-only double-difference $R^2$ is numerically \textbf{0.00\% at L1} ($j=0$, where 64 named words lift 24-panel mean to \textbf{70.61\%}), rising under adjacent backbones to \textbf{47.16\% at L2}, \textbf{81.96\% at L6}, and \textbf{76.36\% at L12}. Even when the previous block already passes strong contextualized interaction, adding 64 named words lifts 24-panel mean to \textbf{90.73\% at L6} and \textbf{91.71\% at L12}, eliminating \textbf{48.61\%} (nearly half) and \textbf{64.94\%} (nearly two-thirds) of the backbone's remaining controlled error, and improving over the backbone on \textbf{285/288} layer$\times$panel cells (the only three exceptions are \texttt{crane} at L7, L9, and L10). Complementing this, true-state linear sense probes across the 24 panels confirm abundant readable signal in the unmodified model (L1 $99.54\%$ two-contrast paired ordering / $92.60\%$ single target--control contrast classification; L3--L11 $99.96\%$--$100.00\%$ / $93.91\%$--$95.69\%$, \texttt{scale\_panel\_geometry.py}, \Cref{app:ext_recon}), and across all seven layers L6--L12 our reconstructions achieve a \textbf{projected gain along the true double-difference direction} $g = \inner{D}{\hat{D}}/\norm{D}_2^2$ with 24-panel layer means in \textbf{0.9361--0.9555} (peaking at L7) and individual layer$\times$panel values across all 168 cells in \textbf{0.9251--0.9652} (L12 \texttt{bat\_01} to L7 \texttt{bark}; panel-mean squared gain error $0.20\%$--$0.42\%$, leaving $95.0\%$--$97.6\%$ of remaining squared error unexplained by any single uniform per-panel scalar $g$).

\begin{table}[t]
\centering
\caption{\textbf{Strictest gradient-trained baseline: 3-seed 70-epoch Residual SAEs trained directly on our exact residual $r_q^{(\ell)}$ at L1, L6, and L11 (GPT-2 Small, \texttt{16/1} donors, matched $19{,}088$ width).} \emph{Top (1$\times$ equal corpus):} when both our CLB and the 3-seed residual SAE use the \emph{exact same} $24{,}576$ training windows, backbone, width, and Gram-OMP solver, our CLB already wins \textbf{71/72} controlled panels (lone exception: L1 \texttt{crane}). \emph{Bottom (8$\times$ expanded CLB):} scaling the shared backbone and our CLB to $196{,}608$ windows (while the 3-seed residual SAEs are trained on $24{,}576$ windows of that residual, \texttt{targets.json}) widens panel margins further while keeping 71/72 (\texttt{residual+OMP}) and 72/72 (\texttt{residual+native}) wins.}
\label{tab:gpt2_3seed}
\scriptsize
\setlength{\tabcolsep}{3.6pt}
\resizebox{\linewidth}{!}{%
\begin{tabular}{@{}lllccccc@{}}
\toprule
\textbf{Regime} & \textbf{Layer} & \textbf{3-Seed Residual SAE Comparator} & \textbf{WT2 $R^2$ (\%)} & \textbf{WT103 $R^2$ (\%)} & \textbf{24-Panel Mean (\%)} & \textbf{$\Delta$ 24-Panel} & \textbf{Panel Wins} \\
\midrule
\textbf{1$\times$ Equal} & L1  & Residual SAE + Matched OMP & \textbf{86.48} vs.\ 84.26 ($+2.22$) & \textbf{86.10} vs.\ 83.71 ($+2.38$) & \textbf{62.79} vs.\ 51.49 & $+11.30$ & \textbf{23 / 24} \\
\textbf{Corpus}          & L6  & Residual SAE + Matched OMP & 95.08 vs.\ \textbf{95.57} ($-0.49$) & 95.09 vs.\ \textbf{95.58} ($-0.49$) & \textbf{89.24} vs.\ 87.33 & $+1.91$  & \textbf{24 / 24} \\
(24,576 win.)            & L11 & Residual SAE + Matched OMP & 96.52 vs.\ \textbf{96.66} ($-0.14$) & 96.48 vs.\ \textbf{96.61} ($-0.13$) & \textbf{88.79} vs.\ 86.98 & $+1.81$  & \textbf{24 / 24} \\
\midrule
\multirow{6}{*}{\shortstack[l]{8$\times$ Named\\(196,608 win.)}} & \multirow{2}{*}{L1}  & Residual SAE + Native Enc. & \textbf{87.01} vs.\ 77.00 ($+10.01$) & \textbf{86.59} vs.\ 76.06 ($+10.53$) & \textbf{67.23} vs.\ 29.29 & $+37.95$ & \textbf{24 / 24} \\
                                 &                      & Residual SAE + Matched OMP & \textbf{87.01} vs.\ 85.56 ($+1.45$)  & \textbf{86.59} vs.\ 85.02 ($+1.57$)  & \textbf{67.23} vs.\ 52.57 & $+14.66$ & \textbf{23 / 24} \\
                                 & \multirow{2}{*}{L6}  & Residual SAE + Native Enc. & \textbf{95.03} vs.\ 90.05 ($+4.98$)  & \textbf{95.05} vs.\ 90.11 ($+4.94$)  & \textbf{89.81} vs.\ 78.25 & $+11.56$ & \textbf{24 / 24} \\
                                 &                      & Residual SAE + Matched OMP & 95.03 vs.\ \textbf{95.66} ($-0.63$)  & 95.05 vs.\ \textbf{95.67} ($-0.62$)  & \textbf{89.81} vs.\ 87.54 & $+2.27$  & \textbf{24 / 24} \\
                                 & \multirow{2}{*}{L11} & Residual SAE + Native Enc. & \textbf{96.56} vs.\ 92.57 ($+3.99$)  & \textbf{96.52} vs.\ 92.47 ($+4.06$)  & \textbf{89.50} vs.\ 80.28 & $+9.22$  & \textbf{24 / 24} \\
                                 &                      & Residual SAE + Matched OMP & 96.56 vs.\ \textbf{96.74} ($-0.18$)  & 96.52 vs.\ \textbf{96.69} ($-0.17$)  & \textbf{89.50} vs.\ 87.27 & $+2.23$  & \textbf{24 / 24} \\
\bottomrule
\end{tabular}
}
\end{table}

\paragraph{2. Equal-corpus 71/72 win and L6 CE--KL divergence against 3-seed 70-epoch Residual SAEs (L1/L6/L11).}
To eliminate both backbone and corpus-size confounds simultaneously, we trained 3-seed 70-epoch SAEs \emph{directly on our exact residual $r_q^{(\ell)}$} at L1, L6, and L11 (\Cref{tab:gpt2_3seed}). Crucially, \textbf{already at 1$\times$ equal corpus}, where both our CLB and the 3-seed residual SAE see the \emph{exact same} $24{,}576$ training windows, $19{,}088$ columns, backbone, and Gram-OMP solver, our CLB wins \textbf{71/72 controlled disambiguation panels} (L1 $23/24$ [$+11.30$ pts, lone exception \texttt{crane}], L6 $24/24$ [$+1.91$ pts], L11 $24/24$ [$+1.81$ pts]; plus $+2.22 / +2.38$ pts on L1 WT2/WT103), while the 70-epoch natural-MSE residual SAE edges ahead by just $0.49$ pts (L6) and $0.14$ pts (L11) on natural $R^2$. Inspecting all three metrics together at \textbf{L6} (natural paired $R^2_{\mathrm{diff}}$ over $7{,}695$ WT2 and $7{,}792$ WT103 distinct-document pairs alongside CE and forward KL $D_{\mathrm{KL}}(p_{\mathrm{orig}} \Vert p_{\mathrm{recon}})$ over all $40{,}960$ KV-isolated positions per corpus; \texttt{language\_model.tsv}) reveals a sharper distinction than a single fidelity ranking: the 3-seed residual SAE better preserves within-$(t_q, q)$ cross-context state differences (WT2/WT103 $R^2_{\mathrm{diff}}$: $95.57\% / 95.58\%$ vs.\ $95.08\% / 95.09\%$) and stays closer to the unperturbed model's full output distribution across all three seeds (WT2 KL $0.00644$ vs.\ $0.00716$; WT103 KL $0.00622$ vs.\ $0.00690$), whereas our CLB assigns significantly higher average log-probability to the \emph{actual corpus next token} on both corpora (WT2 CE \textbf{5.14308} vs.\ $5.14504$, $+0.00197$ nats/token, 6-endpoint Bonferroni simultaneous 95\% CI $[+0.00068, +0.00318]$; WT103 CE \textbf{5.14074} vs.\ $5.14280$, $+0.00206$, $[+0.00082, +0.00338]$; the remaining four L1/L11 CE contrasts are slightly positive with intervals spanning zero) while sweeping \textbf{24/24} controlled sense-disambiguation panels. Because CE and KL traverse the exact same frozen LM readout, this single-layer control demonstrates that matching within-$(t_q, q)$ state differences and the unperturbed output distribution ($R^2_{\mathrm{diff}}$/KL) versus preserving ground-truth next-token and semantic signal (CE/24-panel disambiguation) can separate cleanly under identical data and solver. Scaling our CLB to $8\times$ widens controlled margins to $+14.66 / +2.27 / +2.23$ pts (and $72/72$ panels against the native residual SAE encoder, $+9.2$ to $+38.0$ pts).

\begin{table}[t]
\centering
\caption{\textbf{Modern 2B/8B main benchmark at 8$\times$ (524,288 windows, per-position matched encoding budget $S(x,q)=L_0^{\mathrm{SAE}}(x,q)$, adjacent backbone).} Our CLB (\texttt{Named}) beats Gemma Scope across all 4 depths ($+19.9$ to $+28.5$ pts WT2 $R^2$; $3.3\times$--$8.8\times$ lower KL) and beats Llama Scope overwhelmingly at L10/L20/L30 ($+28.9$ to $+36.8$ pts WT2 $R^2$; $5.8\times$--$10.7\times$ lower KL), while cleanly documenting the early-layer boundary at Llama L2.}
\label{tab:modern_main}
\scriptsize
\setlength{\tabcolsep}{3.5pt}
\resizebox{\linewidth}{!}{%
\begin{tabular}{@{}lcccccccccc@{}}
\toprule
\textbf{Model / Layer} & \textbf{Mean} & \textbf{Base} & \multicolumn{2}{c}{\textbf{WT2 $R^2$ (\%)}} & \multicolumn{2}{c}{\textbf{WT103 $R^2$ (\%)}} & \multicolumn{2}{c}{\textbf{24-Panel Mean (\%)}} & \textbf{WT2 $\Delta$CE (Rec \%)} & \textbf{WT2 KL} \\
\cmidrule(lr){4-5}\cmidrule(lr){6-7}\cmidrule(lr){8-9}
 & $L_0$ & \textbf{WT2} & \textbf{Named} & \textbf{Native} & \textbf{Named} & \textbf{Native} & \textbf{Named} & \textbf{Native} & \textbf{Named vs.\ Native} & \textbf{Named vs.\ Native} \\
\midrule
Gemma L2  & 45.4 & 57.11 & \textbf{76.65} & 56.76 & \textbf{76.65} & 56.27 & \textbf{56.37} & 25.71 & \textbf{$+0.0086$} (99.74) vs.\ $+0.0297$ (99.12) & \textbf{0.0127} vs.\ 0.0421 \\
Gemma L8  & 79.2 & 75.46 & \textbf{88.51} & 65.43 & \textbf{88.35} & 65.14 & \textbf{85.11} & 55.89 & \textbf{$-0.0037$} (100.12) vs.\ $+0.0421$ (98.66) & \textbf{0.0085} vs.\ 0.0395 \\
Gemma L16 & 38.6 & 81.21 & \textbf{88.14} & 63.67 & \textbf{87.98} & 63.38 & \textbf{85.64} & 47.40 & \textbf{$+0.0047$} (99.87) vs.\ $+0.1450$ (96.10) & \textbf{0.0162} vs.\ 0.1262 \\
Gemma L24 & 35.2 & 91.16 & \textbf{94.40} & 65.95 & \textbf{94.35} & 65.62 & \textbf{88.74} & 35.01 & \textbf{$+0.0450$} (99.30) vs.\ $+0.4133$ (93.61) & \textbf{0.0385} vs.\ 0.3406 \\
\midrule
Llama L2  & 51.6 & 52.60 & 70.59 & \textbf{73.44} & 70.52 & \textbf{73.37} & \textbf{29.49} & 21.75 & \textbf{$+0.0338$} (99.23) vs.\ $+0.0398$ (99.09) & 0.0835 vs.\ \textbf{0.0615} \\
Llama L10 & 53.0 & 79.37 & \textbf{84.42} & 50.21 & \textbf{84.25} & 50.20 & \textbf{80.88} & 35.87 & \textbf{$-0.0074$} (100.21) vs.\ $+0.0430$ (98.78) & \textbf{0.0096} vs.\ 0.0737 \\
Llama L20 & 46.4 & 88.20 & \textbf{91.31} & 62.39 & \textbf{91.23} & 62.37 & \textbf{87.07} & 39.35 & \textbf{$+0.0252$} (99.33) vs.\ $+0.1668$ (95.54) & \textbf{0.0319} vs.\ 0.1862 \\
Llama L30 & 46.0 & 94.37 & \textbf{95.75} & 58.96 & \textbf{95.71} & 58.89 & \textbf{92.75} & 27.51 & \textbf{$+0.0390$} (99.39) vs.\ $+0.4227$ (93.42) & \textbf{0.0359} vs.\ 0.3849 \\
\bottomrule
\end{tabular}
}
\end{table}

\begin{figure}[t]
  \centering
  \begin{subfigure}[b]{\linewidth}
    \includegraphics[width=\linewidth]{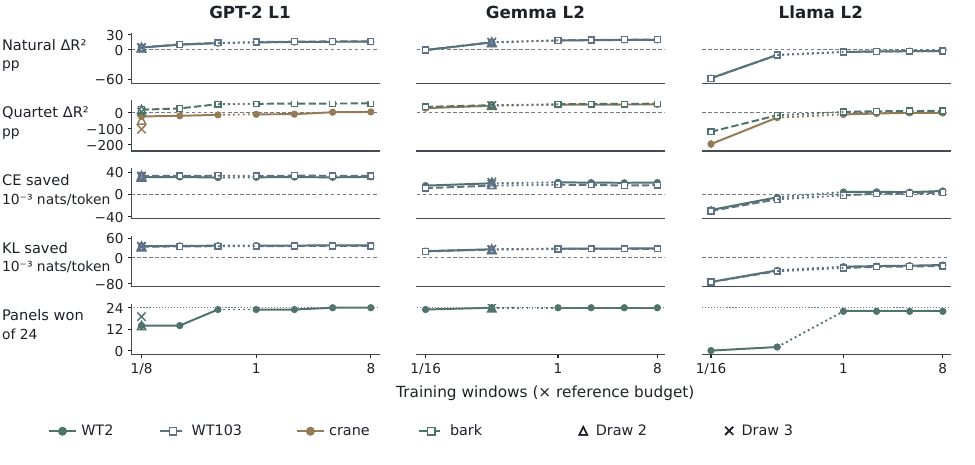}
    \caption{Sample efficiency across GPT-2 L1, Gemma-2-2B L2, and Llama-3.1-8B L2 (ref.: 24,576 / 65,536 windows)}
  \end{subfigure}
  \vspace{4pt}
  \begin{subfigure}[b]{\linewidth}
    \includegraphics[width=\linewidth]{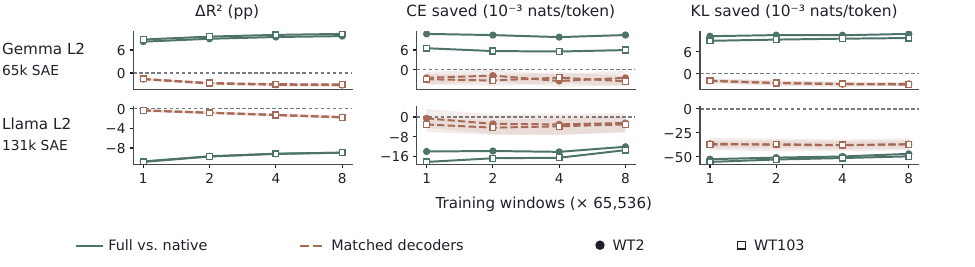}
    \caption{Early-layer L2 boundary vs.\ 65k Gemma Scope and 131k Llama Scope checkpoints}
  \end{subfigure}
  \caption{\textbf{Cross-scale sample efficiency and early-layer ultra-wide boundary.} (a)~CLBs beat official SAEs across orders of magnitude fewer unique corpus tokens (dotted connectors join sub-$1\times$ draws to the nested $1\times$--$8\times$ series; triangles/crosses mark independent draws; CE and KL savings are in $10^{-3}$ nats/token). (b)~At early \textbf{Layer~2}, scaling from $1\times \to 8\times$ yields $+9.64$ pp WT2 end-to-end over native 65k Gemma Scope while trailing width-matched decoders by $-3.16$ pp on Gemma L2 and $-1.76$ pp on Llama L2 against subsampled 131k Llama Scope (Llama L2 end-to-end $-8.94$ pp), directly contrasting with our five mid-to-late-layer equal-width wins ($+0.22$ to $+0.62$ pp) reported in \Cref{tab:wide_reversal}.}
  \label{fig:modern_scaling}
\end{figure}

\paragraph{3. Scaling to 2B/8B: 8,192-article low data, fixed $S=16$ residual words, and 581/600 public-SAE comparisons.}
\Cref{tab:modern_main} and \Cref{fig:modern_scaling} scale the exact same frozen recipe to Gemma-2-2B and Llama-3.1-8B across $65{,}536 \to 524{,}288$ FineWeb-Edu~\citep{penedo2024fineweb} windows ($0.025\%$--$0.197\%$ of 16k Gemma Scope's 4B tokens; $0.123\%$--$0.983\%$ of 32k Llama Scope's 800M replication tokens):
\begin{itemize}
  \item \textbf{Extreme low-data sweep (8,192 articles).} Using just $122{,}880$ unique body tokens (\textbf{0.00307\% $\approx 1/32{,}552$} of 16k Gemma Scope's 4B training tokens; $1{,}332{,}352$ perturbed donor windows traversing L1--L24 and reading out all four evaluated depths L2, L8, L16, L24, where 8,192 articles was the first new-article L2 draw reaching 30/30 positive point differences and the remaining three depths were registered prior to inspecting their outcomes, \texttt{gemma\_article\_depths.py}), our Gemma CLB wins \textbf{120/120} endpoints with all simultaneous 95\% CIs $>0$ (L24 WT2 $92.02\%$ vs.\ $65.95\%$, KL $0.0532$ vs.\ $0.3406$; \Cref{tab:gemma_8192}).
  \item \textbf{Fixed $S=16$ residual words beyond the dense linear backbone $B$ (\Cref{tab:pareto_k16}).} Whereas the main modern tables match each position's native SAE $L_0(x,q)$ budget, fixed $S=16$ evaluates our CLB independently of any external SAE budget by transmitting only 16 residual word terms on top of the dense backbone $B$. Across all six representative layers, $B$ alone already surpasses native SAEs on $R^2$, CE, and KL, and moving from $S=0 \to 16$ ($2.2\times$--$5.0\times$ fewer active terms than native SAEs' $L_0 = 35.2$--$79.2$) raises $R^2$ on all 6/6 layers by \textbf{+0.74 to +8.17 pp} and lowers KL on all 6/6 layers by a further \textbf{20\%--60\%}; CE improves on 5/6 layers, with Llama L10 the single exception ($4.053 \to 4.055$, both far below native Llama Scope's $4.106$).
  \item \textbf{System-level 581/600 wins, fixed-opponent truncation cost, and complete 8-layer ultra-wide decomposition (\Cref{tab:wide_reversal}).} Three complementary comparisons isolate where gains arise:
  (i)~\emph{Full system vs.\ native SAE:} against 20 additional released Gemma Scope (16 configurations) and Llama Scope (4 configurations) checkpoints $\times$ 30 evaluation endpoints ($=600$ comparisons), our full system wins \textbf{581/600} (\textbf{480/480} on Gemma Scope; \textbf{90/90} on mid-to-late Llama Scope; all 19 non-wins lie in Llama L2). Across the eight 65k/131k checkpoints in \Cref{tab:wide_reversal}, end-to-end WT2 $R^2$ leads all five mid-to-late layers by $+17.23$ to $+32.13$ pp (plus Gemma L2 $+9.64$ pp and Gemma L8 $+16.84$ pp, with Llama L2 at $-8.94$ pp).
  (ii)~\emph{Fixed-opponent truncation cost:} under identical backbone, solver, and standard published widths at 8$\times$, GPT-2 ($19{,}088$ cols) sweeps \textbf{24/24 natural} and \textbf{288/288 controlled panels}; Llama ($32{,}768$ cols, retaining all $26{,}212$ names) wins \textbf{4/8 natural} and \textbf{75/96 panels}; and Gemma ($16{,}384$ cols, truncated to $11{,}676 / 41{,}704$ names) wins \textbf{55/96 controlled panels} and $2/8$ natural (already ahead at L24 WT2 by $+0.41$ pp, $93.58\%$ vs.\ $93.17\%$). Holding the \emph{exact same} 16,384-column Gemma Scope decoder, backbone, OMP solver, and per-position encoding budget $S$ fixed while restoring our dictionary from truncated to full coverage lifts all four Gemma layers across both natural corpora by \textbf{+0.80 to +2.96 pp} and flips natural wins from \textbf{2/8 to 8/8} (e.g., L8 WT2: official matched $87.03\%$, truncated named $85.79\%$, full named \textbf{88.51\%}).
  (iii)~\emph{Strict equal-width ultra-wide comparison across all 8 layers (\Cref{tab:wide_reversal}):} pairing both sides at wide column counts ($65{,}536$ vs.\ $65{,}536$ on Gemma; $52{,}424$ vs.\ $52{,}424$ fixed-random columns subsampled without replacement from 131k Llama Scope), \Cref{tab:wide_reversal} shows the exact depth progression: early layers still favor the official decoder on matched WT2 $R^2$ (Gemma L2 $-3.16$ pp, L8 $-0.86$ pp [matched CE $+0.0029$]; Llama L2 $-1.76$ pp), whereas across all five mid-to-late layers (Gemma L16/L24 and Llama L10/L20/L30) our zero-training columns strictly win equal-width WT2 $R^2$ by $+0.22$ to $+0.62$ pp, plus matched KL on all three mid-to-late Llama layers and matched CE on Llama L20/L30 (Llama L10 matched CE $+0.0005$ has a 95\% CI spanning zero).
\end{itemize}

\begin{table}[t]
\centering
\caption{\textbf{Marginal gain of $S=16$ residual lexical words beyond the dense $S=0$ linear backbone $B$ (8$\times$, WT2, \texttt{16/16} donors across all three models).} Independent of any external SAE budget, $B$ alone already surpasses native SAEs on all six layers; adding $S=16$ canonical words ($2.2\times$--$5.0\times$ fewer active terms than native SAEs) raises $R^2$ on 6/6 layers ($+0.74$ to $+8.17$ pp) and cuts output KL a further $20\%$--$60\%$ on 6/6 layers (CE improves on 5/6 layers; Llama L10 moves $4.053 \to 4.055$, still far below native $4.106$).}
\label{tab:pareto_k16}
\scriptsize
\setlength{\tabcolsep}{3.5pt}
\resizebox{\linewidth}{!}{%
\begin{tabular}{@{}lccccccc@{}}
\toprule
\textbf{Model / Layer} & \textbf{Sparsity} & \multicolumn{3}{c}{\textbf{WT2 $R^2$ (\%)}} & \multicolumn{2}{c}{\textbf{WT2 CE}} & \textbf{WT2 KL} \\
\cmidrule(lr){3-5}\cmidrule(lr){6-7}
 & ($S$ vs.\ $L_0$) & \textbf{Native SAE} & \textbf{Base ($S=0$)} & \textbf{$B+16$ Named ($\Delta_B$)} & \textbf{Base $\to$ $B+16$} & \textbf{Native} & \textbf{Base $\to$ $B+16$ (vs.\ Native)} \\
\midrule
GPT-2 L6   & 16 vs.\ 64.0 (4.0$\times$) & 73.22 & 81.46 & \textbf{89.62} ($+8.17$) & 5.153 $\to$ \textbf{5.142} & 5.205 & 0.0461 $\to$ \textbf{0.0186} (vs.\ 0.1181) \\
GPT-2 L11  & 16 vs.\ 64.0 (4.0$\times$) & 72.50 & 87.25 & \textbf{92.58} ($+5.33$) & 5.189 $\to$ \textbf{5.160} & 5.313 & 0.0959 $\to$ \textbf{0.0433} (vs.\ 0.2540) \\
Gemma L8   & 16 vs.\ 79.2 (5.0$\times$) & 65.43 & 75.46 & \textbf{82.65} ($+7.20$) & 4.608 $\to$ \textbf{4.600} & 4.645 & 0.0315 $\to$ \textbf{0.0160} (vs.\ 0.0395) \\
Gemma L24  & 16 vs.\ 35.2 (2.2$\times$) & 65.95 & 91.16 & \textbf{93.23} ($+2.07$) & 4.682 $\to$ \textbf{4.657} & 5.016 & 0.0715 $\to$ \textbf{0.0467} (vs.\ 0.3406) \\
Llama L10  & 16 vs.\ 53.0 (3.3$\times$) & 50.21 & 79.37 & \textbf{81.66} ($+2.29$) & \textbf{4.053} $\to$ 4.055 & 4.106 & 0.0157 $\to$ \textbf{0.0124} (vs.\ 0.0737) \\
Llama L30  & 16 vs.\ 46.0 (2.9$\times$) & 58.96 & 94.37 & \textbf{95.11} ($+0.74$) & 4.123 $\to$ \textbf{4.107} & 4.485 & 0.0591 $\to$ \textbf{0.0416} (vs.\ 0.3849) \\
\bottomrule
\end{tabular}
}
\end{table}

\begin{table}[t]
\centering
\caption{\textbf{Complete 8-layer ultra-wide 65k Gemma Scope and 131k Llama Scope decomposition ordered by depth (8$\times$, WT2, \texttt{wide\_checkpoint\_decomposition.tsv}).} We separately report (a)~end-to-end WT2 $R^2$ advantage of our full dictionary over the complete native ultra-wide checkpoint, and (b)~strict width-matched, backbone-matched, OMP-matched decoder gains (\texttt{Named Matched - Official Matched}, subsampling 131k Llama Scope columns without replacement to $52{,}424$). Positive $\Delta$ favors our CLB; bold matched values have 95\% CIs strictly $>0$.}
\label{tab:wide_reversal}
\scriptsize
\setlength{\tabcolsep}{3.6pt}
\resizebox{\linewidth}{!}{%
\begin{tabular}{@{}lcccccc@{}}
\toprule
\textbf{Model / Layer} & \textbf{Full Native SAE} & \textbf{End-to-End} & \textbf{Matched Width} & \textbf{Matched $\Delta$ WT2 $R^2$} & \textbf{Matched $\Delta$ CE} & \textbf{Matched $\Delta$ KL} \\
 & \textbf{Width} & \textbf{WT2 $R^2$ (pp)} & \textbf{(Both Sides)} & \textbf{(pp) [95\% CI]} & \textbf{(nats/tok)} & \textbf{(nats/tok)} \\
\midrule
Gemma L2  & 65,536  & $\mathbf{+9.64}$  & 65,536 & $-3.16\;[-3.65, -2.75]$ & $-0.0024$ & $-0.0028$ \\
Gemma L8  & 65,536  & $\mathbf{+16.84}$ & 65,536 & $-0.86\;[-1.08, -0.65]$ & $\mathbf{+0.0029}$ & $-0.0023$ \\
Gemma L16 & 65,536  & $\mathbf{+17.23}$ & 65,536 & $\mathbf{+0.22}\;[+0.11, +0.33]$ & $\mathbf{+0.0041}$ & $-0.0019$ \\
Gemma L24 & 65,536  & $\mathbf{+20.10}$ & 65,536 & $\mathbf{+0.62}\;[+0.57, +0.67]$ & $-0.0026$ & $\mathbf{+0.0014}$ \\
\midrule
Llama L2  & 131,072 & $-8.94$           & 52,424 (subsampled) & $-1.76\;[-2.13, -1.40]$ & $-0.0024$ & $-0.0370$ \\
Llama L10 & 131,072 & $\mathbf{+29.68}$ & 52,424 (subsampled) & $\mathbf{+0.48}\;[+0.41, +0.55]$ & $+0.0005$ & $\mathbf{+0.0002}$ \\
Llama L20 & 131,072 & $\mathbf{+24.45}$ & 52,424 (subsampled) & $\mathbf{+0.60}\;[+0.54, +0.67]$ & $\mathbf{+0.0051}$ & $\mathbf{+0.0037}$ \\
Llama L30 & 131,072 & $\mathbf{+32.13}$ & 52,424 (subsampled) & $\mathbf{+0.38}\;[+0.37, +0.39]$ & $\mathbf{+0.0048}$ & $\mathbf{+0.0051}$ \\
\bottomrule
\end{tabular}
}
\end{table}

\paragraph{4. Estimator stability, backbone--dictionary attribution, and Llama L2 high-frequency target diagnosis.}
Fitting two completely disjoint $1\times$ ($65{,}536$-window) draws (total $2\times$, \texttt{disjoint\_halves.tsv}) reproduces L2 WT2/WT103 $R^2$ with all four observed differences strictly within \textbf{$<0.08$ pp} (Gemma $-0.043 / +0.022$ pp; Llama $+0.007 / +0.075$ pp), and fitting an 8$\times$ oracle scalar multiplier to $E_{\mathcal{S}} w_{\mathcal{S}}$ on natural pairs yields $\alpha^\star \in [1.09, 1.15]$ across all three models with $\le 0.44$ pp $R^2$ gain (\Cref{tab:scalar_disjoint}). Crucially, our explicit backbone--residual split also quantifies both total system performance and the dictionary's independent marginal work: on 8$\times$ Llama L30 WT2 (\Cref{tab:modern_main}), native Llama Scope reaches $58.96\%$, the adjacent backbone alone accounts for $94.37\%$, and adding our named lexical atoms reaches \textbf{95.75\%}, an overall $+36.79$-pp gain over native SAE, with the lexical code's $+1.38$-pp increment eliminating \textbf{24.5\% ($\approx 1/4$)} of the backbone's remaining paired squared error (and likewise $36.7\%$ on Gemma L24, $91.16\% \to 94.40\%$).

Finally, on \textbf{Llama L2}, where our method wins controlled polysemy across both the 24-panel mean ($29.49\%$ vs.\ $21.75\%$, $22/24$ panels) and the 8-word equal-weighted mean ($26.63\%$ vs.\ $21.90\%$, $+4.73$ pp, 4-node simultaneous 95\% CI $[+1.93, +7.54]$, \texttt{panel\_word\_means.tsv}) as well as CE ($+0.0338$ vs.\ $+0.0398$) yet trails native Llama Scope by $-2.85$ pp on natural WT2 $R^2$ ($70.59\%$ vs.\ $73.44\%$), three diagnostics localize where the shortfall sits (\Cref{tab:llama_l2_diag}): (i)~across the three observed doublings from $1\times \to 8\times$, marginal gains diminish ($+1.04 \to +0.52 \to +0.21$ pp, narrowing the gap from $-4.63 \to -2.85$ pp), with both backbone and code contributing on the first two doublings before the code's $4\times \to 8\times$ marginal gain reaches near zero ($-0.00074$ pp); (ii)~even applying the 8$\times$ oracle scalar ceiling leaves a $-2.616 / -2.626$ pp gap on WT2/WT103; and (iii)~partitioning evaluated WT2 pairs by first-node target word frequency (\texttt{target\_frequency\_scores.tsv}) reveals that \textbf{all 103 high-frequency targets ($>512$ occurrences at $1\times$, all canonical alphabetic words inside our vocabulary such as \texttt{the}, \texttt{of}, \texttt{and}, \texttt{system}, \texttt{work}, \texttt{children}) carry 78.50\% of WT2 truth energy and contribute $-2.93$ pp to the overall gap}, whereas on the remaining \textbf{755 lower-frequency alphabetic words} ($21.50\%$ energy), our dictionary yields a slightly positive point estimate ($62.18\%$ vs.\ $61.80\%$, $+0.38$ pp, simultaneous 95\% CI $[-2.22, +2.99]$, contributing $+0.08$ pp). Whether high-frequency targets carry extra non-lexical contextual variation at L2 remains a candidate explanation to distinguish in future work.

\subsection{Which Named Atoms Actually Drive Downstream Decisions?}
\label{sec:exp_causal}

Reconstructing hidden states proves that information is \emph{preserved}; causal intervention tests whether named coordinates actually \emph{control} model predictions. Writing $c_i = E_{\mathcal{S}_i} w_{\mathcal{S}_i}$ in our exact decomposition (\Cref{eq:exact_decomp}), any recipient--donor pair $(A, D)$ under a shared backbone obeys the exact error-difference identity
\begin{equation}
  \delta_{\mathrm{full}} - \delta_{\mathrm{both}}
  \;=\; \delta_{\mathrm{res}} - \delta_{\mathrm{code}}
  \;=\; \epsilon_D - \epsilon_A.
  \label{eq:causal_error_bridge}
\end{equation}
Whereas \Cref{sec:exp_fidelity} measured the squared Euclidean norm $\norm{\epsilon_D - \epsilon_A}_2^2$ via paired $R^2_{\mathrm{diff}}$, here we ask how far $\delta_{\mathrm{both}}$ and $\delta_{\mathrm{code}}$ move the model along a downstream task's readout direction, and whether the residual difference $\epsilon_D - \epsilon_A$ alters which side of the decision boundary the model crosses. We answer three concrete causal questions: (1)~how selecting the reference layer $j$ separates inherited vs.\ cumulative behavioral signals; (2)~how faithfully full named-code swaps reproduce live model flips; and (3)~how concentrated causal contributions are across features.

\begin{figure}[t]
  \centering
  \includegraphics[width=\linewidth]{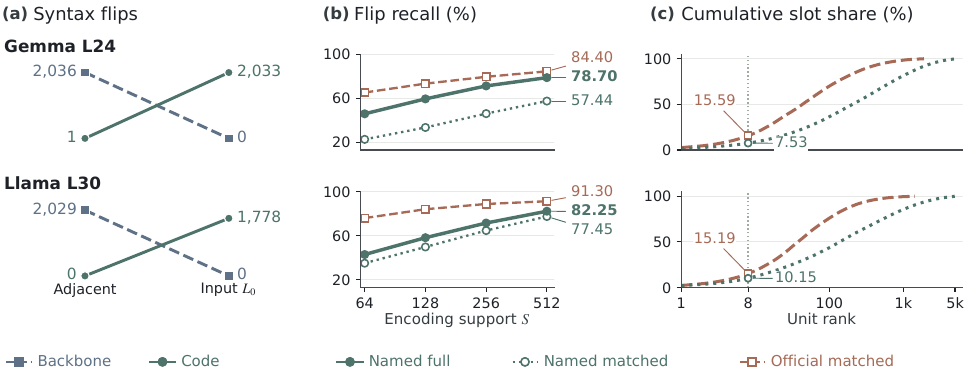}
  \caption{\textbf{Late-layer causal synthesis at 8$\times$ ($L_0$ vs.\ adjacent).} (a)~Switching the reference layer $j$ shifts long-distance syntax flips cleanly between the linear backbone and the $S=64$ full lexical code residual ($2{,}036/1 \leftrightarrow 0/2{,}033$ Gemma; $2{,}029/0 \leftrightarrow 0/1{,}778$ Llama). (b)~Exact per-sentence recall curves for unguided full-code swaps (\texttt{all}, $S=64 \to 512$, mean displacement below true residual) reach $78.70\% / 82.25\%$ at $99.61\% / 99.89\%$ precision ($4{,}567/5{,}803$ and $8{,}267/10{,}051$), contrasting \texttt{named\_full} against \texttt{named\_matched} ($+21.26$ pp width+role gain on Gemma; $+4.80$ pp pure second-role gain at zero added word names on Llama) and \texttt{official\_matched} ($84.40\% / 91.30\%$). (c)~Cumulative share of directed top-8 swap slots ($S=64, K=8$) ranked by role-merged word name or SAE feature ID under our exact $L_0$ backbone, width, and Gram-OMP solver: \texttt{official\_matched} concentrates $15.59\%$ vs.\ $7.53\%$ (Gemma; $1{,}902$ vs.\ $5{,}080$ distinct units) and $15.19\%$ vs.\ $10.15\%$ (Llama; $1{,}434$ vs.\ $4{,}954$ units) into its top-8 shared features (full reuse and equal-length deletion breakdown in \Cref{tab:causal_monosemantic_law}).}
  \label{fig:late_causal_synthesis}
\end{figure}

\paragraph{1. How does the reference layer change what named atoms explain? (Syntax \& sentiment).}
We evaluate long-distance subject--verb agreement with opposite-number attractors (e.g., \emph{``The reports near the cabinet''} $\leftrightarrow$ \emph{``The report near the cabinets''}; $1{,}024$ opposite-number pairs $\to 2{,}048$ constructed receivers; $2{,}048$ eligible on Gemma L24, $2{,}046$ on Llama L30) and multi-sentence sentiment polarity ($1{,}152$ pairs $\to 2{,}304$ constructed receivers; $2{,}161$ eligible on Gemma L24, $2{,}011$ on Llama L30) under the \emph{exact same} frozen model, prompts, and per-sentence coding support $S=64$, varying only the reference layer $j \in \{\ell-1, 0\}$ (\Cref{tab:ref_layer_switch} and \Cref{fig:late_causal_synthesis}(a)).

\begin{table}[t]
\centering
\caption{\textbf{Reference-layer switch on long-distance syntax ($1{,}024$ pairs $\to 2{,}048$ receivers) and sentiment ($1{,}152$ pairs $\to 2{,}304$ receivers) at 8$\times$, per-sentence coding support $S=64$.} Switching $j$ from adjacent ($\ell-1$) to input ($0$) on the \emph{exact same} prompts shifts syntactic flip recovery from the linear backbone (\texttt{base}) into the true residual ($5 \to 2{,}048$ Gemma, $2 \to 2{,}045$ Llama), where $S=64$ named words (\texttt{code}) reproduce $99.27\%$ (Gemma) and $86.94\%$ (Llama) of true-residual flips (crossing more shallowly on Llama), while adjacent \texttt{both} beats native SAEs on both tasks.}
\label{tab:ref_layer_switch}
\scriptsize
\setlength{\tabcolsep}{3.6pt}
\resizebox{\linewidth}{!}{%
\begin{tabular}{@{}llccccccc@{}}
\toprule
\textbf{Model / Task} & \textbf{Eligible} & \textbf{Native SAE} & \multicolumn{3}{c}{\textbf{Adjacent Backbone ($j=\ell-1$)}} & \multicolumn{3}{c}{\textbf{Input Backbone ($j=0$)}} \\
\cmidrule(lr){4-6}\cmidrule(lr){7-9}
 & \textbf{Receivers} & \textbf{Flips} & \texttt{base} & \texttt{code} ($S=64$) & \texttt{both} & \texttt{base} & \texttt{code} ($S=64$) & \texttt{base+code} \\
\midrule
Gemma L24 $\cdot$ Syntax    & 2,048 & 2,047 & 2,036 & 1  & \textbf{2,048 (100.0\%)} & 0 ($-2.17$ logit) & \textbf{2,033 (99.27\%)} & 1,735 \\
Llama L30 $\cdot$ Syntax    & 2,046 & 2,022 & 2,029 & 0  & \textbf{2,029 (99.17\%)} & 0 ($-1.82$ logit) & \textbf{1,778 (86.90\%)} & 346   \\
\midrule
Gemma L24 $\cdot$ Sentiment & 2,161 & 1,544$^\dagger$ & 1,968 & 11 & \textbf{1,986 (91.90\%)} & 80 & 690 (31.93\%) & 956 (44.24\%) \\
Llama L30 $\cdot$ Sentiment & 2,011 & 1,594 & 1,703 & 2  & \textbf{1,705 (84.78\%)} & 82 & 453 (22.53\%) & 630 (31.33\%) \\
\bottomrule
\end{tabular}
}
\vspace{2pt}
\begin{flushleft}
\scriptsize $^\dagger$Unified Gemma Scope \texttt{l0\_38} main checkpoint ($1{,}544$); archived \texttt{l0\_75} flips $1{,}873$, while Adjacent \texttt{both} ($1{,}986$) exceeds the archived native checkpoint.
\end{flushleft}
\end{table}

\Cref{tab:ref_layer_switch} provides the sharpest direct demonstration of Principle~5:
\begin{itemize}
  \item Under the \textbf{adjacent backbone}, swapping \texttt{both} beats native SAEs on both tasks (Gemma syntax $2{,}048$ vs.\ $2{,}047$, sentiment $1{,}986$ vs.\ $1{,}544 / 1{,}873$; Llama syntax $2{,}029$ vs.\ $2{,}022$, sentiment $1{,}705$ vs.\ $1{,}594$), while nearly all syntactic flipping already lives linearly inside \texttt{base} ($2{,}036$ and $2{,}029$; \texttt{code} alone $1$ and $0$), showing that the previous block already carries the resolved syntactic state.
  \item Switching strictly to the \textbf{input backbone ($j=0$)} reverses the picture completely: swapping $B_{q,0}$ alone \emph{reinforces the recipient's original subject-agreement answer} and resists flipping to the donor's subject, raising mean recipient-correct margin at $8\times$ from $+2.76 \to +4.93$ (Gemma, shift $-2.17$; $-2.02\text{ to }-2.21$ across $1\times$--$8\times$) and $+2.68 \to +4.50$ (Llama, shift $-1.82$; $-1.82\text{ to }-1.87$ across $1\times$--$8\times$) with \textbf{0 / 2,048} and \textbf{0 / 2,046} flips. Before any sparse coding, switching $j$ from adjacent to $L_0$ already shifts almost all flips into the \emph{true residual} itself (\texttt{same\_budget\_baselines.tsv}, $8\times$): true-residual flips jump from $5 \to 2{,}048$ (Gemma) and $2 \to 2{,}045$ (Llama) on syntax, and from $14 \to 1{,}829$ and $6 \to 1{,}608$ on sentiment. Swapping \emph{only} the 64-word named lexical code residual $c_D - c_A$ (\texttt{code} alone) then pushes syntax logits decisively toward the donor's subject ($+4.95 / +3.54$ logit at $8\times$) and reproduces \textbf{2,033 / 2,048 (99.27\%)} of Gemma's and \textbf{1,778 / 2,045 (86.94\%)} of Llama's $L_0$ true-residual syntactic flips ($2{,}033$--$2{,}039$ and $1{,}778$--$1{,}887$ across $1\times$--$8\times$). Crucially, comparing post-swap margins explains why adding $B_{q,0}$ back lowers Llama flips sharply from $1{,}778 \to 346$ (\texttt{base+code}) while leaving \texttt{full} (\texttt{base} + \texttt{true\_residual}) at $2{,}029$: on Llama, \texttt{true\_residual} pushes mean recipient-correct margin deep below zero to $-3.88$ logit (staying at $-2.18$ after adding $B_{q,0}$), whereas the 64-word \texttt{code} crosses zero more shallowly to $-0.86$ logit, so adding the identical $B_{q,0}$ pullback lifts the mean back to $+0.67$ logit, reverting $1{,}432$ flips (Gemma stays at $1{,}735$ flips vs.\ $2{,}048$ for \texttt{full}). Thus, on the \emph{identical} frozen model and readout site, switching the reference layer from adjacent to $L_0$ cleanly moves syntactic flip recovery between the linear backbone and the named lexical code ($2{,}036/1 \leftrightarrow 0/2{,}033$ on Gemma; $2{,}029/0 \leftrightarrow 0/1{,}778$ on Llama), concretizing Principle~5.
  \item By contrast, against the same $L_0$ true-residual flip shift on diffuse global \textbf{sentiment} ($14 \to 1{,}829$ Gemma, $6 \to 1{,}608$ Llama), $S=64$ named lexical codes match $99.6\%$ of true-residual norm ($177.5$ vs.\ $178.1$ on Gemma) yet reproduce only \textbf{685 / 1,829 (37.45\%)} on Gemma and \textbf{435 / 1,608 (27.05\%)} on Llama of those true-residual flips ($31.9\%$--$35.2\%$ and $20.3\%$--$22.5\%$ of all eligible receivers across $1\times$--$8\times$; \texttt{base+code} $44.2\%$--$49.7\%$ / $26.9\%$--$31.3\%$; vs.\ \texttt{matched\_SAE} $67.3\% / 56.7\%$ and \texttt{true\_residual} $84.6\% / 80.0\%$), honestly charting where diffuse abstract polarity disperses beyond a fixed $S=64$ lexical support.
\end{itemize}

\paragraph{2. Which real decisions are faithfully reproduced without gradient selection? (Full-code swaps, dual-role restoration, and additive joint flips).}
We next evaluate six-word lexical disambiguation across \textbf{\texttt{spring}, \texttt{crane}, \texttt{match}, \texttt{bark}, \texttt{seal}, and \texttt{pitcher}} ($6{,}144$ opposite-sense pairs $\to 12{,}288$ constructed receivers; eligible receivers: GPT-2 L11 $11{,}186$, Gemma L24 $11{,}829$, Llama L30 $12{,}009$). Without using any answer gradient to pick edit words, \Cref{tab:causal_components}, \Cref{tab:full_code_scaling}, and \Cref{fig:late_causal_synthesis}(b) establish four whole-component findings:
\begin{itemize}
  \item \textbf{Which true-residual flips are reproduced (\texttt{all}, $S=512$).} Pooled across all eligible receivers at $8\times$, $S=512$ (\Cref{tab:full_code_scaling}), unguided full-code swaps (\texttt{all}, mean displacement strictly below true-residual norm: $185.5 < 215.6$ Gemma, $23.0 < 28.3$ Llama) achieve \textbf{99.61\% precision} ($4{,}567/4{,}585$) / \textbf{78.70\% recall} ($4{,}567/5{,}803$) on Gemma L24 and \textbf{99.89\% precision} ($8{,}267/8{,}276$) / \textbf{82.25\% recall} ($8{,}267/10{,}051$) on Llama L30. To see which flips are kept or missed, note that for any sentence already flipped by the true residual ($m_{\mathrm{res}} < 0$), letting $\delta m = m_{\mathrm{code}} - m_{\mathrm{res}}$, the named code also flips ($m_{\mathrm{code}} < 0$) \emph{if and only if} $\delta m < -m_{\mathrm{res}}$ (strictly sharper than two-sided $|\delta m| < |m_{\mathrm{res}}|$, capturing $19$ Gemma and $7$ Llama sentences where \texttt{code} pushes even further toward the donor than \texttt{true\_residual}). Empirically, \texttt{all} exhibits a systematic undershoot of the full-code swap: $\delta m > 0$ (margin closer to the recipient's original answer) on \textbf{5,580 / 5,803 (96.16\%)} of Gemma flips and \textbf{9,848 / 10,051 (97.98\%)} of Llama flips, with median $\delta m$ of \textbf{+0.83} and \textbf{+0.93 logit}. Consequently (\Cref{tab:margin_recall}), whenever the true residual drives a decisive ($\ge 2$ logit) opposite-sense lead, $\delta m < -m_{\mathrm{res}}$ holds on \textbf{99.89\%} ($2{,}796/2{,}799$, Gemma) and \textbf{99.64\%} ($4{,}976/4{,}994$, Llama), whereas recall drops to \textbf{30.23\% / 32.29\%} on borderline ($<1$ logit) crossings, which account for \textbf{86.8\% / 81.1\%} of all missed named flips and \textbf{72.8\% / 67.6\%} of the net recall gap against \texttt{official\_matched} (with the moderate $1$--$2$ logit bin contributing \textbf{26.3\% / 30.4\%}, or $87 / 277$ sentences). Overall, full-width named codes attain $90\%$--$93\%$ of \texttt{official\_matched} raw recall at higher precision ($99.61\% / 99.89\%$ vs.\ $99.47\% / 99.63\%$), and under equal-length rescaling reach \textbf{98.2\% / 97.0\%} flip-count ratios (\Cref{tab:full_code_scaling}; per-sentence overlaps and exclusive counts in \Cref{tab:full_code_scaling} and \Cref{tab:wide_swap_audit}).
  \item \textbf{Restoring the second positional role at fixed vocabulary raises all six words' flip recall on Llama.} Comparing width-matched vs.\ full dictionaries at identical 8$\times$ corpus, $S=512$, backbone, and solver cleanly isolates positional-role coverage from vocabulary coverage (\texttt{width\_membership.tsv}): on \textbf{Llama L30}, the $32{,}768$-column \texttt{named\_matched} table \emph{already includes all $26{,}212 / 26{,}212$ canonical word names} ($6{,}556$ with both roles and $19{,}656$ with one role), so expanding to $52{,}424$ columns adds \emph{zero new word names} and exclusively restores the $19{,}656$ missing second positional roles (\texttt{self}/\texttt{ctx}). Pairing every sentence directly yields a net gain of \textbf{+482 true-residual flips} ($+656$ newly recovered, $-174$ lost), lifting overall recall from \textbf{77.45\% $\to$ 82.25\%} with \textbf{all 6/6 individual words improving} (from \texttt{crane} $+1.22$ pp to \texttt{bark} $+7.40$ pp). On \textbf{Gemma L24}, where expanding $16{,}384 \to 83{,}408$ restores both truncated word names ($11{,}676 \to 41{,}704$) and dual roles, recall rises by \textbf{+21.26 pp} ($57.44\% \to 78.70\%$ at $>99.6\%$ precision), directly paralleling \Cref{sec:exp_fidelity}.
  \item \textbf{Support scaling ($S=64 \to 512$) drives recall gains far more strongly than corpus scaling ($1\times \to 8\times$).} Across the two budget axes at $S=512$, $1\times$ corpus size already closely tracks $8\times$ recall, both against each node's own true residual (Gemma $78.70\% \to 78.70\%$, Llama $81.69\% \to 82.25\%$) and against the fixed 8$\times$ true-residual flip set (Gemma $77.86\% \to 78.70\%$, Llama $81.14\% \to 82.25\%$). By contrast, expanding per-sentence encoding support $S = 64 \to 128 \to 256 \to 512$ lifts recall monotonically at every step (\textbf{+32.8 / +39.3 pp}, from $45.86\% \to 78.70\%$ on Gemma and $42.94\% \to 82.25\%$ on Llama; \Cref{tab:full_code_scaling}).
  \item \textbf{Adjacent wins and additive threshold-crossing in $L_0$ joint swaps (\Cref{tab:causal_components}).} Under the adjacent paradigm, \texttt{both} beats native SAEs on both Gemma ($9{,}761$ vs.\ $9{,}354$; $99.0\%$ \texttt{both/full} count ratio) and Llama ($11{,}639$ vs.\ $11{,}177$; $99.9\%$ \texttt{both/full} count ratio). Under $L_0$ ($S=64$), three distinct quantities characterize joint swaps (\texttt{pooled\_components.tsv}, \texttt{publish.py}): (i)~across \emph{all} \texttt{both} flips, exact per-sentence overlap precision against \texttt{full}-state swaps reaches \textbf{99.37\%} ($7{,}084/7{,}129$, Gemma) and \textbf{99.92\%} ($9{,}678/9{,}686$, Llama; reaching \textbf{100.000\%}, $7{,}927/7{,}927$ with zero false flips, on Llama's held-out alternate-answer readout); (ii)~restricting to the \emph{joint-only} subset ($3{,}798$ Gemma and $5{,}046$ Llama sentences flipped by \texttt{both} but by neither \texttt{base} nor \texttt{code} alone), the simple additive margin prediction $m_B + m_C - m_0$ already crosses zero on \textbf{3,650 / 3,798 (96.10\%)} on Gemma and \textbf{4,780 / 5,046 (94.73\%)} on Llama; and (iii)~summing the binary flip Shapley attribution $\frac{1}{2}(\mathrm{code}+\mathrm{both}-\mathrm{base})$ across \emph{all eligible receivers} and dividing by total joint (\texttt{both}) flips yields \textbf{57.1\%} ($4{,}072.0 / 7{,}129$, Gemma) and \textbf{66.3\%} ($6{,}422.5 / 9{,}686$, Llama) attributed to the lexical code.
\end{itemize}

\begin{table}[t]
\centering
\caption{\textbf{Six-word polysemy (\texttt{spring}, \texttt{crane}, \texttt{match}, \texttt{bark}, \texttt{seal}, \texttt{pitcher}) componentwise swaps at 8$\times$.} Under the adjacent paradigm, \texttt{both} beats native SAEs on both Gemma L24 and Llama L30 (parentheses give \texttt{both/full} flip-count ratios). Under $L_0$, joint swaps achieve \textbf{99.37\%--99.92\%} exact per-sentence overlap precision with full-state swaps (\textbf{100.000\%} alternate-answer precision on Llama: $7{,}927 / 7{,}927$). The final two columns separate \emph{joint-only} flips (neither \texttt{base} nor \texttt{code} flips alone; $96.1\% / 94.7\%$ predicted by additive push $m_B+m_C-m_0 < 0$) from the code's binary flip Shapley share (Shapley flips summed over all eligible receivers divided by total \texttt{both} flips, \texttt{publish.py}).}
\label{tab:causal_components}
\scriptsize
\setlength{\tabcolsep}{3.0pt}
\resizebox{\linewidth}{!}{%
\begin{tabular}{@{}lcccccccccc@{}}
\toprule
\textbf{Model} & \textbf{Eligible} & \textbf{Full State} & \textbf{Native SAE} & \textbf{Adj.\ \texttt{both}} & \textbf{$L_0$ \texttt{base}} & \textbf{$L_0$ \texttt{code}} & \textbf{$L_0$ \texttt{both}} & \textbf{$L_0$ Prec.\ / Alt.} & \textbf{$L_0$ Joint-Only} & \textbf{Code Flip Shapley} \\
 &  &  &  & (\texttt{both/full}) &  &  &  &  & (Add.\ Pred.) & (of \texttt{both} Flips) \\
\midrule
Gemma L24 & 11,829 & 9,863  & 9,354  & \textbf{9,761} (99.0\%) & 1,677 & 2,692$^*$ & 7,129 & \textbf{99.37\%} / \textbf{99.37\%} & 3,798 (96.1\%) & \textbf{57.1\%} ($4{,}072.0 / 7{,}129$) \\
Llama L30 & 12,009 & 11,646 & 11,177 & \textbf{11,639} (99.9\%) & 1,165 & 4,324$^*$ & 9,686 & \textbf{99.92\%} / \textbf{100.00\%} & 5,046 (94.7\%) & \textbf{66.3\%} ($6{,}422.5 / 9{,}686$) \\
\bottomrule
\end{tabular}
}
\vspace{2pt}
\begin{flushleft}
\scriptsize $^*$\Cref{tab:causal_components} \texttt{code} ($2{,}692 / 4{,}324$) and \Cref{tab:full_code_scaling} $S=64$ \texttt{all} ($2{,}693 / 4{,}321$) implement the identical swap via different FP32 summation orders ($c_D - c_A$ vs.\ $\sum_k (v_{D,k}-v_{A,k})$) followed by BF16 suffix replay (\texttt{measure.py}), differing on only $3$ threshold-boundary sentences per model.
\end{flushleft}
\end{table}

\begin{table}[t]
\centering
\caption{\textbf{Unguided full-code swap scaling (\texttt{all}, $S=64 \to 512$, mean displacement below true residual; 8$\times$, $L_0$, 6-word polysemy).} Each support cell reports \emph{total named flips} followed by \emph{per-sentence recall} of \texttt{true\_residual} flips (e.g., at $S=64$, $2{,}661/5{,}803 = 45.86\%$ on Gemma and $4{,}316/10{,}051 = 42.94\%$ on Llama). Rightmost columns compare equal-length $S=512$ \texttt{all} flip counts against \texttt{official\_matched all} (direct per-sentence intersection $3{,}475/3{,}771 = 92.15\%$, exclusives $227 / 296$ on Gemma; $7{,}581/8{,}132 = 93.22\%$, exclusives $304 / 551$ on Llama).}
\label{tab:full_code_scaling}
\footnotesize
\setlength{\tabcolsep}{4.0pt}
\resizebox{\linewidth}{!}{%
\begin{tabular}{@{}lccccccc@{}}
\toprule
\textbf{Model} & \textbf{True Res.\ (Disp.)} & \textbf{$S=64$ \texttt{all}} & \textbf{$S=128$ \texttt{all}} & \textbf{$S=256$ \texttt{all}} & \textbf{$S=512$ \texttt{all} (Prec.\ / Rec.)} & \textbf{Eq.-Len.\ $S=512$ \texttt{all}} & \textbf{Count Ratio vs.\ Off.-Match} \\
\midrule
Gemma L24 & 5,803 (215.6)  & 2,693 (45.86\%) & 3,484 (59.40\%) & 4,162 (71.17\%) & \textbf{4,585 (99.61\% / 78.70\%)} & \textbf{3,702} & 3,771 (\textbf{98.2\%}) \\
Llama L30 & 10,051 (28.3)  & 4,321 (42.94\%) & 5,862 (58.21\%) & 7,203 (71.54\%) & \textbf{8,276 (99.89\% / 82.25\%)} & \textbf{7,885} & 8,132 (\textbf{97.0\%}) \\
\bottomrule
\end{tabular}
}
\vspace{2pt}
\begin{flushleft}
\scriptsize \textit{Note ($S=512$ \texttt{all} per-sentence Prec./Rec.\ vs.\ \texttt{true\_residual}):} \texttt{Named Matched} $99.76\%/57.44\%$ (Gemma), $99.90\%/77.45\%$ (Llama); \texttt{Official Matched} $99.47\%/84.40\%$ (Gemma), $99.63\%/91.30\%$ (Llama).
\end{flushleft}
\end{table}

\begin{figure}[t]
  \centering
  \includegraphics[width=0.86\linewidth]{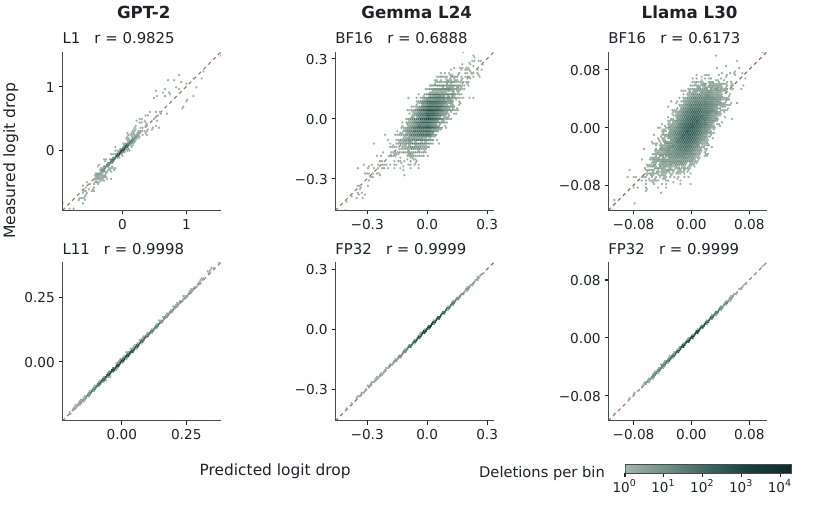}
  \caption{\textbf{Single-atom deletion linearity and BF16 vs.\ FP32 suffix replay on representative evaluation subsets.} Hexagonal bins count deletions on a shared logarithmic density scale against the dashed identity line across GPT-2 L1/L11 ($n=49{,}152$; $r=0.9825 / 0.9998$), Gemma L24 ($n=27{,}640$; BF16 $r=0.6888 \to$ FP32 $r=0.9999$), and Llama L30 ($n=36{,}393$; BF16 $r=0.6173 \to$ FP32 $r=0.9999$), using identical active terms and axis limits for BF16 and FP32 within each modern model. On 8$\times$ $L_0$ ($S=64$), ranking by signed $t_k$ identifies the active word whose deletion most reduces the recipient's correct-sense margin at \textbf{93.41\%} (Gemma) and \textbf{95.01\%} (Llama), vs.\ $18.70\% / 20.87\%$ by $|w_k|$.}
  \label{fig:fp32_closure}
\end{figure}

\begin{table}[t]
\centering
\caption{\textbf{Cross-word feature reuse (top-8 swap slots), leave-one-word-out (LOO) cross-word flips, and equal-length deletions ($S=64, K=32$) across all three models (8$\times$, $L_0$, 6-word polysemy).} Under our identical $L_0$ backbone, width, and Gram-OMP solver (\texttt{official\_matched} vs.\ \texttt{named\_matched}), official SAE decoders consistently concentrate top-8 slots into fewer shared features and drive more raw-norm LOO flips, including GPT-2 L11, where distinct edit-unit counts match ($5{,}675$ vs.\ $5{,}686$) yet top-8 share ($16.55\%$ vs.\ $10.46\%$) and LOO flips ($440$ vs.\ $109$) separate sharply. Rightmost columns separate \emph{full named vs.\ native SAE} equal-length deletions ($7.1\times / 1.9\times$ on Gemma/Llama) from the \emph{matched-width OMP} comparison, where lifting the official SAE decoder onto $L_0$ + Gram-OMP boosts its deletions from $192 \to 1{,}310$ and $488 \to 1{,}641$.}
\label{tab:causal_monosemantic_law}
\footnotesize
\setlength{\tabcolsep}{3.5pt}
\resizebox{\linewidth}{!}{%
\begin{tabular}{@{}lccccccc@{}}
\toprule
\textbf{Model} & \textbf{Total Slots} & \textbf{Native SAE} & \textbf{Official Matched} & \textbf{Named Matched} & \textbf{Named Full} & \multicolumn{2}{c}{\textbf{Delete Equal ($K=32$) Flips}} \\
\cmidrule(lr){7-8}
 &  & Uniq.\ (Top-8\% / LOO) & Uniq.\ (Top-8\% / LOO) & Uniq.\ (Top-8\% / LOO) & Uniq.\ (Top-8\% / LOO) & \textbf{Full vs.\ Native} & \textbf{Matched OMP (N.\ vs.\ O.)} \\
\midrule
GPT-2 L11 & 89,488 & 838 (29.67\% / 1,755) & 5,675 (16.55\% / 440) & 5,686 (10.46\% / 109) & 7,815 (10.80\% / 92) & 3,818 vs.\ 4,049 & 3,515 vs.\ 3,911 \\
Gemma L24 & 94,632 & 775 (21.38\% / 247)   & 1,902 (15.59\% / 40)  & 5,080 (7.53\% / 2)    & 8,776 (10.53\% / 5)  & \textbf{1,354} vs.\ 192 (7.1$\times$) & 978 vs.\ \textbf{1,310} \\
Llama L30 & 96,072 & 724 (18.06\% / 14)    & 1,434 (15.19\% / 9)   & 4,954 (10.15\% / 2)   & 5,860 (9.87\% / 1)   & \textbf{918} vs.\ 488 (1.9$\times$)   & 881 vs.\ \textbf{1,641} \\
\bottomrule
\end{tabular}
}
\vspace{2pt}
\begin{flushleft}
\scriptsize \textit{LOO definition \& paired CIs (\texttt{measure.py}, \texttt{matched\_sample\_curve.tsv}, \texttt{causal\_sample\_curve.tsv}):} For each held-out word, LOO picks the 8 features with highest sum of per-word normalized top-8 frequency across the other 5 words, intersects those 8 candidates with each target receiver's gradient-ranked top-8 swap features, and performs raw-norm swaps on that intersection (reporting total LOO flips across the full LOO protocol; on GPT-2 matched OMP, same-sentence paired raw-norm flips are $196$ vs.\ $47$ on $1{,}326$ shared covered receivers and $97$ vs.\ $21$ on $887$ exact-1-unit receivers). Paired 95\% simultaneous CIs on \texttt{Delete Equal ($K=32$)}: Full vs.\ Native GPT-2 $-2.07\text{ pp}\;[-5.61, +1.48]$, Gemma $+9.82\text{ pp}\;[+5.95, +13.70]$, Llama $+3.58\text{ pp}\;[+0.33, +6.84]$; Matched OMP (Named$-$Official) Gemma $-2.81\text{ pp}\;[-4.60, -1.02]$, Llama $-6.33\text{ pp}\;[-9.47, -3.19]$.
\end{flushleft}
\end{table}

\begin{figure}[t]
  \centering
  \begin{subfigure}[b]{0.49\linewidth}
    \includegraphics[width=\linewidth,page=4]{figures/causal_curves.pdf}
    \caption{Gemma L24 ($L_0$, 8$\times$, 524k windows)}
  \end{subfigure}
  \hfill
  \begin{subfigure}[b]{0.49\linewidth}
    \includegraphics[width=\linewidth,page=8]{figures/causal_curves.pdf}
    \caption{Llama L30 ($L_0$, 8$\times$, 524k windows)}
  \end{subfigure}
  \vspace{4pt}
  \begin{subfigure}[b]{\linewidth}
    \includegraphics[width=\linewidth]{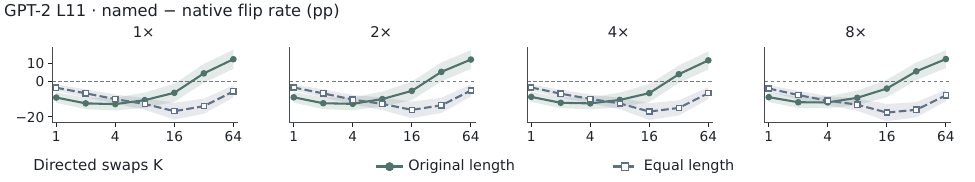}
    \caption{GPT-2 Small L11 ($L_0$, 1$\times$--8$\times$)}
  \end{subfigure}
  \caption{\textbf{Three-model $L_0$ causal budget curves ($S=64$).} (a--b)~Exact 8$\times$ pages of Gemma L24 and Llama L30 comparing our full named dictionary against native official SAEs (on $K=32$ equal-length deletions, our full CLB flips $1{,}354$ vs.\ $192$ [$7.1{\times}$] on Gemma and $918$ vs.\ $488$ [$1.9{\times}$] on Llama, whereas native SAEs achieve higher flip counts on $S=64, K=64$ swaps; see \Cref{tab:causal_monosemantic_law} for the matched-width OMP comparison). (c)~GPT-2 L11 overtakes the native SAE in raw swaps at $K=32$ (positive point estimates across all 4 nodes; simultaneous CI $>0$ at 8$\times$) and $K=64$ (simultaneous lower bounds $>0$ across all 4 nodes).}
  \label{fig:causal_curves}
\end{figure}

\paragraph{3. Given a target direction and finite edit budget, which words drive decisions and how are contributions concentrated?}
Moving from unguided whole-code swaps to directed, budget-limited interventions (\Cref{fig:fp32_closure}, \Cref{fig:causal_curves}, and \Cref{tab:causal_monosemantic_law}) answers which individual named words actually move downstream logits and how causal contributions distribute across features:
\begin{itemize}
  \item \textbf{Local gradients identify the top single-word driver per sentence (FP32 suffix replay, \Cref{fig:fp32_closure}).} Across 8$\times$ $L_0$ ($S=64$), evaluating post-hoc which of each sentence's 64 active named words causes the largest actual single-deletion drop in correct-sense margin under FP32 suffix replay (\texttt{precision.py}) shows that selecting the top word by signed first-order gradient $t_{A,k}$ hits the true \#1 word on \textbf{11,049 / 11,829 (93.41\%)} of Gemma L24 sentences vs.\ only \textbf{2,212 / 11,829 (18.70\%)} by encoding amplitude $|w_{A,k}|$ (paired difference \textbf{+74.71 pp $[72.20, 77.03]$}), and \textbf{11,410 / 12,009 (95.01\%)} vs.\ \textbf{2,506 / 12,009 (20.87\%)} on Llama L30 (\textbf{+74.14 pp $[71.78, 76.60]$}, crossed frame$\times$cue bootstrap; the same separation holds across $1\times$--$4\times$, and likewise holds for unsigned maximum absolute margin change, \Cref{app:ext_causal}). Across all four scaling nodes (\textbf{10,422,764} total single-atom FP32 suffix deletions: $4{,}131{,}308$ adjacent + $6{,}291{,}456$ $L_0$), grouped local--actual correlation reaches \textbf{0.99985--0.99997} (adjacent) and \textbf{0.99703--0.99955} ($L_0$), and 32-point Gauss--Legendre path-integral sums close against the true endpoint logit difference within a maximum of $\approx 1.49\times 10^{-5}$ logit (Gemma) and $\approx 5.63\times 10^{-6}$ logit (Llama; full per-node Spearman and interference ranges in \Cref{app:ext_causal}). Thus local gradients reliably pinpoint individual top drivers per sentence, while multi-word edits are evaluated directly by live model replay.
  \item \textbf{Directional enrichment and open-vocabulary causal associates among top-10 $|t|$-ranked words.} Across all $122{,}880$ top-10 $|t|$-ranked slots per model (8$\times$, \texttt{causal\_semantics.tsv}, classifying exact answer words first and then preset sense keywords, \texttt{scale\_causal\_detail.py}), raw canonical word names exhibit strong directional enrichment toward the recipient's true sense over its opposite sense: under $L_0$, Gemma hits \textbf{675 vs.\ 30 (22.5$\times$)} pre-registered sense keywords and \textbf{32 vs.\ 0} exact answer words, while Llama hits \textbf{1,985 vs.\ 37 (53.6$\times$)} preset keywords and \textbf{974 vs.\ 19 (51.3$\times$)} answer words (adjacent: Gemma $2{,}089$ vs.\ $86$ [\textbf{24.3$\times$}] preset, $500$ vs.\ $49$ [\textbf{10.2$\times$}] answer; Llama $3{,}249$ vs.\ $187$ [\textbf{17.4$\times$}] preset, $1{,}355$ vs.\ $20$ [\textbf{67.8$\times$}] answer). Because a small pre-registered keyword list competes inside a 26k--42k open English vocabulary, same-sense preset hits cover \textbf{0.55\%} (Gemma $L_0$; $1.70\%$ adjacent) and \textbf{1.62\%} (Llama $L_0$; $2.64\%$ adjacent) of all $122{,}880$ slots; after also accounting for answer words, opposite-sense words, and prompt words, \textbf{97.35\%} ($119{,}621/122{,}880$, Gemma $L_0$) and \textbf{90.85\%} ($111{,}641/122{,}880$, Llama $L_0$) fall into the open-vocabulary \texttt{outside} bucket, where individual top-ranked words still carry verified semantic and causal effects (e.g., on 8$\times$ Gemma L24 $L_0$ \texttt{bark} prompts in \texttt{causal\_examples.tsv}, \texttt{outside}-list terms include \texttt{bonsai} [predicted $0.412$ / actual single-deletion drop $0.401$ logit] and \texttt{bole} [$0.233 / 0.244$] on the wood-grain prompt, and \texttt{barking} [$0.528 / 0.499$] on the police-dogs prompt).
  \item \textbf{GPT-2 L11 budget crossover and native vs.\ matched-solver equal-length deletions.} On GPT-2 L11 across the \emph{identical} $11{,}186$ eligible 8$\times$ receivers, native SAE leads at small raw swap budget ($K=8$: $3{,}935$ vs.\ $2{,}886$), but our CLB overtakes it at \textbf{$K=32$ ($7{,}691$ vs.\ $7{,}076$, $+5.50\text{ pp}\;[+0.54, +10.45]$; positive point estimates across all 4 nodes, simultaneous CIs spanning zero at $1\times$--$4\times$)} and \textbf{$K=64$ ($9{,}087$ vs.\ $7{,}701$, $+12.39\text{ pp}\;[+7.36, +17.42]$, simultaneous lower bounds $>0$ across all 4 nodes; $1{,}634$ exclusive named flips vs.\ $248$ native = $6.6\times$)}, while under equal-length control native SAE stays ahead on swaps ($K \in \{8, 32, 64\}$: $3{,}626 / 6{,}993 / 7{,}608$ vs.\ $2{,}148 / 5{,}192 / 6{,}711$, matching the earlier 692-sentence protocol: $589$ vs.\ $498$ raw, $471$ vs.\ $497$ equal) and edges ahead on $K=32$ equal-length deletions ($4{,}049$ vs.\ $3{,}818$, $-2.07\text{ pp}\;[-5.61, +1.48]$; matched-width OMP $3{,}911$ vs.\ $3{,}515$). On Gemma L24 and Llama L30 ($S=64$, $L_0$, \texttt{delete equal}, $K=32$), our full CLB \textbf{decisively beats deployed native official SAEs} (simultaneous 95\% CIs $>0$): Gemma \textbf{1,354 vs.\ 192 ($7.1\times$, $+9.82\text{ pp}\;[+5.95, +13.70]$)} ($K=16$: $864$ vs.\ $470$); Llama \textbf{918 vs.\ 488 ($1.9\times$, $+3.58\text{ pp}\;[+0.33, +6.84]$)}. Crucially, however, \textbf{holding the exact same official SAE decoder fixed and placing it onto our $L_0$ backbone + $S=64$ Gram-OMP solver (\texttt{official\_matched}) raises its $K=32$ equal-length deletion flips from $192 \to 1{,}310$ (Gemma) and $488 \to 1{,}641$ (Llama)}, reversing the matched-width comparison against \texttt{named\_matched} ($978$ and $881$; paired differences $-2.81\text{ pp}\;[-4.60, -1.02]$ and $-6.33\text{ pp}\;[-9.47, -3.19]$, \Cref{tab:causal_monosemantic_law}). Because native JumpReLU encoders activate only $34.34$ (Gemma) and $49.87$ (Llama) features on average per eligible receiver vs.\ Gram-OMP's fixed $64$ (\texttt{wide\_candidate\_counts.tsv}), the available deletion candidate pool depends strongly on the encoder and solver rather than the dictionary alone. Meanwhile, on $S=64, K=64$ swaps, native SAEs achieve higher flip counts ($9{,}364$ vs.\ $5{,}602$; $11{,}346$ vs.\ $5{,}817$; even at requested budget $K=512$, native SAEs' available candidate unions average only $52.97 / 77.18$ features, max $92 / 124$).
  \item \textbf{Measured cross-word feature concentration in official SAE decoders.} Across $\sim 90\text{k}$--$96\text{k}$ top-8 swap slots (\Cref{tab:causal_monosemantic_law}, \Cref{fig:late_causal_synthesis}(c)), native SAEs draw from far fewer unique features than our CLB (e.g., GPT-2 feature $\#857$ enters the top-8 swap slots on $405$ prompts across four words (\texttt{spring}, \texttt{crane}, \texttt{bark}, \texttt{seal}) with biological-taxonomy unembedding projections and natural activations, \Cref{app:ext_causal}). Moving each SAE decoder onto our exact $L_0$ backbone, width, and Gram-OMP solver (\texttt{official\_matched} vs.\ \texttt{named\_matched}) isolates dictionary geometry from encoder effects. \textbf{GPT-2 L11} provides the sharpest proof: even with similar numbers of distinct edit units (\textbf{5,675 vs.\ 5,686}, counting by column ID on the SAE side vs.\ role-merged canonical word name on the CLB side), \texttt{official\_matched} puts \textbf{16.55\% vs.\ 10.46\%} of all edit slots into its eight most frequent features and flips \textbf{440 / 4,517 (9.74\%)} vs.\ \textbf{109 / 3,670 (2.97\%)} sentences under raw-norm leave-one-word-out (LOO) swaps (\texttt{gpt2\_L11\_swap\_feature\_reuse.tsv}). Pairing on the \emph{exact same} $1{,}326$ receivers covered by both methods' LOO candidates still yields \textbf{196 vs.\ 47} raw-norm flips, and \textbf{97 vs.\ 21} across the $887$ receivers where both swap \emph{exactly one} candidate unit (for the separate $K=32$ equal-length deletion comparison, see \Cref{tab:causal_monosemantic_law}). On \textbf{Gemma Scope and Llama Scope}, \texttt{official\_matched} likewise draws from far fewer unique features (\textbf{1,902 / 1,434} vs.\ \textbf{5,080 / 4,954}, so our CLB spreads the same edit slots across $2.67\times$ and $3.45\times$ as many distinct units) with higher top-8 share and total LOO protocol flips (\textbf{40 vs.\ 2} and \textbf{9 vs.\ 2}, where only $221$ and $15$ receivers overlap; \Cref{tab:causal_monosemantic_law}). Official learned decoders thus concentrate cross-word sense-flipping contributions into fewer shared features even without their native encoders, directly matching their higher matched-solver flip efficiency on both swaps and deletions, whereas CLBs distribute causal contributions across \emph{word-anchored lexical coordinates} that excel on reconstruction, controlled disambiguation, and deployed native-SAE equal-length deletions.
  \item \textbf{Displacement amplification under \texttt{Top-$K$} and \texttt{positive\_only} at $S=512$.} At $S=512$, truncating ranked word-name unions via \texttt{Top-512} or \texttt{positive\_only} (mean $521.7 / 524.3$ words) yields high raw flip counts ($11{,}456 / 11{,}451$ Gemma; $11{,}419 / 11{,}418$ Llama), but simultaneously amplifies mean edit displacement to $2.22\times / 2.81\times$ of the full named code \texttt{all} and $1.73\times / 2.12\times$ of the true full-state shift ($410.9$ vs.\ $237.4$ Gemma; $64.5$ vs.\ $30.4$ Llama), and drops sharply once edit lengths are matched (where Llama \texttt{Top-512} falls to $5{,}281$, below the full union \texttt{all} at $7{,}885$; full curves and table in \Cref{app:ext_causal}). Our headline causal comparisons therefore anchor on full-code \texttt{all} (mean displacement below true residual) and $S=64$ equal-length controls.
  \item \textbf{12/12 63-dictionary rebuilt causal null controls.} Rebuilding 63 complete position-matched token-relabeled dictionaries across all 12 model-nodes (GPT-2 L11, Gemma L24, Llama L30 $\times 1\times$--$8\times$, $L_0$ + \texttt{16/16}; \Cref{tab:null63_full}) confirms genuine causal specificity: \textbf{12/12} sweep top-10 semantic \texttt{hits} at \textbf{63/63} (Holm $p=0.046875$); \textbf{Llama L30 passes all three endpoints (\texttt{hits}, \texttt{delete}, \texttt{swap}) across all 4 nodes} ($62$--$63/63$); GPT-2 L11 passes \texttt{hits} (4/4), \texttt{swap} ($2\times$--$8\times$: $63/63$), and at $8\times$ all three mean-logit-family endpoints (semantic hits, mean deletion margin shift, and mean swap margin shift: $63/63$); and Gemma L24 passes \texttt{hits} (4/4) and $1\times$ \texttt{swap} ($63/63$; $59/63$ at $4\times/8\times$, while \texttt{delete} is non-significant because position-matched relabeled rebuilds also achieve comparable deletion flip rates, potentially reflecting a dense on-manifold span).
\end{itemize}

\paragraph{Closing the loop: from word-name origin to live causal verification.}
Returning to our opening example in \Cref{fig:pine_overview} crystallizes the two directly verifiable capabilities delivered by Counterfactual Lexical Bases (CLBs). Without optimizing a single autoencoder weight or querying a post-hoc LLM labeler, one shared on-manifold replacement naming rule produces fixed layerwise CLB coordinates (with layer- and backbone-specific geometry $e_{k,a}^{(\ell,j)}$) that measure how much contextual state variation survives beyond an explicit linear backbone, quantify across sentences how faithfully full CLB codes reproduce decision flips caused by \emph{true-residual} swaps ($78.70\% / 82.25\%$ overall recall, $99.89\% / 99.64\%$ on $\ge 2$-logit leads, the $2{,}036/1 \leftrightarrow 0/2{,}033$ reference-layer syntax switch, and Llama's $+482$-flip pure dual-role gain at fixed vocabulary) alongside \emph{full-state} joint precision ($99.37\% / 99.92\%$ for \texttt{both}), and, given a prompt and downstream readout direction, pinpoint which individual active word's deletion most reduces the correct-sense margin (\texttt{pine}: $0.0140$ vs.\ $0.0142$ logit drop; $93.41\%$--$95.01\%$ top-1 single-deletion hit rate by signed $t_k$). Alongside cross-layer reconstruction and language-modeling fidelity, these two verifiable causal tests cleanly separate word-anchored CLB coordinates from concentrated cross-word SAE features across GPT-2 Small, Gemma-2-2B, and Llama-3.1-8B.

\section{Related Work}
\label{sec:related_work}

\paragraph{Sparse autoencoders, transcoders, and post-hoc auto-interpretation.}
Motivated by the superposition hypothesis~\citep{elhage2022toy}, Sparse Autoencoders (SAEs) have become the standard tool for decomposing polysemantic Transformer hidden states into sparse overcomplete bases~\citep{bricken2023towards,cunningham2023sparse,templeton2024scaling}. Architectural refinements such as TopK~\citep{gao2024scaling}, JumpReLU~\citep{rajamanoharan2024jumping}, and hierarchical Matryoshka SAEs~\citep{bussmann2025matryoshka} improved the sparsity--reconstruction frontier and enabled model-wide public suites including Gemma Scope~\citep{lieberum2024gemmascope} and Llama Scope~\citep{he2024llamascope}. Beyond single-layer residual reconstruction, transcoders~\citep{dunefsky2024transcoders}, crosscoders~\citep{lindsey2024crosscoders}, and cross-layer transcoders for attribution graphs~\citep{ameisen2025circuit} extend sparse dictionary learning to MLP mappings, cross-layer persistence, and model diffing. Yet across standard public SAE suites, dictionary atoms remain anonymous latent indices trained via gradient descent over $10^8$--$10^9$ tokens whose semantic interpretation relies on post-hoc LLM auto-interpretation~\citep{bills2023language,paulo2024automatically}. Moreover, systematic evaluations such as SAEBench~\citep{karvonen2025saebench} and AxBench~\citep{wu2025axbench} have shown that unsupervised proxy metrics disconnect from downstream utility and that simple linear baselines often rival or surpass SAEs on concept detection and steering. Our Counterfactual Lexical Basis (CLB) breaks out of the \emph{train-then-label} loop altogether: it populates all layers simultaneously from shared forward-only counterfactual trajectories with native build-time word names, while our matched-solver comparison in \Cref{sec:exp_causal} clarifies a concrete geometric division between concentrated cross-word SAE switches and distributed word-anchored CLB coordinates.

\paragraph{Vocabulary-grounded and concept-based interpretability.}
A rich body of work inspects hidden states directly in human vocabulary or concept spaces rather than anonymous latents. Vocabulary-projection methods decode intermediate representations through the model's unembedding matrix, as in the Logit Lens~\citep{nostalgebraist2020logit}, affine Tuned Lens probes~\citep{belrose2023tuned}, and analyses viewing Transformer feed-forward sublayers as key--value memories that promote concepts in output vocabulary space~\citep{geva2021transformer,geva2022transformer}. Patchscopes~\citep{ghandeharioun2024patchscopes} generalizes this idea by patching hidden states into natural-language inspection prompts so the model verbalizes its own activations. Concept-based methods such as TCAV~\citep{kim2018interpretability} and Concept Bottleneck Models~\citep{koh2020concept} similarly express internal decisions in named concepts, though they rely on curated concept datasets or training-time supervision. Closer in spirit to lexical coordinates, Word Equations~\citep{templeton2021word} applies sparse coding to decompose \emph{static word embeddings} over a word-indexed dictionary, while Natural Language Dictionaries (NLD)~\citep{vennemeyer2026nld} jointly optimizes soft-prompt natural-language descriptions from curated behavioral examples before mapping each description to a matching activation direction. CLBs differ fundamentally from all of these families. Unlike Logit Lens, Tuned Lens, and FFN unembedding projections, which read out what tokens are likely to be predicted \emph{next} in output space, and unlike static-embedding decompositions~\citep{templeton2021word}, a CLB defines each layer's deep contextual basis vectors from \emph{input-side real-token counterfactual replacements} in a frozen Transformer and distinguishes local (\texttt{self}) from upstream (\texttt{ctx}) causal routing, explaining why \texttt{pine [self]} is strongly active over \texttt{bark} even when \texttt{pine} is neither present nor the next predicted token. Unlike supervised concept vectors, behavior-specific soft-prompt learners~\citep{vennemeyer2026nld}, or naive word-occurrence prototypes, CLBs require zero gradient optimization, cover every boundary-valid canonical word observed in the training corpus in a task-agnostic manner without curated behavioral datasets, and cancel shared sentence context inside every example before pooling.

\paragraph{Counterfactual interventions, causal patching, and representation attribution.}
Causal mediation analysis~\citep{vig2020investigating}, activation patching and causal tracing~\citep{meng2022locating,wang2023interpretability}, and causal abstraction via Distributed Alignment Search~\citep{geiger2024finding} established counterfactual interchange interventions as the gold standard for testing whether internal components genuinely drive model behavior. In parallel, formalizations of the linear representation hypothesis~\citep{park2024linear} and top-down representation engineering~\citep{zou2023representation} connected counterfactual contrast pairs to linear steering directions, while attribution patching~\citep{syed2024attribution}, Integrated Gradients~\citep{sundararajan2017axiomatic}, and sparse feature circuits~\citep{marks2025sparse} scaled gradient-based attribution to larger models and feature graphs. Most prior work treats counterfactual intervention as a \emph{post-hoc diagnostic} applied to pre-selected circuits or learned features, often relying on Gaussian noise or zero ablation that can push states off-manifold. CLBs invert this relationship: on-manifold same-position real-token replacement serves directly as the \emph{dictionary constructor}, turning causal shifts into reusable layerwise coordinates. Methodologically, this paper continues our prior line of work spanning source-grounded feature inversion~\citep{companion2026paper1}, conditional sensitivity and competing pathways in relational representations~\citep{companion2026paper2}, and shared encoding with conditional signed readout~\citep{companion2026paper3}, adopting the latter's directional derivatives, path integrals, and interference metrics to separate encoding magnitude ($|w|$) from downstream causal usage ($t_k$) under live finite replay.

\paragraph{Classical sparse pursuit solvers and explicit linear baselines.}
Overcomplete sparse coding originated in computational neuroscience and signal processing~\citep{olshausen1997sparse}, where greedy pursuit algorithms such as Orthogonal Matching Pursuit (OMP)~\citep{pati1993orthogonal,tropp2004greed} and iterative dictionary learners such as K-SVD~\citep{aharon2006ksvd} established deterministic sparse recovery over redundant dictionaries. Modern SAE research replaced explicit pursuit with amortized single-step neural encoders trained jointly with decoder columns, while recent geometric analyses have highlighted both strong layer-to-layer affine structure~\citep{belrose2023tuned} and irreducible multi-dimensional features~\citep{engels2025not} inside Transformer hidden states. CLBs return to explicit, deterministic sparse coding while adapting it specifically to deep autoregressive representations: we decouple (i)~a closed-form, user-selectable linear backbone $B_{q,j}^{(\ell)}$ that separates transparent linear propagation from contextual residuals, (ii)~mutually-exclusive Gram-OMP support selection enforcing one role per canonical word, and (iii)~fixed-support closed-form ridge with a single frozen scalar penalty $\gamma$ that transfers untouched across GPT-2 Small, Gemma-2-2B, and Llama-3.1-8B.

\section{Discussion and Limitations}
\label{sec:discussion}

\paragraph{Implications for mechanistic interpretability and practical division with SAEs.}
Our findings across GPT-2 Small, Gemma-2-2B, and Llama-3.1-8B show that a language model's own vocabulary is more than an input--output interface: under on-manifold counterfactual replacement, it induces a zero-training, natively named, causally verifiable coordinate system across Transformer depth (populating all layers simultaneously during forward traversal, evaluated across all 12 layers of GPT-2 Small and four representative depths each on Gemma-2-2B and Llama-3.1-8B) while using two to four orders of magnitude fewer unique tokens than public SAE suites (down to $0.003\%$ of Gemma Scope's training tokens on our 120/120 Gemma sweep). Equally important, our controlled solver comparisons prevent an overstated one-sided narrative and establish a clear practical division between paradigms. CLBs provide the stronger foundation whenever researchers need rapid cross-layer deployment without gradient training, strong reconstruction and controlled sense disambiguation, zero-LLM-labeling semantic transparency, reference-layer causal localization ($j=\ell-1$ vs.\ $j=0$), or fine-grained single-word primal--dual attribution. Learned SAE decoders, by contrast, retain a distinct geometric niche when compressing cross-word domain themes (such as GPT-2's biological-taxonomy feature $\#857$) into a handful of shared steering handles under tight edit budgets ($K \le 32$). Notably, lifting official Gemma Scope and Llama Scope decoders onto our explicit $L_0$ linear backbone and Gram-OMP solver raises their equal-length deletion flips by $6.8\times$ and $3.4\times$ ($192 \to 1{,}310$ and $488 \to 1{,}641$; \Cref{tab:causal_monosemantic_law}). Explicit linear backbone separation and deterministic pursuit therefore benefit representation decomposition broadly across the field, independent of how dictionary columns are constructed.

\paragraph{Empirical boundaries and limitations.}
Four concrete boundaries delimit what single-layer CLBs currently achieve and where further work is required:
\begin{enumerate}
  \item \textbf{Early-layer high-frequency targets.} On early Llama L2, natural paired $R^2_{\mathrm{diff}}$ trails native Llama Scope by $-2.85$ pp even while controlled polysemy and cross-entropy lead (\Cref{tab:llama_l2_diag}). Stratified diagnostics localize this gap entirely inside $103$ high-frequency canonical words carrying $78.50\%$ of truth energy (with the remaining $755$ words slightly positive at $+0.38$ pp). Determining whether early high-frequency words carry additional non-lexical or subword-context variation beyond single-word replacement shifts remains open.
  \item \textbf{Diffuse global states and borderline swap undershoot.} Whereas 64-word $L_0$ CLB codes recover $99.27\%$ (Gemma) and $86.94\%$ (Llama) of true-residual syntactic flips, diffuse global sentiment polarity recovers only $37.45\%$ and $27.05\%$ at $S=64$ (\Cref{tab:ref_layer_switch}). Even at $S=512$ on six-word polysemy, full-code swaps exhibit a systematic undershoot (median $+0.83$ and $+0.93$ logit), leaving borderline ($<1$ logit) crossings responsible for $86.8\%$ and $81.1\%$ of missed flips (\Cref{tab:margin_recall}).
  \item \textbf{Per-layer single-position scope vs.\ multi-position circuits.} This work establishes a per-layer, single-position coordinate basis. As archived transparently in \Cref{app:ablations}, editing only a single statement-final site fails on dual-entity attribute binding even when swapping the exact \emph{true hidden state} ($0/1{,}442$ on Gemma-2-2B and $0/2{,}128$ on Llama-3.1-8B), showing that swapping even the exact true state at the statement-final position of the tested layer is insufficient to alter both follow-up answers simultaneously and pointing toward multi-position and cross-layer circuits as an open direction.
  \item \textbf{Lexical coverage and online pursuit throughput.} Our canonical word-name filter (\texttt{r" ?[a-zA-Z]+"}) restricts source replacements to boundary-valid single-token ASCII English words, excluding multi-token words, non-English scripts, code syntax tokens, and punctuation. In addition, although precomputed Gram-OMP solves individual states in milliseconds without neural encoder weights, it has higher online inference latency than a single batched matrix multiply from an amortized neural encoder when scoring billions of tokens offline.
\end{enumerate}

\paragraph{Future directions.}
These boundaries point directly to three promising extensions built atop per-layer CLB nodes. First, because every layer and model shares the same canonical naming rule across its observed corpus vocabulary ($19{,}720$--$41{,}704$ canonical words at $8\times$) without joint cross-model training, per-layer CLB coordinates provide directly addressable nodes for multi-position compositional circuits (such as distributed entity binding and multi-hop reasoning) and alignment-free model diffing across base and instruction-tuned checkpoints. Second, extending on-manifold counterfactual replacements from single ASCII tokens to multi-token word spans, multilingual vocabularies, programming-language tokens, and visual patches in multimodal Transformers can lift the current lexical scope boundary. Third, combining frozen word-anchored CLB columns with a compact bank of learned cross-word macro-features, or distilling deterministic Gram-OMP codes into fast encoders while keeping natively named CLB columns fixed, offers a direct bridge between word-anchored transparency and compact cross-word steering.

\section{Conclusion}
\label{sec:conclusion}

We began with a concrete puzzle on GPT-2 Small: how can deleting a fixed \texttt{pine} vector from the hidden state over \texttt{bark} reliably weaken tree-bark predictions in a sentence that never contains the word \texttt{pine}? Grounded in five principles of relational, input-sourced, counterfactual representation, we answered this question by introducing the \textbf{Counterfactual Lexical Basis (CLB)}, which replaces the \emph{train-then-label} Sparse Autoencoder pipeline with zero-training, natively named layerwise coordinates built in forward mode from on-manifold word replacements relative to an explicit, selectable linear backbone. Across GPT-2 Small, Gemma-2-2B, and Llama-3.1-8B, CLBs verify genuine lexical identity under strict relabeling and blind semantic audits, outperform public Gemma Scope and Llama Scope suites across reconstruction and language modeling with orders of magnitude fewer unique tokens, win $71$ of $72$ controlled disambiguation panels and lower L6 cross-entropy against 3-seed residual SAEs under identical GPT-2 corpus, backbone, width, and solver (even where residual SAEs edge ahead slightly on L6 and L11 natural $R^2_{\mathrm{diff}}$), and drive high-precision live causal interventions while clarifying a clean geometric division with concentrated cross-word SAE features. Together, these results show that a language model's own vocabulary already supplies a reproducible, causally verifiable foundation for mechanistic interpretability: words as coordinates.

\bibliographystyle{unsrtnat}
\bibliography{references}

\clearpage
\appendix
\section{Extended Methodology, Proofs, and Complexity Accounting}
\label{app:method}

This appendix establishes the formal algebraic properties of on-manifold counterfactual dictionary construction, specifies the batched two-pass orthogonalized Gram-OMP implementation and its memory footprint, documents our KV-isolated exact language-modeling evaluation and vocabulary hygiene rules, and provides the complete dual-metric training exposure and objective structural complexity ledgers.

\subsection{Formal Properties of Counterfactual Referencing and Algebraic Rebasing}

\begin{proposition}[Per-Word Counterfactual Reference Identity and Context Cancellation]
\label{prop:per_word_ref}
Fix a layer $\ell$, reference layer $j$, source position $s$, readout position $q$, and an eligible occurrence $(x, s) \in I_k$ carrying raw token ID $t_s$ (with canonical word name $k = \mathrm{name}(t_s)$). Let $\mathcal{P}_s(\cdot \mid u \neq t_s)$ denote the empirical distribution of eligible corpus token IDs at position $s$ excluding $t_s$ (sampled within each nested corpus block during scaling; \texttt{scale\_training\_data.py}), and decompose the residual state into any additive background term $\beta_q(x_{-s})$ depending solely on the remaining tokens $x_{-s}$ plus the total token-dependent contribution $\psi_{s,q}(x) \coloneqq r_{q,j}^{(\ell)}(x) - \beta_q(x_{-s})$ (encompassing both the direct token shift and word--context interactions):
\begin{equation}
  r_{q,j}^{(\ell)}(x) = \beta_q(x_{-s}) + \psi_{s,q}(x).
\end{equation}
Then:
\begin{enumerate}
  \item The naive residual occurrence mean satisfies $\E_{(x,s) \in I_k}[r_{q,j}^{(\ell)}(x)] = \E_{(x,s)\in I_k}[\beta_q(x_{-s})] + \E_{(x,s)\in I_k}[\psi_{s,q}(x)]$, which remains confounded by the non-zero typical context background $\E[\beta_q(x_{-s}) \mid (x,s)\in I_k]$ whenever word $k$ co-occurs with specialized topics.
  \item Taking the expectation of our event-level counterfactual difference (\Cref{eq:cf_diff}) over donors $u \sim \mathcal{P}_s(\cdot \mid u \neq t_s)$ inside the fixed sentence $x$ cancels $\beta_q(x_{-s})$ \textbf{identically before cross-sentence averaging}, isolating the identifiable average counterfactual shift relative to $\mathcal{P}_s(\cdot \mid u \neq t_s)$:
  \begin{equation}
    \E_{u \sim \mathcal{P}_s(\cdot \mid u \neq t_s)}\!\left[d_{s,q}^{(\ell, j)}(x, u)\right]
    \;=\; \psi_{s,q}(x) - \E_{u \sim \mathcal{P}_s(\cdot \mid u \neq t_s)}\!\left[\psi_{s,q}(x_{s\leftarrow u})\right].
  \end{equation}
  Averaging $M_a$ independent donors reduces donor-sampling variance for a fixed occurrence $(x, s)$ by $1/M_a$ while preserving the on-manifold input support of $x_{s\leftarrow u}$.
\end{enumerate}
\end{proposition}
\begin{proof}
Because $x_{s \leftarrow u}$ leaves every token other than position $s$ unchanged, $(x_{s \leftarrow u})_{-s} = x_{-s}$ and hence $\beta_q((x_{s\leftarrow u})_{-s}) = \beta_q(x_{-s})$ identically for every donor $u$. Subtracting $r_{q,j}^{(\ell)}(x_{s\leftarrow u})$ from $r_{q,j}^{(\ell)}(x)$ eliminates $\beta_q(x_{-s})$ pathwise before taking expectations over $u$ and $(x,s)\in I_k$, leaving the well-defined counterfactual shift $\psi_{s,q}(x) - \psi_{s,q}(x_{s\leftarrow u}) = r_{q,j}^{(\ell)}(x) - r_{q,j}^{(\ell)}(x_{s\leftarrow u})$ invariant to how an additive $x_{-s}$-only baseline is chosen. Linearity of expectation and independence of $u_1, \dots, u_{M_a}$ given $(x,s)$ immediately yield the $1/M_a$ donor-variance reduction.
\end{proof}

\Cref{prop:per_word_ref} establishes the exact per-occurrence cancellation property, while our matched Construction Ladder (\Cref{tab:l1_ladder}) measures its empirical reconstruction benefit at \texttt{16/1} over a shared cross-word reference ($+1.11$ pp WT2, $+3.28$ pp \texttt{bank}, $+0.61$ pp \texttt{bat}) alongside the rare-word donor-resampling stability gain ($0.796 \to 0.983$ from $M=1 \to 16$ on fixed occurrence contexts).

\begin{proposition}[Exact Algebraic Rebasing Between Reference Layers]
\label{prop:rebasing}
Let $H^{(\ell)}(x)$ and $H^{(\ell)}(x_{s\leftarrow u})$ be fixed forward trajectories collected once on a corpus $\mathcal{D}_{\mathrm{train}}$, and let $B_{q,j_1}^{(\ell)}$ and $B_{q,j_2}^{(\ell)}$ be frozen linear backbones (\Cref{eq:backbone_ridge}) trained on reference layers $j_1$ and $j_2$ (e.g., $j_1=\ell-1$ and $j_2=0$). Then for every occurrence $(x, s, u, q)$, the event-level counterfactual difference under $j_2$ satisfies the exact linear identity
\begin{equation}
  d_{s,q}^{(\ell, j_2)}(x, u)
  \;=\; d_{s,q}^{(\ell, j_1)}(x, u)
  \;+\; \Big(B_{q,j_1}^{(\ell)}(x) - B_{q,j_1}^{(\ell)}(x_{s\leftarrow u})\Big)
  \;-\; \Big(B_{q,j_2}^{(\ell)}(x) - B_{q,j_2}^{(\ell)}(x_{s\leftarrow u})\Big).
  \label{eq:exact_rebasing}
\end{equation}
In particular, when $j_2 = 0$ (raw input embeddings) and the backbone acts through $W^{(\ell, 0)} = [W_{\mathrm{self}};\, W_{\mathrm{prefix}};\, W_{\mathrm{pos}}]$ with standardization scales $\sigma_{\mathrm{self}}, \sigma_{\mathrm{prefix}}$, the counterfactual backbone difference reduces to a deterministic lookup of token embeddings $\Delta u_0 = u_{s,0}(x) - u_{s,0}(x_{s\leftarrow u})$:
\begin{equation}
  B_{q,0}^{(\ell)}(x) - B_{q,0}^{(\ell)}(x_{s\leftarrow u}) =
  \begin{cases}
    \left(\Delta u_0 \oslash \sigma_{\mathrm{self}}\right) W_{\mathrm{self}}, & q = s \quad (\text{\emph{self} role}), \\[4pt]
    \frac{1}{q}\left(\Delta u_0 \oslash \sigma_{\mathrm{prefix}}\right) W_{\mathrm{prefix}}, & q > s \quad (\text{\emph{context} role}),
  \end{cases}
  \label{eq:l0_backbone_diff}
\end{equation}
where $\oslash$ denotes elementwise division.
\end{proposition}
\begin{proof}
Immediate from \Cref{eq:cf_diff} by adding and subtracting $h_q^{(\ell)}(x) - h_q^{(\ell)}(x_{s\leftarrow u})$. For $j_2 = 0$, the position one-hot $\mathrm{onehot}(q)$ is invariant under $x \mapsto x_{s\leftarrow u}$; at $q=s$, the prefix $0 \dots s-1$ is unchanged so only the current-position block changes by $\Delta u_0$; at $q > s$, the current position $q$ is unchanged while the prefix mean $q^{-1}\sum_{i<q} u_{i,0}$ changes by $q^{-1}\Delta u_0$.
\end{proof}

\Cref{prop:rebasing} guarantees that re-referencing a late-layer dictionary from $L_{\ell-1}$ to $L_0$ is algebraically exact and requires zero additional model forward passes whenever the unnormalized raw state shifts $h_q^{(\ell)}(x) - h_q^{(\ell)}(x_{s\leftarrow u})$ are accumulated. Direct unpermuted column rebuilds under the 8$\times$ $L_0$ null pipeline (\texttt{nulls.py}, \texttt{draw0.json}) agree with direct forward accumulation to relative Frobenius error $1.65\times 10^{-4} / 1.75\times 10^{-4}$ (Gemma \texttt{self}/\texttt{ctx}) and $1.43\times 10^{-4} / 1.56\times 10^{-4}$ (Llama \texttt{self}/\texttt{ctx}), while \texttt{null\_data\_replay.tsv} confirms exact zero behavioral discrepancy (\texttt{max\_diff = 0}) when replaying stored real dictionary columns directly through the null pipeline (\Cref{app:stats}).

\subsection{Batched Two-Pass Gram--Schmidt (CGS2) Gram-OMP and Memory Footprint}

To maintain numerical stability at scale (including up to $P > 80\text{k}$ dictionary columns), standard fixed-budget encoding executes support search in FP32 and the final fixed-support ridge solve in FP64 via Cholesky factorization (\Cref{alg:cholesky_omp}). On modern models (\texttt{modern\_sparse.py}), \Cref{alg:gram_omp} runs batched two-pass classical Gram--Schmidt reorthogonalization (\textbf{CGS2}, projecting onto all prior basis vectors simultaneously per pass) paired with either incremental Gram-row updates (when the dense FP32 Gram matrix $G = E^\top E$ fits in GPU memory) or matrix-free residual products $q_{b,t}^\top E$ (when $P$ is very large); earlier GPT-2 scripts also include an algebraically equivalent incremental-inverse implementation. All paths compare \emph{all} remaining unmasked columns at every step. For the expanded-support sweeps ($S = 64 \to 128 \to 256 \to 512$, \texttt{wide\_support.py}), each higher budget \emph{extends the frozen prior support path}: the solver restores the prior orthonormal span via FP64 reduced QR, screens candidate correlations in FP16 against a certified rounding upper bound, verifies shortlisted top-$k$ candidates in FP64 (automatically falling back to an exhaustive FP64 scan over all columns whenever a row is not certified), orthogonalizes via CGS2, and refits fresh FP64 ridge weights at the new support size. \Cref{tab:gram_memory} summarizes the exact dense FP32 Gram matrix footprint across all three models.

\begin{algorithm}[t]
\caption{Numerically Stable Two-Pass Gram--Schmidt (CGS2) Gram-OMP with FP64 Cholesky Ridge}
\label{alg:cholesky_omp}
\begin{algorithmic}[1]
\Require Batch of residuals $R \in \R^{B \times d}$, unit dictionary $E \in \R^{d \times P}$, token-name array $\mathrm{name}[1..P]$, per-item encoding budgets $S_b \le \min(d, |\mathcal{V}_{\mathrm{obs}}|)$ (grouped in descending order), ridge constant $\gamma = 0.1396484375$.
\State Initialize $r^{(0)} \leftarrow R$, $c^{(0)} \leftarrow R E \in \R^{B \times P}$, orthonormal basis $Q \in \R^{B \times S_{\max} \times d}$, and active mask $M \leftarrow \mathbf{1}_{B \times P}$ (support search in FP32).
\For{$t = 1, \dots, S_{\max}$}
  \State Restrict batch to active items with $S_b \ge t$.
  \State $p_{b,t} \leftarrow \arg\max_{p : M_{b,p}=1} |c^{(t-1)}_{b,p}|$ (lowest-index tie-break); set $M_{b,p} \leftarrow 0$ for all $p$ with $\mathrm{name}[p] = \mathrm{name}[p_{b,t}]$.
  \State Fetch selected atom $v \leftarrow E_{\cdot, p_{b,t}}$; perform \textbf{two-pass classical Gram--Schmidt (CGS2)} against $Q_{b, 1:t-1}$:
  \State \quad $v \leftarrow v - Q_{b,1:t-1}^\top (Q_{b,1:t-1} v)$; \quad $v \leftarrow v - Q_{b,1:t-1}^\top (Q_{b,1:t-1} v)$; \quad $q_{b,t} \leftarrow v / \norm{v}_2$.
  \State Compute projection coefficient $\alpha_{b,t} \leftarrow \inner{r^{(t-1)}_b}{q_{b,t}}$; update residual $r^{(t)}_b \leftarrow r^{(t-1)}_b - \alpha_{b,t} q_{b,t}$.
  \State Update correlations $c^{(t)}_b \leftarrow c^{(t-1)}_b - \alpha_{b,t} (q_{b,t}^\top E)$ (or equivalently via stored orthogonalized Gram rows).
\EndFor
\State For each item $b$, cast $E_{\mathcal{S}_b} \in \R^{d \times S_b}$ and $r^{(0)}_b$ to \textbf{FP64}, form $G_{\mathcal{S}_b \mathcal{S}_b} = E_{\mathcal{S}_b}^\top E_{\mathcal{S}_b}$, and solve $(G_{\mathcal{S}_b \mathcal{S}_b} + \gamma I) w_{\mathcal{S}_b} = E_{\mathcal{S}_b}^\top r^{(0)}_b$ via FP64 Cholesky factorization.
\end{algorithmic}
\end{algorithm}

\begin{table}[t]
\centering
\caption{\textbf{Dense FP32 Gram matrix footprint ($4 P^2$ bytes in decimal GB) at $1\times$ base width.} When $P$ exceeds GPU cache limits (e.g., $8\times$ Gemma full width $P=83{,}408$), \Cref{alg:cholesky_omp} seamlessly uses exact residual projections $q_{b,t}^\top E$ with identical selection semantics.}
\label{tab:gram_memory}
\small
\begin{tabular}{@{}lcccc@{}}
\toprule
\textbf{Model} & \textbf{Matched Width $P_{\mathrm{match}}$} & \textbf{Matched Gram (GB)} & \textbf{1$\times$ Full Width $P_{\mathrm{full}}$} & \textbf{1$\times$ Full Gram (GB)} \\
\midrule
GPT-2 Small (124M) & 19,088 & 1.457 & 27,206 & 2.961 \\
Gemma-2-2B         & 16,384 & 1.074 & 52,458 & 11.007 \\
Llama-3.1-8B       & 32,768 & 4.295 & 38,066 & 5.796 \\
\bottomrule
\end{tabular}
\end{table}

\subsection{KV-Isolated LM Evaluation and Vocabulary Hygiene}

\paragraph{Single-position KV-isolated replay.}
Replacing hidden states at all positions of a sequence simultaneously causes upstream reconstruction errors to compound across causal attention keys and values, confounding a layer's local fidelity with cascading drift. To isolate true single-site language-modeling fidelity, for every evaluated query position $q$ in a window $x$: (i)~we first cache the exact unmodified key--value pairs of prefix positions $0 \dots q-1$ across all layers $\ell+1 \dots L_{\mathrm{depth}}$ from the true forward pass; (ii)~we inject $\hat{h}_q^{(\ell)}$ solely at position $q$ into block $\ell+1$ while holding the prefix KV cache completely unaltered; and (iii)~we read out the next-token log-probabilities at position $q$ after the final LayerNorm/RMSNorm and unembedding head. Verifying this KV-cached replay with $\hat{h}_q^{(\ell)} = h_q^{(\ell)}$ against a full unmodified forward pass yields a maximum log-probability deviation of $< 2.59 \times 10^{-4}$ across all 12 layers of GPT-2 Small. CE recovery is defined relative to training-mean replacement $\bar{h}^{(\ell)}$: $\mathrm{Rec}(\hat{h}) = 1 - \frac{\mathrm{CE}(\hat{h}) - \mathrm{CE}(h)}{\mathrm{CE}(\bar{h}) - \mathrm{CE}(h)}$ (values slightly exceeding $100\%$ directly reflect lower empirical next-token CE on the held-out tokens by $\sim 0.003$--$0.007$ nats/token, with mild ridge denoising as one candidate explanation).

\paragraph{Canonical word-name filtering and token hygiene.}
Matching our exact modern-model data pipeline (\texttt{modern\_data.py}), we map each surface token $t_s$ to a canonical lowercase English word name $k = \mathrm{name}(t_s)$ by retaining tokens matching \texttt{r" ?[a-zA-Z]+"} and enforcing strict left and right word boundaries in context (checking leading whitespace, SentencePiece/BPE word-initial markers, or adjacent non-alphabetic boundaries, then stripping leading whitespace and lowercasing). Special control tokens (BOS, EOS, padding) and mid-word subword pieces are excluded from source replacement. Every canonical word observed at an eligible boundary-valid source position $s \in \{1, \dots, 14\}$ in $\mathcal{D}_{\mathrm{train}}$ receives dedicated \texttt{(k, self)} and \texttt{(k, ctx)} columns (aggregating \texttt{ctx} over readout indices $q = \max(5, s+1), \dots, 15$; \texttt{scale\_training\_data.py}, \texttt{nulls.py}) without any frequency cutoff (retaining singletons and rare words such as \texttt{bark}); replacement donors $u_m$ are drawn strictly from real observed corpus tokens at the exact same window index $s$ with $u_m \neq t_s$. On longer behavioral prompts ($q > 15$), Gemma and Llama linear backbones continue averaging over all preceding tokens while clamping the 16-bin position indicator to $\min(q, 15)$ (\texttt{modern\_forward.py}). When constructing \texttt{Named Matched} dictionaries truncated to an SAE's standard published column count $P_{\mathrm{SAE}}$ (\texttt{named\_indices} in \texttt{modern\_sparse.py}, \texttt{width\_membership.tsv}), words are ordered by descending training frequency: whenever $P_{\mathrm{SAE}} \ge |\mathcal{V}_{\mathrm{obs}}|$, every observed canonical word receives at least one role and the top $P_{\mathrm{SAE}} - |\mathcal{V}_{\mathrm{obs}}|$ words receive both roles (at 8$\times$, Llama $32{,}768$ retains all $26{,}212 / 26{,}212$ names with $6{,}556$ dual-role and $19{,}656$ single-role); whenever $P_{\mathrm{SAE}} < |\mathcal{V}_{\mathrm{obs}}|$, the top $\mathrm{round}(P_{\mathrm{SAE}} \cdot 5{,}485 / 19{,}088)$ words receive both roles (matching the GPT-2 control's dual-role fraction) and the remaining columns go to single roles, leaving Gemma ($16{,}384$) with $4{,}708$ dual-role words and $11{,}676 / 41{,}704$ distinct names, and GPT-2 ($19{,}088$) with $5{,}485$ dual-role words and $13{,}603 / 19{,}720$ distinct names (which also explains why GPT-2's matched distinct-name count shifts from $18{,}117$ at 4$\times$, where $P_{\mathrm{SAE}} > |\mathcal{V}_{\mathrm{obs}}|$, to $13{,}603$ at 8$\times$, where $P_{\mathrm{SAE}} < |\mathcal{V}_{\mathrm{obs}}|$). Consequently, expanding from width-matched to full width at 8$\times$ isolates pure second-role restoration on Llama ($+482$ net flips) while combining new word names and second roles on Gemma ($+21.26$ pp).

\subsection{Dual-Metric Training Exposure and Objective Structural Complexity Ledgers}

\begin{table}[t]
\centering
\caption{\textbf{Dual-metric training exposure ledger across all 12 scaling nodes plus the GPT-2 3,072-window and Gemma 8,192-article low-data runs.} We separately report unique corpus body tokens, perturbed donor forward windows (reusable across readout layers along a single forward pass; the Gemma 8,192-article run traverses L1--L24 and reads out L2, L8, L16, L24), and standard-width official SAE training token exposure (wide 65k Gemma Scope and 131k Llama Scope replication checkpoints use 8B and 1.6B tokens respectively).}
\label{tab:exposure_ledger}
\scriptsize
\setlength{\tabcolsep}{3.5pt}
\resizebox{\linewidth}{!}{%
\begin{tabular}{@{}lrrrrrrrr@{}}
\toprule
\textbf{Model / Node} & \textbf{Windows} & \textbf{Unique Body} & \textbf{Backbone} & \textbf{Distinct} & \textbf{Source} & \textbf{Donor Forwards} & \textbf{Official SAE} & \textbf{Unique Token} \\
 & $N_{\mathrm{win}}$ & \textbf{Tokens} & \textbf{Queries $N$} & \textbf{Names $|\mathcal{V}_{\mathrm{obs}}|$} & \textbf{Occs} & \textbf{(Shared Readouts)} & \textbf{Ref.\ Exposure} & \textbf{Ratio vs.\ SAE} \\
\midrule
GPT-2 (1/8)  & 3,072   & 49,152    & 12,288    & 5,836       & 28,148    & 450,368    & 6.88M pos.\ pres.\ (70 ep.) & 12.5\% windows \\
GPT-2 (1$\times$) & 24,576  & 393,216   & 98,304    & 13,603      & 222,060   & 3,552,960  & 6.88M pos.\ pres.\ (70 ep.) & 100\% base win. \\
GPT-2 (2$\times$) & 49,152  & 786,432   & 196,608   & 16,035      & 443,757   & 7,100,112  & 6.88M pos.\ pres.\ (70 ep.) & 2$\times$ base win. \\
GPT-2 (4$\times$) & 98,304  & 1,572,864 & 393,216   & 18,117      & 887,915   & 14,206,640 & 6.88M pos.\ pres.\ (70 ep.) & 4$\times$ base win. \\
GPT-2 (8$\times$)$^*$ & 196,608 & 3,145,728 & 786,432   & 19,720      & 1,780,327 & 28,485,232 & 6.88M pos.\ pres.\ (70 ep.) & 8$\times$ base win. \\
\midrule
Gemma (8k art.)   & 8,192   & 122,880   & 32,768    & 11,538      & 83,272    & 1,332,352  & 4,000,000,000 tok.\ (16k) & \textbf{0.00307\%} \\
Gemma (1$\times$) & 65,536  & 983,040   & 262,144   & 26,229      & 668,935   & 10,702,960 & 4,000,000,000 tok.\ (16k) & \textbf{0.0246\%} \\
Gemma (2$\times$) & 131,072 & 1,966,080 & 524,288   & 31,768      & 1,337,582 & 21,401,312 & 4,000,000,000 tok.\ (16k) & \textbf{0.0492\%} \\
Gemma (4$\times$) & 262,144 & 3,932,160 & 1,048,576 & 36,954      & 2,674,222 & 42,787,552 & 4,000,000,000 tok.\ (16k) & \textbf{0.0983\%} \\
Gemma (8$\times$) & 524,288 & 7,864,320 & 2,097,152 & 41,704      & 5,353,145 & 85,650,320 & 4,000,000,000 tok.\ (16k) & \textbf{0.1966\%} \\
\midrule
Llama (1$\times$) & 65,536  & 983,040   & 262,144   & 19,033      & 647,401   & 10,358,416 & 800,000,000 tok.\ (32k)   & \textbf{0.1229\%} \\
Llama (2$\times$) & 131,072 & 1,966,080 & 524,288   & 21,740      & 1,295,578 & 20,729,248 & 800,000,000 tok.\ (32k)   & \textbf{0.2458\%} \\
Llama (4$\times$) & 262,144 & 3,932,160 & 1,048,576 & 24,096      & 2,590,553 & 41,448,848 & 800,000,000 tok.\ (32k)   & \textbf{0.4915\%} \\
Llama (8$\times$) & 524,288 & 7,864,320 & 2,097,152 & 26,212      & 5,180,545 & 82,888,720 & 800,000,000 tok.\ (32k)   & \textbf{0.9830\%} \\
\bottomrule
\end{tabular}
}
\vspace{2pt}
\begin{flushleft}
\scriptsize $^*$GPT-2 1$\times$--4$\times$ draw exclusively from the WikiText-2 training pool; at 8$\times$ ($196{,}608$ windows), $47{,}345$ supplemental windows are drawn from title- and body-disjoint WikiText-103 training articles after WT2 exhaustion (\texttt{nodes/8/gpt2/training.json}).
\end{flushleft}
\end{table}

\begin{table}[t]
\centering
\caption{\textbf{Objective structural complexity ledger (avoiding asymmetric wall-clock latency claims).} Our framework trades single-step feed-forward SAE inference for deterministic $S$-step Gram-OMP online coding while eliminating all gradient updates during dictionary construction and encoding, per-layer re-training, and post-hoc LLM labeling, and reusing a single frozen ridge constant $\gamma$ across layers, budgets, and models.}
\label{tab:complexity_ledger}
\small
\resizebox{\linewidth}{!}{%
\begin{tabular}{@{}p{3.6cm}p{5.2cm}p{5.8cm}@{}}
\toprule
\textbf{Structural Axis} & \textbf{Standard SAE (Gemma/Llama Scope)} & \textbf{Ours (Counterfactual Lexical Basis, CLB)} \\
\midrule
Gradient updates per layer & $35{,}840$ steps (GPT-2) to $10^5$+ steps (2B/8B) & \textbf{0} (closed-form ridge + forward averaging) \\
Cross-layer sharing & Model forward passes can be shared, but separate SAE optimization per layer $\times$ width $\times$ $L_0$ & \textbf{Full}: one forward pass feeds all $L_{\mathrm{depth}}$ layers with closed-form updates \\
Reproducibility / Seeds & Non-convex; sensitive to seed, LR, dead latents & \textbf{100\% deterministic} given fixed corpus \& donor draw \\
Post-hoc labeling cost & Thousands of frontier-LLM prompts per layer in workflows generating text labels for features & \textbf{0} (atoms natively named by intervened token) \\
Online sparse coding given $B$ & $O(d P)$ single matrix--vector + TopK / JumpReLU & $O(dP + P S^2 + S^3)$ Gram path (CGS2; \texttt{modern\_sparse.py}) or $O(S d P + d S^2 + S^3)$ matrix-free path (dense $B$ adds $O(d^2)$ if uncached) \\
\bottomrule
\end{tabular}
}
\end{table}

\section{Statistical Inference, Null-Control Protocols, and Audit Ledger}
\label{app:stats}

\subsection{Clustered Confidence Intervals (Simultaneous vs.\ Pointwise) and Multiple Testing}
All evaluation splits contain correlated token positions within the same source article (WikiText-2: $60$ test articles, $4{,}096$ windows, $40{,}960$ next-token positions; WikiText-103: $2{,}048$ held-out confirm articles, $4{,}096$ windows, $40{,}960$ positions) or within paired prompt templates (24 crossed polysemy panels of $32$ frames $\times 32$ cue pairs $= 1{,}024$ quartets / $4{,}096$ sentences per panel in the 8$\times$ benchmark, with the nine \texttt{bank}/\texttt{bat} waves sharing frames and cue pairs under crossed frame-and-cue bootstrap resampling, alongside compact 64-quartet panels in the early GPT-2 L1 ablations, plus syntax and sentiment pairs). We therefore compute uncertainty strictly via \textbf{article-clustered} (or prompt-pair-clustered) paired bootstrap resampling ($B \ge 2{,}000$ resamples), conditioned on the frozen model and fitted dictionary (with cross-draw and cross-seed variability reported separately). To guard against false discoveries across multi-layer, multi-panel, or multi-budget sweeps (including all-12-layer GPT-2, 8,192-article Gemma, and $L_0$ multi-$K$ causal curves), we compute \textbf{simultaneous} 95\% confidence intervals adjusting critical values across the entire family via the studentized max-$|t|$ supremum distribution (or Bonferroni-simultaneous quantiles where noted); for single-endpoint contrasts (\Cref{tab:wide_reversal} matched-width ultra-wide checkpoints and layered blind semantic localization in \Cref{sec:exp_meaning}), we report \textbf{pointwise} clustered 95\% bootstrap percentile intervals (\texttt{scale\_native\_frontier.py}, \texttt{scale\_semantic.py}). For exact permutation tests over $R$ full dictionary rebuilds ($R \in \{31, 63, 255\}$), one-sided empirical $p$-values are defined conservatively as $p = (1 + \#\{\text{null} \ge \text{obs}\}) / (R + 1)$, followed by Holm--Bonferroni step-down correction~\citep{holm1979simple} across joint endpoint families (e.g., three causal endpoints \{\texttt{hits}, \texttt{delete}, \texttt{swap}\} yielding minimum achievable Holm $p = 3 / 64 = 0.046875$ for $R=63$).

\subsection{Four-Tier Null-Control Construction}
\begin{enumerate}
  \item \textbf{Random orthogonal displacement rotations (31 draws; \texttt{scale\_rotations.py}).} Hold each original sentence fixed while rotating the source-to-donor input embedding displacement $(u_{s,0}(x) - u_{s,0}(x_{s\leftarrow u})) R$ by a random orthogonal matrix $R \in O(d)$ before running the counterfactual forward pass, testing whether unaligned displacement geometry explains reconstruction.
  \item \textbf{Position-matched token-relabeling full dictionary rebuilds (255 draws on GPT-2 L1; 31 draws on Gemma L24 / Llama L30; \texttt{nulls.py}).} Randomly permute occurrence labels \emph{within each source position $s$} across the training corpus (preserving each word's exact count at position $s$, total dictionary column count, and unit column norm while allowing inter-column angles and sparse reconstruction capacity to vary), re-average all counterfactual differences into a brand-new full-width dictionary, and re-run the entire evaluation pipeline to test which endpoints gain from pooling differences under true word identity.
  \item \textbf{63-dictionary rebuilt \emph{causal} null controls (12/12 model-nodes).} Execute 63 complete position-matched token-relabeled dictionary rebuilds under the exact $L_0$ + \texttt{16/16} causal pipeline on GPT-2 L11, Gemma L24, and Llama L30 across all four scaling nodes ($1\times$--$8\times$), re-running full top-10 semantic \texttt{hits}, multi-$K$ directed \texttt{delete}, and multi-$K$ directed \texttt{swap} replay for every null dictionary.
  \item \textbf{2,048-pair single-feature blind semantic localization audit \& frozen substitutability.} Select the single active column $p$ in recipient $A$ maximizing $|w_{A,p}| - |w_{B,p}|$ (setting $w_{B,p} = 0$ when column $p$ is absent from $B$, so \texttt{self} and \texttt{ctx} columns are distinguished during blind selection; \texttt{scale\_semantic.py}), and present a frozen instruction-tuned judge (Gemma-2-2B-IT) with only the two held-out contexts (A vs.\ B) and the single descriptor $k(p)$ (our raw canonical word name) vs.\ the matching public Neuronpedia SAE description (\texttt{label\_sources.json}; Gemma L24 uses canonical \texttt{average\_l0\_75} so feature IDs align with Neuronpedia descriptions) across 2,048 balanced pairs ($1{,}024$ per depth: L2 and L24/L30). To neutralize position preference, the judge evaluates each pair twice with A/B context order swapped, orients both A/B logit differences toward the target context, and averages the two margins (\texttt{label\_audit.py}): positive mean earns $1$, negative mean earns $0$, and exact zero mean or a missing public description earns $0.5$ (thus, even when the two presentation orders disagree on raw argmax, as occurs frequently for both named words and public descriptions (\texttt{order\_agreement} of $31/1{,}024$ vs.\ $57/1{,}024$ on Gemma L24 and $22/1{,}024$ vs.\ $92/988$ on Llama L30), the stronger preference decides the pair; on Llama L30, all $36/1{,}024$ missing public descriptions correspond to repeated selection of the single feature ID \texttt{23097} vs.\ $100\%$ coverage for named words, \texttt{label\_localization\_by\_layer.tsv}). Because each representation independently selects its own feature on every pair before presenting its descriptor to the judge, this protocol compares the two complete ``feature-selection + descriptor'' pipelines. Uncertainty uses paired crossed frame-and-cue 95\% CIs alongside post-hoc stratification by word occurrence (\texttt{audited\_labels.json}, \Cref{tab:blind_strat}). Independently, for frozen contextual substitutability, we take the top-10 active self-role words ranked by $|w|$, excluding the target word itself and keeping only candidates tokenized as a single readout token (\texttt{scale\_substitutes.py}), insert them at the target position following the prompt prefix, and compare their frequency-matched log-probability percentile rank under the matching sense prompt vs.\ the opposite sense prompt.
\end{enumerate}

\subsection{Numerical Audit and Reproducibility Ledger}
Every headline table and figure was independently recomputed from raw saved states and verified against automated audit scripts:
\begin{itemize}
  \item \textbf{GPT-2 forward chain and reconstruction replay:} 256 original/replaced windows verified bitwise identical across all 12 blocks (\texttt{max\_diff = 0}); 1,560 layer $\times$ split $\times$ method reconstruction scores independently recomputed from raw states with max absolute difference $< 1.23 \times 10^{-15}$ (FP64 machine precision); L1/L2/L6 222,060-occurrence table rebuild matches archives to relative error $< 9 \times 10^{-6}$.
  \item \textbf{KV-isolated LM replay:} Verified against full sequence forward passes across all 12 layers with max log-probability deviation $< 2.59 \times 10^{-4}$.
  \item \textbf{Late-$L_0$ supplementary package (\texttt{1,661/1,661} jobs):} All 1,792 core curve rows and 5,888 expanded-support rows independently verified via \texttt{verify\_curves.py}; \texttt{null\_data\_replay.tsv} (\texttt{publish.py}) confirms exact zero behavioral discrepancy (\texttt{max\_diff = 0} across flip counts, top-10 hit differences, and mean logit shifts) when replaying stored real dictionary columns directly through the null pipeline, whereas unpermuted column rebuilds accumulated from FP16 per-occurrence materials (\texttt{nulls.py}, \texttt{draw0.json}, \texttt{rebuilt\_causal.tsv}) match stored columns to relative Frobenius error $1.65$--$1.75\times 10^{-4}$ (Gemma) and $1.43$--$1.56\times 10^{-4}$ (Llama) at 8$\times$ with tiny floating-point replay differences (e.g., Gemma 8$\times$ \texttt{swap} $0.174825$ vs.\ $0.174547$) and identical significance outcomes; and exact FP32 suffix replay achieves 32-point path-integral sum closure error $\le 1.49\times 10^{-5}$ logit (Gemma) and $\le 5.63\times 10^{-6}$ logit (Llama).
\end{itemize}

\section{Extended Reconstruction, Low-Data, and Boundary Diagnostics}
\label{app:ext_recon}

\subsection{GPT-2 Small 1/8-Window (3,072-Window) Matched Decoder Control}

\Cref{tab:gpt2_3072_control} complements \Cref{sec:exp_fidelity} by showing that even when our CLB is built from only \textbf{3,072 windows} ($1/8$ of the SAE's corpus, yielding $11{,}672$ columns from $5{,}836$ distinct word names), placing the full-data 70-epoch $19{,}088$-column SAE decoder on our identical backbone and Gram-OMP solver (\texttt{gpt2\_3072\_decoder\_control.tsv}, \texttt{all\_native\_columns}) still leaves our narrower CLB ahead on \textbf{6/6 $R^2$} (all 6 CIs $>0$), \textbf{6/6 KL} (4/6 CIs $>0$; L1 spans zero), and \textbf{5/6 CE} (lone point-estimate exception: L6 WT103, $5.142006$ vs.\ $5.141873$; L11 WT2 is $5.153896$ vs.\ $5.156250$, favoring our CLB; 5/6 CE CIs span zero).

\begin{table}[t]
\centering
\caption{\textbf{GPT-2 Small 1/8-window (3,072-window) matched-decoder control (\texttt{all\_native\_columns}).} Comparing our $11{,}672$-column CLB (built from $1/8$ of the SAE's data) against the full-data ($24{,}576$ windows, 70 epochs) $19{,}088$-column SAE decoder under the \emph{exact same} linear backbone and Gram-OMP ridge solver.}
\label{tab:gpt2_3072_control}
\small
\begin{tabular}{@{}llccc@{}}
\toprule
\textbf{Layer} & \textbf{Corpus} & \textbf{$R^2$ (\%): Named ($11.7\text{k}$) vs.\ SAE ($19.1\text{k}$)} & \textbf{$\Delta R^2$ (pp)} & \textbf{Point Winner ($R^2$ / CE / KL)} \\
\midrule
L1  & WT2   & \textbf{77.18} vs.\ 64.04 & $\mathbf{+13.14}$ & Named / Named / Named \\
L1  & WT103 & \textbf{76.25} vs.\ 62.74 & $\mathbf{+13.50}$ & Named / Named / Named \\
L6  & WT2   & \textbf{93.78} vs.\ 93.05 & $\mathbf{+0.74}$  & Named / Named / Named \\
L6  & WT103 & \textbf{93.80} vs.\ 93.06 & $\mathbf{+0.74}$  & Named / SAE   / Named \\
L11 & WT2   & \textbf{95.55} vs.\ 95.09 & $\mathbf{+0.45}$  & Named / Named / Named \\
L11 & WT103 & \textbf{95.49} vs.\ 95.02 & $\mathbf{+0.48}$  & Named / Named / Named \\
\bottomrule
\end{tabular}
\end{table}

\subsection{Gemma-2-2B Extreme Low-Data (8,192 Articles = 0.00307\% of 16k Gemma Scope)}

\Cref{tab:gemma_8192} reports all four evaluated depths (\texttt{L2, L8, L16, L24}, traversed via L1--L24) of our extreme low-data Gemma-2-2B experiment using only \textbf{8,192 FineWeb-Edu articles} ($122{,}880$ body tokens, $11{,}538$ distinct word names, $83{,}272$ occurrences, $1{,}332{,}352$ donor forward windows; $1/32{,}552$ of 16k Gemma Scope's 4B tokens). In the new-article sequence, 8,192 articles was the first tested L2 draw reaching 30/30 positive point differences, and the remaining three depths were registered prior to inspecting their outcomes (\texttt{gemma\_article\_depths.py}); all 120 endpoints (4 layers $\times$ \{WT2 $R^2$/CE/KL, WT103 $R^2$/CE/KL, 24 controlled panels\}) achieve simultaneous 95\% CIs strictly above zero on this draw. Separately, three disjoint 16,384-window draws on Gemma L2 (zero shared windows, though sharing $6{,}995$--$7{,}058$ articles pairwise, \texttt{ledger.md}, which motivates the separate 8,192 new-article single-window test above) each sweep 30/30 endpoints against the \emph{native} SAE ($90/90$ simultaneous CIs $>0$), while on the first 16,384-window draw our truncated width-matched ($16{,}384$-column) decoder control beats the matched-backbone+OMP official decoder on \textbf{17/24 controlled panels} and \textbf{0/6 natural endpoints} (e.g., \texttt{crane} $+6.11$ pp, \texttt{bark} $+6.01$ pp, \texttt{seal} $+6.83$ pp, \texttt{pitcher} $+3.40$ pp, \texttt{spring} $+3.14$ pp; \texttt{match} $-5.72$ pp and natural WT2/WT103 $-1.86/-1.78$ pp).

\begin{table}[t]
\centering
\caption{\textbf{Gemma-2-2B extreme low-data sweep at 8,192 articles ($122{,}880$ body tokens = 0.00307\% of Gemma Scope's 4B tokens).} Wins \textbf{120/120} endpoints simultaneously across all 4 depths with simultaneous 95\% CIs $> 0$.}
\label{tab:gemma_8192}
\small
\resizebox{\linewidth}{!}{%
\begin{tabular}{@{}lccccc@{}}
\toprule
\textbf{Layer} & \textbf{WT2 $R^2$ (\%)} & \textbf{WT103 $R^2$ (\%)} & \textbf{24-Panel Mean (\%)} & \textbf{WT2 CE} & \textbf{WT2 KL} \\
\midrule
Gemma L2  & \textbf{66.72} vs.\ 56.76 & \textbf{66.58} vs.\ 56.27 & \textbf{45.14} vs.\ 25.71 & \textbf{4.6154} vs.\ 4.6326 & \textbf{0.0176} vs.\ 0.0421 \\
Gemma L8  & \textbf{82.97} vs.\ 65.43 & \textbf{82.78} vs.\ 65.14 & \textbf{78.67} vs.\ 55.89 & \textbf{4.5999} vs.\ 4.6451 & \textbf{0.0126} vs.\ 0.0395 \\
Gemma L16 & \textbf{83.61} vs.\ 63.67 & \textbf{83.42} vs.\ 63.38 & \textbf{81.31} vs.\ 47.40 & \textbf{4.6110} vs.\ 4.7480 & \textbf{0.0222} vs.\ 0.1262 \\
Gemma L24 & \textbf{92.02} vs.\ 65.95 & \textbf{91.97} vs.\ 65.62 & \textbf{85.59} vs.\ 35.01 & \textbf{4.6652} vs.\ 5.0163 & \textbf{0.0532} vs.\ 0.3406 \\
\bottomrule
\end{tabular}
}
\end{table}

\subsection{Deep Blind Semantic Localization Stratification and Control-Noun Probe Archive}

\Cref{tab:blind_strat} presents the complete same-subset paired stratification of the 8$\times$ deep-layer single-feature blind semantic localization audit (\Cref{sec:exp_meaning}, \texttt{audited\_labels.json}), evaluated with the same crossed frame-and-cue bootstrap resampling (\texttt{scale\_semantic.py}). In addition, on GPT-2 Small (\Cref{sec:exp_fidelity}), extending the 24-panel true-state linear sense probe ($24{,}576$ pairs: L1 $99.54\%$ ordered / $92.60\%$ individual) with two extra diagnostic control-noun swaps for \texttt{crane} (\texttt{detail} and \texttt{object}; $26{,}624$ pairs total) leaves accuracy unchanged (L1 $99.58\%$ ordered / $92.56\%$ individual; L3--L11 $99.89\%$--$99.99\%$ ordered / $93.70\%$--$95.62\%$ individual).

\begin{table}[t]
\centering
\caption{\textbf{Post-hoc same-subset paired stratification of 8$\times$ deep-layer blind semantic localization (\texttt{audited\_labels.json}, \texttt{label\_localization\_by\_layer.tsv}).} Both models evaluate the same $1{,}024$ deep context pairs against matching public Neuronpedia descriptions (Gemma L24 canonical \texttt{average\_l0\_75}; Llama L30 has $36/1{,}024$ missing public labels scored $0.5$ vs.\ $100\%$ coverage for named words). The \emph{absent-from-both} subset spans $869$ distinct context pairs ($1{,}473$ model-pair evaluations, $604$ overlapping). Paired differences (\texttt{Named} minus \texttt{Public}) use crossed frame-and-cue 95\% CIs.}
\label{tab:blind_strat}
\small
\resizebox{\linewidth}{!}{%
\begin{tabular}{@{}llcccc@{}}
\toprule
\textbf{Model / Layer} & \textbf{Selected Word Occurrence} & \textbf{Pairs ($n$)} & \textbf{Named Raw Word (\%)} & \textbf{Public Neuronpedia (\%)} & \textbf{Paired Diff.\ (pp)} \\
\midrule
Gemma L24 & All deep pairs              & 1,024 & 70.51 & 76.95 & $-6.45\;[-12.55, -0.10]$ \\
Gemma L24 & Absent from both contexts   & 742   & \textbf{81.20} & 79.99 & $+1.21\;[-5.35, +7.69]$ \\
Gemma L24 & Present in both ($255/258$ target) & 258 & 37.02 & 67.64 & $-30.62\;[-44.86, -15.51]$ \\
Gemma L24 & Present in one context      & 24    & \textbf{100.00} & 83.33 & $+16.67$ \\
\midrule
Llama L30 & All deep pairs              & 1,024 & 70.65 & 77.00 & $-6.35\;[-12.01, -0.71]$ \\
Llama L30 & Absent from both contexts   & 731   & \textbf{76.95} & 78.52 & $-1.57\;[-7.79, +4.51]$ \\
Llama L30 & Present in both ($231/233$ target) & 233 & 43.99 & 69.74 & $-25.75\;[-39.55, -11.34]$ \\
Llama L30 & Present in one context      & 60    & \textbf{97.50} & 86.67 & $+10.83$ \\
\bottomrule
\end{tabular}
}
\end{table}

\subsection{Natural-Pair Amplitude Calibration, Disjoint-Half Stability, and Full Llama L2 Diagnosis}

\Cref{tab:scalar_disjoint} documents two cross-architecture diagnostics supporting \Cref{sec:exp_fidelity}: (1)~at $8\times$ across all three model families on natural WikiText pairs (\texttt{scalar\_ceiling.tsv}), fitting a post-hoc oracle scalar multiplier $\alpha^\star$ to $E_{\mathcal{S}} w_{\mathcal{S}}$ yields $\alpha^\star \in [1.09, 1.15]$ with at most $+0.44$ pp additional $R^2$ (peaking at GPT-2 L3 WT2 $+0.440$ pp, WT103 $+0.428$ pp; on Gemma L2, $\alpha^\star = 1.1001 / 1.0967$ adds $+0.163 / +0.153$ pp; on Llama L2, $\alpha^\star = 1.1276 / 1.1226$ adds $+0.233 / +0.220$ pp, leaving $-2.616 / -2.626$ pp vs.\ native Llama Scope), verifying that overall natural-pair amplitude is well-calibrated without tuning $\gamma = 0.1396484375$, whereas individual early-layer controlled interactions can exhibit larger post-hoc amplitude error (e.g., on GPT-2 L1 \texttt{crane}, the post-hoc optimal scalar $\alpha^\star = 0.542$ lifts panel $R^2$ from $11.31\% \to 39.37\%$, consistent with \Cref{sec:exp_fidelity}'s finding that controlled panel-mean squared gain error starts at $5.34\%$ in L1 before decaying to $0.20\%$--$0.42\%$ across L6--L12); and (2)~two completely disjoint $1\times$ ($65{,}536$-window) draws (total $2\times$, \texttt{disjoint\_halves.tsv}) reproduce L2 WT2/WT103 $R^2$ with all four observed differences strictly below $0.08$ pp in absolute value.

\begin{table}[t]
\centering
\caption{\textbf{Natural-pair amplitude calibration (8$\times$, \texttt{scalar\_ceiling.tsv}) and two-draw disjoint stability (two disjoint 1$\times$ / 65,536-window halves, total 2$\times$, \texttt{disjoint\_halves.tsv}) on WT2/WT103.} Even at the 8$\times$ post-hoc natural-pair scalar ceiling, Llama L2 trails native Llama Scope by $-2.616 / -2.626$ pp, showing that global amplitude calibration explains only a small fraction of the early-layer gap.}
\label{tab:scalar_disjoint}
\small
\resizebox{\linewidth}{!}{%
\begin{tabular}{@{}lcccc@{}}
\toprule
\textbf{Model / Layer} & \textbf{8$\times$ Optimal $\alpha^\star$ (WT2 / 103)} & \textbf{8$\times$ Ceiling Gain (pp)} & \textbf{8$\times$ Gap vs.\ Native After $\alpha^\star$} & \textbf{Disjoint 1$\times$ $\Delta R^2$ (WT2 / 103)} \\
\midrule
GPT-2 (L1--L12 range) & 1.092--1.147 & $\le +0.440$ (L3 max) & Strictly ahead (all 12 layers) & --- \\
Gemma L2              & 1.1001 / 1.0967 & $+0.163$ / $+0.153$ & Strictly ahead ($+20.05 / +20.53$ pp) & $-0.043$ / $+0.022$ pp \\
Llama L2              & 1.1276 / 1.1226 & $+0.233$ / $+0.220$ & \textbf{$-2.616$ / $-2.626$ pp} & $+0.007$ / $+0.075$ pp \\
\bottomrule
\end{tabular}
}
\end{table}

\paragraph{Complete diagnosis of the Llama-3.1-8B L2 high-frequency target gap.}
\Cref{tab:llama_l2_diag} traces Llama L2 from $4{,}096 \to 524{,}288$ windows on WT2 (note that donor tokens were freshly redrawn on shared windows at the $16{,}384 \to 65{,}536$ transition, \texttt{modern\_L2\_baseline\_and\_code\_gains.tsv}). Across the three observed doublings from $65\text{k} \to 131\text{k} \to 262\text{k} \to 524\text{k}$ windows, each doubling yields diminishing marginal total gains ($+1.04 \to +0.52 \to +0.21$ pp): both backbone and lexical code contribute on the first two doublings ($+0.84 / +0.41$ pp backbone; $+0.20 / +0.11$ pp code), before the code's $4\times \to 8\times$ marginal gain reaches near zero ($-0.00074$ pp, $17.99\% \to 17.98\%$). Simultaneously, partitioning evaluated WT2 pairs by first-node target word frequency (\texttt{target\_frequency\_scores.tsv}) locates where the $-2.85$-pp gap sits: the \textbf{103 high-frequency targets} ($>512$ occurrences at $1\times$, all canonical alphabetic words inside our vocabulary such as \texttt{the}, \texttt{of}, \texttt{and}, \texttt{system}, \texttt{work}, \texttt{children}) carry \textbf{78.50\%} of WT2 truth energy ($5{,}616$ pairs; named $72.89\%$ vs.\ native $76.62\%$) and contribute \textbf{$-2.93$ pp} to the overall gap, whereas on the remaining \textbf{755 lower-frequency alphabetic words} ($21.50\%$ energy; $1{,}908$ pairs), our dictionary shows a slightly positive point estimate ($62.18\%$ vs.\ $61.80\%$, $+0.38$ pp, simultaneous 95\% CI $[-2.22, +2.99]$, contributing $+0.08$ pp), and scaling $1\times \to 8\times$ yields significantly larger gains on these lower-frequency words ($+0.53$ pp $[+0.10, +0.96]$ on WT2; $+0.61$ pp $[+0.10, +1.13]$ on WT103).

\begin{table}[t]
\centering
\caption{\textbf{Llama-3.1-8B L2 scaling trajectory (WT2, $4{,}096 \to 524{,}288$ windows) showing diminishing marginal gains across observed doublings and near-zero $4\times \to 8\times$ code increment.} Note that the $16{,}384 \to 65{,}536$ transition redraws donors on shared windows (\texttt{modern\_L2\_baseline\_and\_code\_gains.tsv}).}
\label{tab:llama_l2_diag}
\small
\resizebox{\linewidth}{!}{%
\begin{tabular}{@{}rccccc@{}}
\toprule
\textbf{Window Step} & \textbf{Backbone $R^2$ (\%)} & \textbf{Code Gain over $B$ (\%)} & \textbf{Total $R^2$ (\%)} & \textbf{$\Delta$ Total $R^2$} & \textbf{Gap vs.\ Native ($73.44\%$)} \\
\midrule
4,096 $\to$ 16,384   & $-29.43 \to 44.84$ & $45.31 \to 17.99$ & $15.88 \to 62.83$ & $+46.95\%$ & $-10.61\%$ \\
16,384 $\to$ 65,536  & $44.84 \to 51.14$  & $17.99 \to 17.67$ & $62.83 \to 68.81$ & $+5.98\%$  & $-4.63\%$ \\
65,536 $\to$ 131,072 & $51.14 \to 51.98$  & $17.67 \to 17.87$ & $68.81 \to 69.85$ & $+1.04\%$  & $-3.58\%$ \\
131,072 $\to$ 262,144& $51.98 \to 52.39$  & $17.87 \to 17.99$ & $69.85 \to 70.37$ & $+0.52\%$  & $-3.06\%$ \\
262,144 $\to$ 524,288& $52.39 \to 52.60$  & \textbf{$17.99 \to 17.98$} & $70.37 \to 70.59$ & $+0.21\%$  & \textbf{$-2.85\%$} \\
\bottomrule
\end{tabular}
}
\end{table}

\section{Design Ablations and Negative-Result Archive}
\label{app:ablations}

\subsection{Full Forward Trajectory vs.\ Single-Block Static Relay (L2)}
Could deeper dictionaries be built cheaply by injecting static L1 unit column differences into Block~2 instead of propagating real input-token replacements through the intact network? On GPT-2 L2 under the identical L1 backbone, single-block static-column relay achieves $91.80\%$ natural WT2 but stalls at \textbf{57.87\%} across the six extended polysemy panels (\texttt{crane} $43.32\%$). Transplanting the exact L1 source-position state from a genuinely replaced sequence recovers \textbf{+17.67 pts} on six-word mean to \textbf{75.54\%} (\texttt{crane} $58.19\%$; natural WT2 $92.19\%$), and propagating the full real-token replacement sequence end-to-end adds another $+0.29$ pts on six-word mean (\textbf{75.83\%}, \texttt{crane} $58.90\%$) plus $+0.90$ pts on natural WT2 (\textbf{93.09\%}). Thus, recovering the word's true \emph{in-sentence} L1 shift already captures nearly all of the L2 disambiguation fidelity lost by static-column relay, while full replaced-sequence trajectories further sharpen natural reconstruction, directly explaining why retaining each replacement's intact forward trajectory is worthwhile at build time.

\subsection{Full \texorpdfstring{$2 \times 2$}{2x2} Donor Factorial (\texorpdfstring{$M_{\mathrm{self}}, M_{\mathrm{ctx}} \in \{1, 16\}$}{M\_self, M\_ctx in \{1, 16\}})}

\begin{figure}[t]
  \centering
  \includegraphics[width=0.82\linewidth]{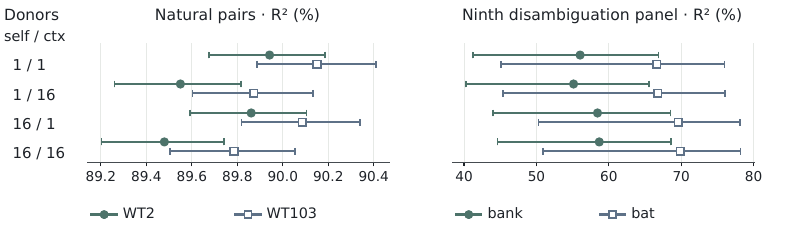}
  \caption{\textbf{Full $2 \times 2$ donor-count factorial ($M_{\mathrm{self}}, M_{\mathrm{ctx}} \in \{1, 16\}$) on GPT-2 Small L1.} Multi-donor averaging ($M=16$) suppresses rare-word noise and maximizes controlled polysemy disambiguation.}
  \label{fig:donor_factorial}
\end{figure}

\Cref{fig:donor_factorial} and \Cref{tab:donor_factorial} evaluate all four combinations of $(M_{\mathrm{self}}, M_{\mathrm{ctx}}) \in \{1, 16\}^2$ on GPT-2 L1. Moving $M_{\mathrm{self}}$ from $1 \to 16$ raises controlled ninth-batch \texttt{bank} by $+2.40$ to $+3.55$ pts and \texttt{bat} by $+2.96$ to $+3.13$ pts; moving $M_{\mathrm{ctx}}$ from $1 \to 16$ slightly lowers natural WT2 $R^2$ from $89.86\% \to 89.48\%$ ($-0.38$ pp) while yielding the highest controlled disambiguation (\texttt{16/16}: \texttt{bank} $58.68\%$, \texttt{bat} $69.88\%$) and dramatically boosting late-layer semantic purity (GPT-2 L11 top-10 preset hits jump from $208/22$ under \texttt{16/1} to \textbf{286/19 = 15.1$\times$} under \texttt{16/16}). Matching \Cref{sec:method_dict}, we adopt \texttt{16/16} across all Gemma-2-2B and Llama-3.1-8B experiments, GPT-2 fixed-sparsity and L1 dual-role ablations, and GPT-2 L11 main causal sweeps, while retaining \texttt{16/1} for the GPT-2 all-12-layer scaling benchmark and 3-seed residual-SAE controls.

\begin{table}[t]
\centering
\caption{\textbf{GPT-2 Small L1 donor factorial exact scores ($R^2$ \% with 95\% CIs; slight last-digit differences from \Cref{tab:l1_ladder} on \texttt{16/1} reflect separate replay runs).}}
\label{tab:donor_factorial}
\small
\begin{tabular}{@{}lcccc@{}}
\toprule
\textbf{Config ($M_{\mathrm{self}} / M_{\mathrm{ctx}}$)} & \textbf{WT2 (\%)} & \textbf{WT103 (\%)} & \textbf{Ninth \texttt{bank} (\%)} & \textbf{Ninth \texttt{bat} (\%)} \\
\midrule
\texttt{both1} (1 / 1)        & \textbf{89.94} [89.68, 90.19] & \textbf{90.15} [89.89, 90.41] & 56.04 [41.24, 66.85] & 66.63 [45.13, 76.01] \\
\texttt{self1\_ctx16} (1 / 16)& 89.55 [89.26, 89.82] & 89.87 [89.60, 90.13] & 55.13 [40.25, 65.56] & 66.76 [45.37, 76.08] \\
\texttt{self16\_ctx1} (16 / 1)& 89.86 [89.59, 90.11] & 90.09 [89.82, 90.34] & 58.44 [44.01, 68.50] & 69.60 [50.28, 78.10] \\
\texttt{union} (16 / 16)      & 89.48 [89.20, 89.74] & 89.79 [89.51, 90.05] & \textbf{58.68} [44.59, 68.57] & \textbf{69.88} [50.92, 78.18] \\
\bottomrule
\end{tabular}
\end{table}

\subsection{Solver, Constraint, and Architectural Ablation Matrix}

\Cref{tab:solver_ablations} consolidates nine alternative variants tested during the development of Route~A, documenting how each historical comparison empirically supports unit-normalized open-vocabulary Gram-OMP with signed fixed-support ridge.

\begin{table}[t]
\centering
\caption{\textbf{Empirical design-choice ablations of alternative solvers, constraints, and architectural couplings on GPT-2 Small.} Rows document the empirical basis for each adopted choice across its respective historical evaluation split and dictionary (early single-role L1 context/self tables or L11 compact-8 benchmarks).}
\label{tab:solver_ablations}
\scriptsize
\setlength{\tabcolsep}{4pt}
\resizebox{\linewidth}{!}{%
\begin{tabular}{@{}p{3.9cm}p{6.5cm}p{4.3cm}@{}}
\toprule
\textbf{Rejected Variant} & \textbf{Empirical Measurement (Held-Out Test)} & \textbf{Final Adopted Choice} \\
\midrule
Exact Schur-complement ridge inside greedy selection & Strictly worse across $M \in \{1, 8, 16\}$ (e.g., $M=16$: \texttt{bank} $40.10\%$ vs.\ $42.26\%$; \texttt{bat} $57.83\%$ vs.\ $61.96\%$) & Unregularized Gram-OMP support + post-selection closed-form ridge \\
Unnormalized (raw-length) dictionary columns & Seventh-batch \texttt{bank} drops $46.22\% \to 39.25\%$, \texttt{bat} $37.25\% \to 28.79\%$ (WT2 $80.14\% \to 80.09\%$) & Unit $\ell_2$-normalized dictionary columns $e_{k,a}$ \\
Non-negative coding ($w_{\mathcal{S}} \ge 0$) & Drops seventh-batch WT2 $80.14\% \to 75.53\%$, \texttt{bank} $46.22\% \to 40.67\%$, \texttt{bat} $37.25\% \to 31.25\%$ & Signed coefficients $w_{\mathcal{S}} \in \R^{|\mathcal{S}|}$ \\
Single-step neural encoder / distillation & Natural WT2 collapses to $68.72\%$ (vs.\ $80.14\%$ single-role / $89.86\%$ dual-role OMP) & Deterministic zero-training Gram-OMP solver \\
Direct 8-step OMP (for compact causal edits) & Recovers only $2.14 / 8$ of true top-8 causal words; L11 equal-length flips crash $126 \to 63$ & Full 64-step support discovery before causal ranking \\
Removing ridge on fixed 64-word support & Early context-only L1: collinear blow-up (length ratio $8.26$, fourth-batch \texttt{bank} $-69.78\% \to +28.06\%$, \texttt{bat} $-182.51\% \to +5.92\%$ under dev $\gamma=0.4482421875$); L11 edit direction cosine $0.9977$ & Frozen dual-role fixed-support ridge $\gamma = 0.1396484375$ \\
Frequency truncation ($\ge 6$ or $\ge 10$ occs) & Drops rare disambiguating token \texttt{bark} (5 occs); lowers L1 $R^2$ by $-7.51$ pts vs.\ equal-width random subtables & Keep full observed vocabulary; denoise via $M=16$ donors \\
Static candidate-neighbor graph & Excludes true sense words (\texttt{finance}, \texttt{river}) in $56 / 64$ early \texttt{bank} quartets & Open full-vocabulary competition across all $P$ columns \\
Input-inversion weight binding (source-inversion coupling~\citep{companion2026paper1}) & Source-inversion vs.\ output code cosine only $0.0188$--$0.020$; inversion-only gives $40.60\%$ (zero gain over $B$); joint loss drops $80.14\% \to 66.34\%$ & Encode each layer's residual independently \\
\bottomrule
\end{tabular}
}
\end{table}

\subsection{Negative-Result Archive: Scope Boundary for Multi-Position Circuits}

To maintain complete scientific transparency and sharply delineate this paper's scope as a \emph{per-layer representation basis}, we archive two negative single-position transfer experiments that directly motivate follow-up cross-layer, multi-position circuit research:
\begin{enumerate}
  \item \textbf{Single-site dual-entity binding at the statement-final position:} Attempting to swap two bound entity--attribute pairs (e.g., \emph{``Alice lives in Paris; Bob lives in Tokyo''}) via a single edit at the \emph{statement-final position immediately prior to two independent follow-up queries} (\texttt{binding\_reference.py}, \texttt{scale\_binding.py}) fails for \emph{every} single-site intervention at the tested layer, including not only our CLB and SAE label edits, but even swapping the exact \emph{true hidden state} at that site (\texttt{same\_site}: \textbf{0 / 1,442} eligible scenarios on Gemma-2-2B and \textbf{0 / 2,128} on Llama-3.1-8B at 8$\times$), whereas swapping the bound attributes in the input text and re-running the forward pass (\texttt{reversed\_text}) achieves \textbf{544 / 1,442 (37.7\%)} on Gemma and \textbf{1,275 / 2,128 (59.9\%)} on Llama. Thus, editing only the statement-final site at the tested layer is insufficient for dual-query binding swaps, motivating multi-position cross-layer circuit localization in follow-up work.
  \item \textbf{Single-position Base$\to$IT refusal steering:} Across the 12 primary 8$\times$ Base$\to$IT refusal comparisons (\texttt{primary\_metrics.tsv}), 7 yield an exact zero difference and the remaining 5 admit only identification bounds because a subset of generated completions could not be definitively classified (e.g., on Llama's local rule over HarmBench unsafe prompts, the refusal-rate difference is bounded within $[-2.00, +2.25]$ pp). Whether multi-position template dependencies or instruction-tuning circuit shifts account for this null single-position transfer remains a follow-up question for cross-layer, multi-position circuit studies built \emph{atop} the per-layer named nodes established in this paper.
\end{enumerate}

\section{Extended Causal Diagnostics and Collinear Norm-Explosion Audit}
\label{app:ext_causal}

\subsection{Complete 12/12 Model-Node 63-Dictionary Rebuilt Causal Null Controls}

\Cref{tab:null63_full} reports all 12 model-nodes (GPT-2 L11, Gemma L24, Llama L30 $\times$ $1\times$--$8\times$) under the unified $L_0$ + \texttt{16/16} 63-dictionary full-rebuild null protocol (\Cref{app:stats}). Every single model-node sweeps top-10 semantic \texttt{hits} at \textbf{63/63} (Holm $p=0.046875$). Llama L30 passes \emph{all three} causal endpoints across \emph{all four} scaling nodes ($62$--$63/63$). On GPT-2 L11, \texttt{swap} passes $63/63$ across $2\times$--$8\times$, and at $8\times$ all three mean-logit-family endpoints (semantic hits, mean deletion margin shift, and mean swap margin shift) sweep $63/63$ (Holm $p=0.046875$). On Gemma L24, \texttt{hits} sweeps $4/4$ ($63/63$) and \texttt{swap} passes at $1\times$ ($63/63$, $59/63$ at $4\times/8\times$), while \texttt{delete} is non-significant ($32$--$49/63$) because position-matched relabeled Gemma rebuilds also achieve comparable deletion flip rates (potentially reflecting a dense on-manifold span under fixed-support ridge).

\begin{table}[t]
\centering
\caption{\textbf{Complete 12/12 model-node 63-dictionary rebuilt causal null-control ledger ($L_0$, \texttt{16/16}, \texttt{flip\_rate\_average\_K}).} Strict wins of the stored real dictionary out of 63 complete position-matched token-relabeled dictionary rebuilds and Holm-adjusted 3-endpoint $p$-values (computed within each model $\times$ node $\times$ endpoint family; minimum achievable Holm $p=0.046875$). Across families, \texttt{hits} queries the raw preset word list directly (\texttt{nulls.py}, allowing overlap with answer words; hence Llama 8$\times$ $0.22607$ vs.\ $0.15853$ in \Cref{sec:exp_causal}'s 6-category split that classifies answer words first); \texttt{flip\_rate\_average\_K} averages eligible flip rate across the 7 edit budgets $K$, whereas \texttt{mean\_logit\_average\_K} ($^\dagger$) pairs semantic hits with mean deletion and swap margin shifts across all receivers (\texttt{publish.py}). Ranking the same-path unpermuted rebuild (\texttt{draw0}) against the 63 nulls (\texttt{rebuilt\_causal.tsv}, \texttt{gpt2\_L11\_L0\_rebuilt\_causal.tsv}) yields identical Holm-0.05 pass/fail decisions across \emph{all 108 archived cells} (3 models $\times$ 4 nodes $\times$ 3 endpoints $\times$ 3 endpoint families; \texttt{hits} $12/12$ at $63/63$): within the 36 \texttt{flip\_rate\_average\_K} cells shown here, only $1/36$ shifts rank (Gemma 1$\times$ \texttt{delete}: $49/63 \to 50/63$), while across all 108 cells $7/108$ shift rank (maximum shift $4$ ranks). Bold entries indicate Holm-significant passes ($p < 0.05$).}
\label{tab:null63_full}
\footnotesize
\setlength{\tabcolsep}{4.5pt}
\begin{tabular}{@{}lc ccc ccc ccc@{}}
\toprule
\textbf{Model} & \textbf{Node} & \multicolumn{3}{c}{\textbf{Top-10 Semantic \texttt{hits}}} & \multicolumn{3}{c}{\textbf{Directed \texttt{delete}}} & \multicolumn{3}{c}{\textbf{Directed \texttt{swap}}} \\
\cmidrule(lr){3-5}\cmidrule(lr){6-8}\cmidrule(lr){9-11}
 &  & Real & Wins/63 & Holm $p$ & Real & Wins/63 & Holm $p$ & Real & Wins/63 & Holm $p$ \\
\midrule
GPT-2 L11 & 1$\times$ & 0.1509 & \textbf{63/63} & \textbf{0.0469} & 0.1326 & 25/63 & 0.6094 & 0.3439 & 62/63 & 0.0625 \\
GPT-2 L11 & 2$\times$ & 0.1178 & \textbf{63/63} & \textbf{0.0469} & 0.1331 & 26/63 & 0.5938 & 0.3477 & \textbf{63/63} & \textbf{0.0469} \\
GPT-2 L11 & 4$\times$ & 0.0977 & \textbf{63/63} & \textbf{0.0469} & 0.1318 & 22/63 & 0.6563 & 0.3438 & \textbf{63/63} & \textbf{0.0469} \\
GPT-2 L11 & 8$\times$$^\dagger$ & 0.1462 & \textbf{63/63} & \textbf{0.0469} & 0.1426 & 56/63 & 0.1250 & 0.3536 & \textbf{63/63} & \textbf{0.0469} \\
\midrule
Gemma L24 & 1$\times$ & 0.0684 & \textbf{63/63} & \textbf{0.0469} & 0.0478 & 49/63 & 0.2344 & 0.1803 & \textbf{63/63} & \textbf{0.0469} \\
Gemma L24 & 2$\times$ & 0.0459 & \textbf{63/63} & \textbf{0.0469} & 0.0481 & 46/63 & 0.3125 & 0.1770 & 54/63 & 0.3125 \\
Gemma L24 & 4$\times$ & 0.0601 & \textbf{63/63} & \textbf{0.0469} & 0.0479 & 43/63 & 0.3281 & 0.1770 & 59/63 & 0.1563 \\
Gemma L24 & 8$\times$ & 0.0548 & \textbf{63/63} & \textbf{0.0469} & 0.0465 & 32/63 & 0.5000 & 0.1748 & 59/63 & 0.1563 \\
\midrule
Llama L30 & 1$\times$ & 0.3292 & \textbf{63/63} & \textbf{0.0469} & 0.0304 & \textbf{63/63} & \textbf{0.0469} & 0.1511 & \textbf{63/63} & \textbf{0.0469} \\
Llama L30 & 2$\times$ & 0.2941 & \textbf{63/63} & \textbf{0.0469} & 0.0334 & \textbf{62/63} & \textbf{0.0469} & 0.1617 & \textbf{63/63} & \textbf{0.0469} \\
Llama L30 & 4$\times$ & 0.3144 & \textbf{63/63} & \textbf{0.0469} & 0.0313 & \textbf{62/63} & \textbf{0.0469} & 0.1483 & \textbf{63/63} & \textbf{0.0469} \\
Llama L30 & 8$\times$ & 0.2261 & \textbf{63/63} & \textbf{0.0469} & 0.0327 & \textbf{63/63} & \textbf{0.0469} & 0.1584 & \textbf{63/63} & \textbf{0.0469} \\
\bottomrule
\end{tabular}
\vspace{2pt}
\begin{flushleft}
\scriptsize $^\dagger$At GPT-2 L11 8$\times$, \texttt{mean\_logit\_average\_K} achieves \textbf{63/63} (Holm $p=0.0469$) on all three endpoints (\texttt{hits}, \texttt{delete} $1.219$ vs.\ $1.139$, \texttt{swap} $2.332$ vs.\ $2.118$).
\end{flushleft}
\end{table}

\subsection{Additive Margin-Push, FP32 Single-Deletion Diagnostics, and Margin-Stratified Recall}
In \Cref{tab:causal_components} ($8\times$, $L_0$, $S=64$), evaluating the simple additive threshold-crossing rule $m_B + m_C - m_0 < 0$ across \emph{all} eligible sentences that flip under neither \texttt{base} nor \texttt{code} alone yields precision / recall of \textbf{88.44\% / 96.10\%} ($3{,}650 / 3{,}798$ recalled) on Gemma L24 and \textbf{97.00\% / 94.73\%} ($4{,}780 / 5{,}046$ recalled) on Llama L30, while sentences predicted \emph{not} to flip ($m_B + m_C - m_0 \ge 0$) indeed remain unflipped on \textbf{4,214 / 4,362 (96.61\%)} on Gemma L24 and \textbf{2,169 / 2,435 (89.08\%)} on Llama L30, confirming that among receivers flipped by neither \texttt{base} nor \texttt{code} alone, additive margin superposition accurately separates which sentences flip under \texttt{both} from which remain unflipped.

\paragraph{Full 4-node FP32 suffix-replay diagnostics and unsigned Top-1 hit rates.}
Complementing \Cref{sec:exp_causal} (\Cref{fig:fp32_closure}), across all four scaling nodes (\texttt{causal\_strength\_adjacent\_fp32.tsv} using per-position matched support, $4{,}131{,}308$ deletions; \texttt{causal\_strength\_input\_fp32.tsv} at fixed $S=64$, $6{,}291{,}456$ deletions; GPT-2 L11 $r = 0.99966$--$0.99989$), primal encoding amplitude $|w|$ correlates only weakly with dual usage $|t|$ (Spearman $0.145$--$0.310$ adjacent [$0.189$--$0.290$ at 8$\times$] and $0.241$--$0.455$ $L_0$ [$0.250$--$0.455$ at 8$\times$]), while per-word median interference spans $\rho_{\mathrm{int}} \in [0.284, 0.872]$ (adjacent) and $[0.235, 1.442]$ ($L_0$; $[0.246, 1.398]$ at 8$\times$, exceeding $1$ when same-sign contributions reinforce). Moreover, evaluating the alternative \emph{unsigned} Top-1 criterion at 8$\times$, $L_0$, $S=64$ (identifying the active word whose deletion produces the largest \emph{absolute} margin change $|m(h_A) - m(h_A - v_{A,k})|$) yields descriptive hit rates of \textbf{91.62\%} (Gemma L24) and \textbf{94.21\%} (Llama L30) when ranking by $|t_{A,k}|$, vs.\ only \textbf{23.32\%} and \textbf{25.21\%} when ranking by $|w_{A,k}|$, confirming that readout gradients dramatically outperform primal amplitude even when sign is removed.

\Cref{tab:margin_recall} further stratifies all true-residual flips at $8\times$, $L_0$, $S=512$ (\texttt{all}, raw norm) by how strongly the opposite-sense answer leads after true-residual swap, separating overall recall on decisive ($\ge 2$ logit) flips (\textbf{99.89\%} Gemma, \textbf{99.64\%} Llama), the borderline ($<1$ logit) share of missed named flips (\textbf{86.8\%} Gemma, \textbf{81.1\%} Llama), and the bin-wise breakdown of the net recall gap against \texttt{official\_matched} (\textbf{72.8\% / 67.6\%} in $<1$ logit and \textbf{26.3\% / 30.4\%} [$87 / 277$ sentences] in $1$--$2$ logit).

\begin{table}[t]
\centering
\caption{\textbf{Post-hoc recall of true-residual flips stratified by post-swap opposite-sense margin ($8\times$, $L_0$, $S=512$, raw \texttt{all}).} Each cell reports \texttt{Named} / \texttt{Official Matched} recall on the exact bin count ($N$), followed by the bin's net sentence gap ($\Delta = \text{Off.-Match} - \text{Named}$). Decisive flips ($\ge 2$ logit) are reproduced at $>99.6\%$ on both models ($2{,}796/2{,}799$ Gemma; $4{,}976/4{,}994$ Llama); $<1$ logit accounts for $86.8\% / 81.1\%$ of missed named flips and $72.8\% / 67.6\%$ of the net recall gap, while $1$--$2$ logit accounts for $26.3\% / 30.4\%$ ($87 / 277$ sentences) of the net gap.}
\label{tab:margin_recall}
\footnotesize
\setlength{\tabcolsep}{4.5pt}
\resizebox{\linewidth}{!}{%
\begin{tabular}{@{}l cc cc@{}}
\toprule
\textbf{True-Residual Opposite-Sense Lead} & \multicolumn{2}{c}{\textbf{Gemma L24 ($N_{\mathrm{tot}}=5{,}803$)}} & \multicolumn{2}{c}{\textbf{Llama L30 ($N_{\mathrm{tot}}=10{,}051$)}} \\
\cmidrule(lr){2-3}\cmidrule(lr){4-5}
 & Named / Off.-Match Recall ($N$) & Net Gap $\Delta$ & Named / Off.-Match Recall ($N$) & Net Gap $\Delta$ \\
\midrule
$>0$ to $<1$ logit (borderline) & 30.23\% / 45.90\% ($1{,}538$) & 241 (72.8\%) & 32.29\% / 61.07\% ($2{,}137$) & 615 (67.6\%) \\
$1$ to $<2$ logit (moderate)    & 89.09\% / 95.02\% ($1{,}466$) &  87 (26.3\%) & 89.08\% / 98.56\% ($2{,}920$) & 277 (30.4\%) \\
$\ge 2$ logit (decisive)        & \textbf{99.89\%} / 100.00\% ($2{,}799$) &   3 (0.9\%)  & \textbf{99.64\%} / 100.00\% ($4{,}994$) &  18 (2.0\%)  \\
\midrule
\textbf{All true-residual flips} & \textbf{78.70\%} / 84.40\% ($5{,}803$) & 331 (100\%) & \textbf{82.25\%} / 91.30\% ($10{,}051$) & 910 (100\%) \\
\bottomrule
\end{tabular}
}
\end{table}

\subsection{Gemma Scope L24 Checkpoint Alignment Archive (\texorpdfstring{\texttt{average\_l0\_38}}{average\_l0\_38} vs.\ \texorpdfstring{\texttt{average\_l0\_75}}{average\_l0\_75})}
Across all standard 16k reconstruction and main causal tables, Gemma-2-2B Layer~24 uses a single unified official Gemma Scope checkpoint (\texttt{layer\_23/width\_16k/average\_l0\_38}), while the blind semantic localization audit (\Cref{sec:exp_meaning}, \Cref{tab:blind_strat}) uses canonical \texttt{average\_l0\_75} so feature IDs match public Neuronpedia descriptions (\texttt{label\_sources.json}). For complete backward comparability with earlier archived behavior runs that evaluated \texttt{average\_l0\_75}, our replay archive confirms that all qualitative conclusions are invariant: on 8$\times$ syntax, native \texttt{l0\_38} and \texttt{l0\_75} both flip $2{,}047 / 2{,}048$ (vs.\ our adjacent \texttt{both} $2{,}048$ and $L_0$ \texttt{code} $2{,}033$); on 8$\times$ sentiment, native \texttt{l0\_75} flips $1{,}873 / 2{,}161$ ($86.67\%$, vs.\ \texttt{l0\_38} $1{,}544$), while our adjacent \texttt{both} at $1{,}986$ ($91.90\%$) exceeds the archived native checkpoint, and $L_0$ \texttt{matched\_SAE} achieves $1{,}357$ (\texttt{l0\_75}) vs.\ $1{,}454$ (\texttt{l0\_38}).

\subsection{Expanded Support (\texorpdfstring{$S=64 \to 512$}{S=64 to 512}) Sweep and Collinear Norm-Explosion Audit}

\begin{figure}[t]
  \centering
  \begin{subfigure}[b]{0.96\linewidth}
    \includegraphics[width=\linewidth,page=1]{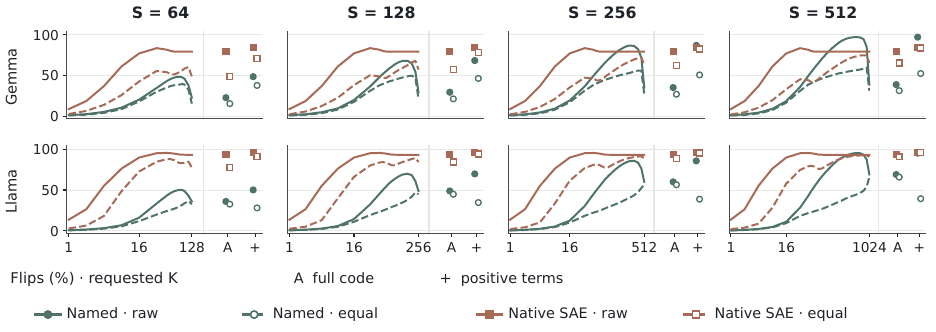}
    \caption{Full named dictionary vs.\ native official SAE (8$\times$, $L_0$)}
  \end{subfigure}
  \vspace{4pt}
  \begin{subfigure}[b]{0.96\linewidth}
    \includegraphics[width=\linewidth,page=2]{figures/wide_swap_curves_8x.pdf}
    \caption{Width-matched named vs.\ official SAE decoders under identical backbone and Gram-OMP solver (8$\times$, $L_0$)}
  \end{subfigure}
  \caption{\textbf{Complete expanded-support ($S=64 \to 512$) $L_0$ polysemy swap curves at 8$\times$ on Gemma L24 and Llama L30 (both pages of \texttt{wide\_swap\_curves\_8x.pdf}).} Curves sweep gradient-ranked edit count $K$ on a logarithmic axis, while positions \texttt{A} and \texttt{+} beyond each divider plot unguided full-code swaps (\texttt{all}) and all positive-score terms (\texttt{positive\_only}), respectively. Unguided full-code swaps (\texttt{all}) recover $78.70\% / 82.25\%$ of true-residual flips at $99.61\% / 99.89\%$ per-sentence precision (equal-length flip-count ratios $98.2\% / 97.0\%$ vs.\ \texttt{official\_matched}, per-sentence overlap $92.15\% / 93.22\%$), whereas raw gradient-ranked $K=512$ and \texttt{positive\_only} amplify mean displacement by $2.22\times$--$2.81\times$ over \texttt{all} ($1.73\times$--$2.12\times$ over full state) and drop sharply once displacement norms are matched.}
  \label{fig:wide_swap_audit}
\end{figure}

To rigorously audit whether expanding the per-sentence coding support $S$ from $64 \to 128 \to 256 \to 512$ closes the high-dimensional $L_0$ polysemy swap gap cleanly or introduces off-manifold artifacts, \Cref{tab:wide_swap_audit} and \Cref{fig:wide_swap_audit} examine all three code-level operations (\texttt{wide\_edits.py}): fixed \texttt{Top-$K$} ($K=64, 512$), variable-count \texttt{positive\_only} (all terms with $-g_A^\top \Delta v_k > 0$), and unguided full-union \texttt{all}, under both raw and equal-displacement norms.

\begin{table}[t]
\centering
\caption{\textbf{Expanded-support ($S=64 \to 512$) audit at 8$\times$ ($L_0$, 6-word polysemy): distinguishing \texttt{Top-$K$}, \texttt{positive\_only}, and unguided \texttt{all}.} True full-state / true-residual displacement norms are $237.4 / 215.6$ (Gemma) and $30.4 / 28.3$ (Llama). At $S=512$, mean candidate counts are $1{,}006.4$ (\texttt{all}) and $521.7$ (\texttt{positive\_only}) on Gemma, and $993.0$ (\texttt{all}) and $524.3$ (\texttt{positive\_only}) on Llama. Note the Llama equal-length paradox: moving from \texttt{Top-512} ($5{,}281$) or \texttt{positive\_only} ($4{,}726$) back to the complete union \texttt{all} \emph{increases} flips to \textbf{7,885} ($+2{,}604$ / $+3{,}159$).}
\label{tab:wide_swap_audit}
\scriptsize
\setlength{\tabcolsep}{3.0pt}
\resizebox{\linewidth}{!}{%
\begin{tabular}{@{}lc l rrrr rrrr@{}}
\toprule
\textbf{Model} & \textbf{Supp.} & \textbf{Method} & \multicolumn{4}{c}{\textbf{Raw Norm: Flips (Disp.\ Norm)}} & \multicolumn{4}{c}{\textbf{Equal Norm: Flips (Disp.\ Norm)}} \\
\cmidrule(lr){4-7}\cmidrule(lr){8-11}
 & $S$ &  & $K=64$ & $K=512$ & \texttt{pos\_only} & \texttt{all} & $K=64$ & $K=512$ & \texttt{pos\_only} & \texttt{all} \\
\midrule
Gemma L24 & 64  & Named            & 5,602 (180.9) & ---           & 5,733 (189.0) & 2,693 (164.4) & 4,483 (138.2) & ---           & 4,466 (138.1) & 1,835 (137.9) \\
Gemma L24 & 64  & Official Matched & 7,400 (140.5) & ---           & ---           & 3,889 (167.1) & 7,333 (138.2) & ---           & ---           & 2,566 (137.9) \\
Gemma L24 & 128 & Named            & 6,534 (188.6) & ---           & 8,064 (243.4) & 3,484 (176.6) & 4,886 (131.4) & ---           & ---           & 2,519 (151.9) \\
Gemma L24 & 256 & Named            & 6,855 (187.3) & 4,162 (183.7) & 10,258 (324.4)& 4,162 (183.7) & 4,943 (126.4) & 3,196 (162.0) & ---           & 3,195 (162.0) \\
Gemma L24 & 512 & Named            & 6,900 (181.9) & 11,456 (\textbf{410.9}$^\ddagger$) & 11,451 (\textbf{411.0}$^\ddagger$) & \textbf{4,585 (185.5)} & 4,970 (123.4) & 6,661 (182.8) & 6,189 (165.6) & \textbf{3,702 (167.1)} \\
Gemma L24 & 512 & Official Matched & 9,768 (124.5) & 11,817 (187.3) & ---          & 4,924 (190.5) & 9,754 (123.4) & 11,780 (182.8)& ---           & 3,771 (167.1) \\
Gemma L24 & --- & Native SAE       & 9,364 (195.1) & 9,355 (197.0)  & ---          & 9,353 (197.0) & 4,972 (123.4) & 8,643 (182.8) & ---           & 7,720 (167.1) \\
\midrule
Llama L30 & 64  & Named            & 5,817 (26.3)  & ---           & 6,014 (26.5)  & 4,321 (18.6)  & 3,251 (17.8)  & ---           & ---           & 3,920 (17.8) \\
Llama L30 & 64  & Official Matched & 10,100 (18.0) & ---           & ---           & 7,719 (20.5)  & 10,093 (17.8) & ---           & ---           & 6,111 (17.8) \\
Llama L30 & 128 & Named            & 6,527 (28.4)  & ---           & 8,366 (37.0)  & 5,862 (20.3)  & 3,177 (17.1)  & ---           & ---           & 5,384 (19.6) \\
Llama L30 & 256 & Named            & 6,541 (29.1)  & 7,209 (21.8)  & 10,280 (51.0) & 7,203 (21.8)  & 2,975 (16.4)  & 6,772 (21.1)  & ---           & 6,773 (21.1) \\
Llama L30 & 512 & Named            & 6,423 (29.1)  & 11,419 (\textbf{64.5}$^\ddagger$)  & 11,418 (\textbf{64.4}$^\ddagger$)  & \textbf{8,276 (23.0)}  & 2,854 (16.1)  & 5,281 (23.2)  & 4,726 (21.5)  & \textbf{7,885 (22.3)} \\
Llama L30 & 512 & Official Matched & 11,325 (16.2) & 12,006 (23.8) & ---           & 9,211 (24.5)  & 11,325 (16.1) & 11,995 (23.2) & ---           & 8,132 (22.3) \\
Llama L30 & --- & Native SAE       & 11,346 (22.6) & 11,177 (24.5) & ---           & 11,177 (24.5) & 9,464 (16.1)  & 11,037 (23.2) & ---           & 10,882 (22.3) \\
\bottomrule
\end{tabular}
}
\vspace{2pt}
\begin{flushleft}
\scriptsize $^\ddagger$Displacement amplification at $K=512$: $2.22\times$ full-code \texttt{all} / $2.09\times$ same-$K$ native SAE / $1.73\times$ full-state on Gemma; $2.81\times$ full-code \texttt{all} / $2.63\times$ same-$K$ native SAE / $2.12\times$ full-state on Llama. Equal-length comparisons ($6{,}661$ vs.\ $8{,}643$ Gemma; $5{,}281$ vs.\ $11{,}037$ Llama) match displacement at $K=512$ on both sides.
\end{flushleft}
\end{table}

\paragraph{Mechanism of displacement amplification and the Llama equal-length paradox.}
Why do \texttt{Named} \texttt{Top-512} and \texttt{positive\_only} at $S=512$ amplify mean raw displacement to $410.9 / 411.0$ (Gemma) and $64.5 / 64.4$ (Llama), which is $2.09\times$--$2.63\times$ larger than same-$K$ native SAE ($197.0 / 24.5$) and $1.73\times$--$2.12\times$ larger than the true full-state shift, while \texttt{Official Matched} stays tightly bounded at $187.3$ and $23.8$?
\begin{enumerate}
  \item With $S=512$ active lexical atoms per sentence under fixed $\gamma = 0.1396$, the complete word-name union $\mathcal{N}_A \cup \mathcal{N}_D$ holds on average $1{,}006.4$ (Gemma) and $993.0$ (Llama) distinct canonical words. Inside the complete sum \texttt{all}, the retained positive-$o_k$ terms and the remaining complementary terms exhibit strong net displacement cancellation, keeping mean displacement strictly below true-residual norm ($185.5 < 215.6$ and $23.0 < 28.3$; per-sentence, only $3 / 12{,}009$ Llama sentences exceed true-residual norm).
  \item On average $521.7$ (Gemma) and $524.3$ (Llama) word-name differences carry positive first-order score $o_k = -g_A^\top \Delta v_k > 0$ (distinct from the encoding weight $w_k$). Consequently, both fixed \texttt{Top-512} (selecting the top 512 ranked terms) and variable-count \texttt{positive\_only} (selecting all terms with $o_k > 0$, a distinct subset per sentence) truncate the union near the zero-crossing of $o_k$, removing the cancelling complementary sum. This directly amplifies the partial-sum displacement norm ($2.22\times$--$2.81\times$ over \texttt{all}) and raises raw flips to $11{,}456 / 11{,}451$ (Gemma) and $11{,}419 / 11{,}418$ (Llama); pairwise cancellation among semantically correlated columns with opposite-signed ridge weights offers one candidate mechanism for this net cancellation.
  \item \textbf{Controlled radius contrast (Llama equal-length behavior):} Because \texttt{wide\_edits.py} rescales edit vectors to the minimum comparator norm \emph{within each sentence, operation, and $K$}, \texttt{Top-512} and \texttt{all} carry their own per-sentence equal-length radii (means $23.25$ and $22.26$ on Llama). Under those respective equal-length protocols, Llama \texttt{Named} drops to \textbf{5,281} (\texttt{Top-512}) and \textbf{4,726} (\texttt{positive\_only}, mean radius $21.5$), whereas restoring the remaining $\sim 470$ negative-score terms back into the complete union \texttt{all} shrinks net raw displacement (from $64.5$ for \texttt{Top-512} and $64.4$ for \texttt{positive\_only} down to $23.0$ for \texttt{all}) and yields \textbf{7,885} equal-length flips ($+2{,}604$ over \texttt{Top-512} and $+3{,}159$ over \texttt{positive\_only}, reaching a $97.0\%$ equal-length flip-count ratio vs.\ \texttt{official\_matched all} at $8{,}132$ and $93.22\%$ direct per-sentence overlap). Note that because \texttt{Top-512} and \texttt{all} use distinct per-sentence radii, the $+2{,}604$-flip difference reflects the full equal-length protocol comparison rather than a pure direction-only controlled experiment, and \texttt{official\_matched}'s bounded norm at $K=512$ ($23.8$) simply shows that truncating its union does not induce the same displacement amplification.
\end{enumerate}
\textbf{Reporting rule:} Separating unguided \texttt{all} from \texttt{Top-$K$} and \texttt{positive\_only} prevents displacement amplification from being conflated with unit-length causal efficiency, showing cleanly that at $S=512$ our CLB achieves $99.61\% / 99.89\%$ per-sentence precision ($78.70\% / 82.25\%$ recall of true-residual flips) and $97.0\%$--$98.2\%$ equal-length flip-count ratios ($92.15\%$--$93.22\%$ direct per-sentence overlap) vs.\ \texttt{official\_matched}.

\paragraph{Non-monotonic $1\times \to 8\times$ drift on fixed-$S=64$ $L_0$ endpoints vs.\ two-axis $S$-scaling.}
Across two fixed-$S=64$ $L_0$ endpoints (Llama syntax \texttt{code}: $1{,}887 \to 1{,}778$; Gemma sentiment \texttt{code}: $761 \to 690$), scaling training data from $1\times \to 8\times$ produces a modest binary flip drop even while continuous $R^2$ and KL improve across scale (and CE improves overall, with a non-significant $+0.00163$ nats/token fluctuation from $4\times \to 8\times$ on Gemma L24 WT2, 95\% CI spanning zero; \texttt{paired\_output\_changes.tsv}). Inspecting \texttt{behavior\_swap\_components.tsv} reveals that edit displacement moves in \emph{opposite} directions across the two cases: on Llama syntax, mean code displacement decreases slightly ($22.19 \to 21.77$, directed logit shift $3.853 \to 3.537$), whereas on Gemma sentiment mean code displacement actually \emph{increases} ($173.83 \to 177.46$) even as directed logit movement falls ($1.883 \to 1.779$). This contrast demonstrates directly that a longer edit vector can still exert smaller push along a task's readout direction, and that binary flip counts behave as discontinuous step functions at $m=0$ (leaving rare-word smoothing as one candidate factor rather than a universal norm-shrinkage mechanism). By contrast, measuring exact per-sentence intersection recall against \texttt{true\_residual} at $S=512$ shows that $1\times$ corpus size already closely tracks $8\times$ recall, both against each node's own true residual (Gemma: $78.70\%$ at both $1\times$ and $8\times$; Llama: $81.69\% \to 82.25\%$) and against the fixed 8$\times$ true-residual flip set (Gemma: $77.86\% \to 78.70\%$; Llama: $81.14\% \to 82.25\%$). Expanding per-sentence coding support $S = 64 \to 128 \to 256 \to 512$ at 8$\times$ raises per-sentence recall strictly monotonically at every step ($45.86\% \to 59.40\% \to 71.17\% \to 78.70\%$ on Gemma; $42.94\% \to 58.21\% \to 71.54\% \to 82.25\%$ on Llama).

\subsection{Qualitative Case Studies and Canonical Lexical Scope}

\begin{itemize}
  \item \textbf{Concrete lexical transparency (\texttt{pine} on \texttt{bark} and \texttt{dogs}):} On GPT-2 L1 processing \emph{``The note about forest growth mentioned the bark''} (\texttt{examples.json}, appending \emph{``In this context the word refers to''}), \texttt{pine} (\texttt{self}, $w=+1.0830$) enters 31st in OMP selection order (\#18 by $|w|$), yet ranks \textbf{\#5} by both local directional derivative $|t_k|$ (predicted drop $0.013988$ logit; post$-$pre $-0.0140$) and actual 11-layer single deletion (actual drop $0.014204$ logit; post$-$pre $-0.0142$), and is the sole atom hitting the pre-registered tree-bark preset list; at GPT-2 L11 (\texttt{16/16}), the top three $|t|$-ranked words are cleanly \texttt{bark}, \texttt{trees}, and \texttt{old}. On opposite-sense prompts (\emph{``The loud sound from the kennel was a sharp bark''}), animal-sense atoms such as \texttt{dogs} dominate positive dual usage.
  \item \textbf{Contrast with concentrated cross-word SAE features (\texttt{\#857}):} In GPT-2 L11's compact-8 swap benchmark, Native SAE feature $\#857$ enters the directed top-8 swap slots on $405 / 692$ prompts across four polysemous words (\texttt{spring} $72$, \texttt{crane} $128$, \texttt{bark} $77$, \texttt{seal} $128$; \texttt{columns\_native.tsv}). Its unembedding projection (\texttt{species}, \texttt{larvae}, \texttt{breeding}, \texttt{genus}, \texttt{mammals}) and top natural activations (bats, pangolins, birds, perch) confirm it functions as a broad biological-taxonomy feature rather than a word-anchored lexical coordinate, directly illustrating the qualitative concentration measured in \Cref{sec:exp_causal}.
  \item \textbf{Canonical whole-word lexical scope:} Consistent with our exact build pipeline (\texttt{modern\_data.py}; \Cref{app:method}), Gemma-2-2B and Llama-3.1-8B dictionaries index exclusively boundary-valid alphabetic English words ($k = \mathrm{name}(t_s)$ matching \texttt{r" ?[a-zA-Z]+"}), excluding punctuation and mid-word subword fragments. Thus, the $99.3\%$--$99.6\%$ (Gemma) and $86.9\%$--$92.2\%$ (Llama) $L_0$ subject--verb agreement flips in \Cref{sec:exp_causal} are carried strictly by whole English word atoms (including singular/plural inflected whole words such as nouns, verbs, and determiners) rather than non-lexical slots or bare subword affixes.
\end{itemize}

\end{document}